\documentclass[12pt]{article}
\usepackage[letterpaper,margin=0.85in]{geometry}
\usepackage[T1]{fontenc}
\usepackage{mathtools}
\usepackage{amsthm}
\usepackage{txfonts}
\usepackage{booktabs,array,tabularx}
\usepackage{graphicx}
\graphicspath{{figures/}}
\usepackage[font=small,labelfont=bf,labelsep=period,skip=4pt]{caption}
\usepackage[super,comma,sort&compress]{natbib}

\usepackage{enumitem}
\setlist{itemsep=1pt,topsep=3pt,parsep=0pt}
\usepackage{titlesec}
\titleformat{\section}{\large\bfseries}{\thesection}{0.6em}{}
\titleformat{\subsection}{\normalsize\bfseries}{\thesubsection}{0.6em}{}
\titlespacing*{\section}{0pt}{1.6ex plus 0.4ex minus 0.2ex}{0.8ex plus 0.2ex}
\titlespacing*{\subsection}{0pt}{1.2ex plus 0.3ex minus 0.2ex}{0.5ex plus 0.1ex}
\usepackage{microtype}
\usepackage[hidelinks]{hyperref}
\hypersetup{pdftitle={Valid Inference with AI-Generated Covariates in Clustered Business Panels},
  pdfauthor={Yousef Nejatbakhsh; Malihe Aliasgari; Sina Shokoohyar; Reza Kia; Mahshid Fahanzadesaadi}}

\newtheoremstyle{plaintight}{6pt plus 2pt minus 2pt}{6pt plus 2pt minus 2pt}{\itshape}{}{\bfseries}{.}{5pt plus 1pt minus 1pt}{}
\newtheoremstyle{deftight}{6pt plus 2pt minus 2pt}{6pt plus 2pt minus 2pt}{\normalfont}{}{\bfseries}{.}{5pt plus 1pt minus 1pt}{}
\theoremstyle{plaintight}
\newtheorem{proposition}{Proposition}
\newtheorem{corollary}{Corollary}
\theoremstyle{deftight}
\newtheorem{remark}{Remark}

\makeatletter
\g@addto@macro\normalsize{%
  \setlength\abovedisplayskip{6pt plus 2pt minus 2pt}%
  \setlength\belowdisplayskip{6pt plus 2pt minus 2pt}%
  \setlength\abovedisplayshortskip{0pt plus 2pt}%
  \setlength\belowdisplayshortskip{4pt plus 2pt minus 2pt}}
\makeatother

\newcommand{\RRMSE}{R_{\mathrm{RMSE}}}

\newcommand{\ArchiveLink}{\url{https://github.com/malihealiasgari20/AI-Generated-Covariates-Clustered-Panels}}
\begin{document}

\begin{center}
{\Large\bfseries Valid Inference with AI-Generated Covariates in Clustered Business Panels: Informative Validation, Temporal Contamination and Stabilization\par}
\vspace{0.9em}
{\large Yousef~Nejatbakhsh$^{1}$, Malihe~Aliasgari$^{2,*}$, Sina~Shokoohyar$^{3}$, Reza~Kia$^{4}$ and Mahshid~Fahanzadesaadi$^{5}$\par}
\vspace{0.5em}
{\small $^{1}$Department of Statistics, Rutgers University--New Brunswick, Hill Center, 110 Frelinghuysen Road, Piscataway, NJ 08854-8019, USA; yousef.nejatbakhsh@rutgers.edu\\
$^{2}$School of Integrative Science and Technology, Kean University, 1000 Morris Avenue, Union, NJ 07083, USA; maliasga@kean.edu\\
$^{3}$Department of Computing and Decision Sciences, Stillman School of Business, Seton Hall University, Jubilee Hall 615, 400 South Orange Avenue, South Orange, NJ 07079, USA; Sina.shokoohyar@shu.edu\\
$^{4}$Department of Operations Management and Business Statistics, College of Economics and Political Science, Sultan Qaboos University, Muscat, Oman; r.kia@squ.edu.om\\
$^{5}$Department of Arts and Sciences, Rutgers University, Camden, NJ 08102, USA; m.fahan@rutgers.edu\\
$^{*}$Corresponding author: Malihe Aliasgari, maliasga@kean.edu\par}
\end{center}

\begin{abstract}
\noindent Language models turn corporate filings, earnings-call transcripts and news into covariates for firm-level regressions, but predictive accuracy does not justify inference. We study when estimators that correct an AI-generated covariate with human labels remain valid in short firm panels where whole firms are validated with probabilities that depend on firm characteristics, machine error is non-classical, and historical measurements may encode later information. A prospectively frozen simulation study compares sixteen implementations across 149 configurations (567,000 panel replications). Under informative validation, a uniformly weighted rectifier targets the labeled firms' mixture of strata: an unweighted cross-fitted rectifier's bias ($+0.0970$) matches the $+0.0965$ predicted by a selection-bias identity and persists as the panel grows. Inverse-probability weighting of the rectifier removes it; weighting only the calibration fit does not. The resulting design-aware cross-fitted rectifiers are asymptotically linear with a consistent cluster sandwich and have 0.82--0.87 times the RMSE of design-weighted labeled-only analysis. In post-hoc analyses, predict-then-debias and a design-weighted, tuned PPI++ matched that efficiency, selection bias persisted with strata observable before annotation, and $t$ critical values improved coverage under sparse validation, although at the sparsest design cross-fitted intervals were often unavailable. Temporal contamination is a separate failure: unit demeaning makes it endogenous even without serial dependence, and regression calibration loses coverage (0.943 to 0.001 with serial dependence) while label-anchored rectifiers with design-unbiased weights remain centered. A proposed $1/T$ decay law is refuted, including for the leakage-specific displacement. Five requirements for applied work follow.

\end{abstract}

\section{Introduction}
\label{sec:intro}

Statistical learning is now a routine instrument of prediction and decision support in business and industry, from stock-market forecasting with sparse support vector machines and hybrid deep-learning models that integrate text-derived sentiment\citep{miao2025,nejatbakhsh2026} to dynamic models for counterfactual prediction and business decisions,\citep{li2025,nejatbakhsh2026fdic} and contributors to this journal have asked how stochastic modeling and machine learning should interact and how statistical principles can be used to study AI models.\citep{ruggeri2025,min2026} In empirical finance and accounting, a language model now often reads a filing, transcript or news report and returns a quantity, such as a risk severity, a sentiment score or an event indicator, that enters a regression as a covariate, extending text-based measurement in finance\citep{loughran2011} to constructs that once required a human reader.

In a typical design, a model scores the severity of the funding risk that each sponsor of a defined-benefit pension plan discloses in its annual report, for every firm-year of a panel. A within-firm regression needs the human construct in every year of a firm, so experts code whole firms, and with a limited budget they code large, distressed or salient firms more often; the machine score is used for all firms, and the human codes correct it. But the machine measurement is not the construct. Its errors can be systematic, correlated within firms, related to the characteristics that decide which firms are checked, and contaminated by information from after the date it describes, so an analysis can predict well and still be centered on the wrong quantity or report intervals that are too narrow. The problem is old: first-stage estimation error must be carried into second-stage inference,\citep{pagan1984} and an error-prone covariate biases coefficients unless its error is modeled or corrected with validation data\citep{carroll2006}; recent work argues that variables generated by AI or machine learning call for the same care.\citep{battaglia2024,carlson2025,christensen2026,ludwig2026}

Prediction-powered inference (PPI) corrects an estimate built from predictions with a rectifier, the discrepancy between labels and predictions on a labeled sample, and is valid whatever the quality of the predictor provided that the labeled observations are a uniform random sample.\citep{angelopoulos2023a} PPI++ adapts the procedure to the quality of the predictions,\citep{angelopoulos2023b} and cross-prediction-powered inference (Cross-PPI) learns the predictor from the labeled data by cross-fitting.\citep{zrnic2024} Unequal labeling probabilities have classical remedies in inverse-probability weighting and two-phase designs,\citep{horvitz1952,breslow1988} which design-based supervised learning and a design-based reading of PPI carry into prediction-assisted inference\citep{egami2023,datta2025}; other recent methods use unequal labeling on purpose.\citep{gligoric2025,fisch2024,kluger2025,duan2026} In business panels, residuals correlated within firms call for cluster-robust variances, with bias-reduced variances and the wild cluster bootstrap when clusters are few,\citep{petersen2009,bell2002,mackinnon2023} and language-model measurements of historical documents can encode later information.\citep{glasserman2024,lopezlira2025,he2025}

Business panels combine three features that these strands mostly treat one at a time. Validation is clustered, so the number of labeled firms, not of labeled firm-years, sets the precision of a label-based correction; it is often informative, because annotation budgets follow risk, size or salience; and historical machine measurements can be contaminated by post-date facts encoded in a model's parameters, even when retrieval is filtered correctly. We ask which generated-covariate procedures stay centered on a population target and keep nominal 95\% coverage in short clustered panels with these features, and at what cost in precision relative to a design-weighted analysis of the human labels alone. The evidence is a prospectively frozen simulation study organized by aims, data-generating mechanisms, estimands, methods and performance measures (ADEMP)\citep{morris2019}: 149 configurations and 567,000 panel replications, analyzed after the complete simulation had finished. Configurations already run during development yield confirmatory re-estimates rather than independent prospective tests (Section~\ref{sec:design}).

Four findings organize the results. Informative validation creates a selected-mixture centering bias whose size an identity predicts (Proposition~\ref{prop:selection}) and which does not shrink with the number of firms (Corollary~\ref{cor:coverage}). Weighting the rectifier restores centering, weighting the calibration fit alone does not, and the resulting design-aware cross-fitted rectifiers are asymptotically linear with a consistent cluster sandwich (Proposition~\ref{prop:crossfit}) and more efficient than labeled-only analysis, although their intervals undercover when very few clusters are labeled. Temporal contamination is a separate failure that unit demeaning makes endogenous even without serial dependence (Proposition~\ref{prop:leakage}); it damages procedures that do not anchor the measurement to human labels, and predictive value can rise while agreement with the human construct falls. Finally, target-direction stabilization controls the extreme estimates of nearly singular rectified systems without making sparse-validation inference reliable. Analyses run after the frozen study qualify these findings (Section~\ref{sec:results-postfrozen}): predict-then-debias and a design-weighted, power-tuned PPI++ match the efficiency of the cross-fitted rectifiers, the selection mechanism persists with strata observable before annotation, and $t$ critical values improve conditional coverage under sparse validation but not the availability of the cross-fitted procedures.

The contribution is bounded. Inverse-probability, H\'ajek and post-stratified weighting, label-based moment correction, cross-fitting, cluster-robust variances and point-in-time language models are not new. The paper adds a selection-bias identity for uniform-weight rectifiers under informative cluster validation, an asymptotic justification of the design-aware cross-fitted rectifiers, an empirical separation of fit weighting from rectifier weighting, a within-transformation account of future-shock contamination, and operating characteristics in a regime that combines these features; it does not rank the design-weighted procedures. Two comparators specified in the protocol were not evaluated: E-10, the PPI++-style general M-estimation comparator, unweighted for the validation design, because its pre-specified validation gate failed, and E-13, a predict-then-debias bootstrap for nonuniform and clustered samples,\citep{kluger2025} because its reference implementation could not be run.

\section{Statistical framework and main theory}
\label{sec:framework}

\subsection{Clustered panel model and target parameter}
\label{sec:framework-model}

Consider a balanced panel of units (firms) $i = 1, \ldots, N$ observed in periods $t = 1, \ldots, T$. The units are the clusters of the design: dependence runs within units, and human validation selects whole units. Let $Z_{H,it}$ be the construct that a trained human reader would extract from the evidence available for unit $i$ at time $t$, and $X_{it}$ a structured control. Each unit belongs to one of three strata $s_i \in \{0, 1, 2\}$, with $N_s$ units and population share $p_s = N_s/N$, and the stratum is known for every unit before any unit is validated. In the simulation the strata are oracle-defined: the rank tertiles of the unit mean $\bar Z_{H,i}$ of the human construct, computed by the data-generating process and supplied to the validation design and the estimators, although $Z_H$ is withheld from unvalidated units. They stand for a stratifier observed for every firm before firms are chosen for coding, such as size, a distress indicator or a coarse risk rating, in the extreme case in which it ranks firms exactly by the level of the construct (Section~\ref{sec:framework-validation}). The outcome is
\begin{equation}
Y_{it}=\gamma_W(s_i)\bigl(Z_{H,it}-\bar Z_{H,i}\bigr)+\gamma_B\bar Z_{H,i}+\beta X_{it}+\delta_t+u_i+\varepsilon_{it},
\qquad \gamma_W(s)=\gamma_W+\tau(s-1),
\label{eq:outcome}
\end{equation}
where $u_i$ is a unit effect independent of the stratum, $\delta_t$ a period effect, and the disturbance a stationary first-order autoregression, $\varepsilon_{i,t+1} = \rho_e\varepsilon_{it} + \eta_{i,t+1}$, with variance $\sigma^2$. The within-unit slope differs by $\tau$ between adjacent strata, and estimation uses the within transformation with period effects as regressors. With $V_s$ the expected within-unit signal moment of $Z_H$ in stratum $s$, the infeasible within estimator that uses $Z_H$ everywhere converges to the target
\begin{equation}
\theta_0=\sum_s\omega_s\gamma_W(s),\qquad \omega_s=\frac{p_sV_s}{\sum_r p_rV_r}.
\label{eq:estimand}
\end{equation}
The design is symmetric, so $\theta_0 = \gamma_W$; $\theta_0$ is nevertheless computed numerically for every configuration (Supplementary Section~S3), and the computed values differ from $\gamma_W$ by less than 0.001.

\subsection{AI-generated measurement and temporal contamination}
\label{sec:framework-measurement}

The human construct is observed only for validated units, whereas the AI-generated covariate $Z_{L,it}$ is available for every unit-period. It discretizes a latent index to a five-point ordinal scale with fixed thresholds:
\begin{equation}
Z_{it}^{*}=\lambda_1(s_i)Z_{H,it}+\lambda_2X_{it}+\nu_i+e_{it}+C_{it},
\qquad Z_{L,it}=\operatorname{discretize}(Z_{it}^{*}).
\label{eq:measurement}
\end{equation}
The loading $\lambda_1(s_i)$ varies across strata, $\lambda_2$ makes the error depend on a control that also enters the outcome, $\nu_i$ is unit-correlated extraction error, $e_{it}$ is idiosyncratic error with standard deviation $\sigma_e$ (the machine-error SD), and $C_{it}$ is contamination. The error is bounded, non-Gaussian and stratum-dependent, so the classical measurement-error model fails; the process is stylized, not calibrated to language-model output. After the cutoff $c = \lfloor T/2 \rfloor$ the index receives a future-shock component,
\begin{equation}
C_{it}=\kappa_t\varepsilon_{i,t+1},\qquad
\kappa_t=\kappa\,\frac{t-c}{T-c}\ \ (t>c),\qquad \kappa_t=0\ \ (t\le c),
\label{eq:contamination}
\end{equation}
whose loading rises linearly to $\kappa$ at $t = T$, with mean $\bar\kappa = \kappa(h+1)/(2h)$ over the $h = T - c$ contaminated periods. It represents parametric hindsight: nothing is retrieved at inference time, but the output depends on what subsequently happened. It is a transparent endogeneity channel, not a general model of memorization, and it changes neither $Z_H$, the outcome model, $\theta_0$ nor the validation probabilities.

\subsection{Cluster-sampled informative validation}
\label{sec:framework-validation}

Unit $i$ is validated ($R_i = 1$) as a whole, independently with known probability $\pi_{s_i}$, so the number of labeled units $G_S = \sum_i R_i$ is random and the expected labeled-cluster fraction is $f = \sum_s p_s\pi_s$. In the baseline, $\pi = (0.15, 0.30, 0.60)$ and $f = 0.35$: a panel with $N = 300$ and $T = 8$ has 105 labeled units and 840 labeled unit-periods in expectation, but only about one hundred independent clusters carry the correction. Selection is ignorable given $s_i$ but informative about the construct. The weights below require only that the stratum be observed for every unit and that the inclusion probabilities be known (the post-stratified weight also uses the population counts $N_s$), and Proposition~\ref{prop:selection} holds for any stratifier with these properties. The size of the stratum corrections, and hence of the selected-mixture bias, depends on how the stratifier relates to the construct and to the heterogeneity of effects: the magnitudes of the frozen study are those of the oracle stratifier, and strata built from observed proxies were evaluated only after it (Section~\ref{sec:results-postfrozen}). Among labeled units, stratum $s$ has expected share $q_s = p_s\pi_s/\sum_r p_r\pi_r$; in the baseline $q = (1/7, 2/7, 4/7)$ against $p = (1/3, 1/3, 1/3)$. The Horvitz--Thompson weight $1/\pi_{s_i}$ reweights the strata from $q_s$ to $p_s$ in expectation, the post-stratified weight $N_{s_i}/n_{s_i}$ does so exactly when no stratum is empty of labels, and the H\'ajek weight rescales the Horvitz--Thompson weights to sum to $N$. The uniform weight $N/G_S$ leaves the strata in proportions $q_s$.

\subsection{Rectified estimating equation}
\label{sec:framework-ee}

Let $W_{it}(Z)$ stack the unit-demeaned covariate $Z$, the demeaned control and the demeaned period indicators, let $\widetilde Y_{it}$ be the demeaned outcome, and let $\psi_{it}(\theta; Z) = W_{it}(Z)\{\widetilde Y_{it} - W_{it}(Z)^{\top}\theta\}$, with the target coefficient first in $\theta$. The rectified procedures solve
\begin{equation}
\frac{1}{NT}\sum_i\sum_t\psi_{it}\bigl(\theta;\widehat Z\bigr)
+\frac{1}{NT}\sum_i R_iw_i\sum_t\Bigl[\psi_{it}(\theta;Z_H)-\psi_{it}\bigl(\theta;\widehat Z^{(-i)}\bigr)\Bigr]=0,
\label{eq:estimating}
\end{equation}
where $\widehat Z$ is the prediction of $Z_H$ in the first moment, $\widehat Z^{(-i)}$ the prediction in the rectifier term of a labeled unit $i$, and $w_i$ the rectifier weight. For the identity predictor $\widehat Z = \widehat Z^{(-i)} = Z_L$; for the cross-fitted rules of Section~\ref{sec:methods-crossfit}, $\widehat Z^{(-i)}$ comes from a calibration fitted without unit $i$'s fold. The equation is linear in $\theta$, so $\hat\theta = \widehat A^{-1}\hat g$, where the rectified Gram matrix $\widehat A$ is a difference of Gram matrices and need not be positive definite.

A procedure is label-anchored if it corrects the machine-based moment with human labels, as every instance of (\ref{eq:estimating}) does. Informative validation acts through the rectifier weight: for a fixed prediction rule, $w_i = 1/\pi_{s_i}$ makes the rectifier design-unbiased, whereas the uniform weight produces a selected-cluster average (Section~\ref{sec:framework-selection}). Temporal contamination acts through the machine covariate, which a label-anchored procedure uses only through the gap between its full-sample average and its weighted average over labeled units; with a design-unbiased weight that gap has expectation zero, so contamination affects the sampling variability but not the probability limit (Supplementary Section~S1.3). The naive estimator and regression calibration are not label-anchored.

\subsection{Selected-mixture bias under informative validation}
\label{sec:framework-selection}

\begin{proposition}[Selected-mixture bias]\label{prop:selection}
Condition on a fixed prediction rule $\widehat Z$, with $\widehat Z = Z_L$ for the identity rule, and let $D_s(\theta) = E[\sum_t\{\psi_{it}(\theta; Z_H) - \psi_{it}(\theta; \widehat Z)\} \mid s_i = s]$ be the stratum-specific moment correction. Suppose that units are validated independently with probabilities $\pi_{s_i} > 0$ that depend only on the stratum. Then the per-unit correction of a rectifier with the uniform weight $w_i = N/G_S$ converges to $\sum_s q_sD_s(\theta)$, whereas the population correction is $\sum_s p_sD_s(\theta)$. Their difference is
\begin{equation}
B_U(\theta)=\sum_s(q_s-p_s)D_s(\theta).
\label{eq:selectionbias}
\end{equation}
Horvitz--Thompson, H\'ajek and post-stratified rectifier weights converge to the population correction.
\end{proposition}

Because $\sum_s(q_s - p_s) = 0$, a uniform-weight rectifier is centered when validation is self-weighting or the stratum corrections are identical, and otherwise only if the weighted differences cancel. Because (\ref{eq:estimating}) is linear in $\theta$, the moment bias maps exactly to the coefficient scale: if $A_U$, the probability limit of $\widehat A/N$ under the uniform weight, is nonsingular, the limit $\theta_U$ of the rectified estimator satisfies $\theta_U - \theta^{\circ} = A_U^{-1}B_U(\theta^{\circ})$, where $\theta^{\circ}$ is the limit of the infeasible full-information estimator. The proposition applies to the identity-predictor PPI implementations and, conditional on the learned rule, to cross-fitted rectifiers with a uniform weight (proof in Supplementary Section~S1.1).

\begin{remark}[Fitted calibration]\label{rem:fitted}
Cross-fitted rectifiers learn their calibration from the selected clusters, so selection can enter twice, through the fit and through the rectifier weight. Conditional on the learned rule, Proposition~\ref{prop:selection} characterizes only the second, selected-mixture component. For the design-aware rectifiers the fitted calibration drops out at first order (Proposition~\ref{prop:crossfit}, Section~\ref{sec:methods-crossfit}); for uniform-weight rectifiers the full probability limit of the fitted estimator is not derived, and the $2\times2$ comparison of Section~\ref{sec:methods-crossfit} separates the two weights empirically, for the simulated design only.
\end{remark}

\subsection{Contamination under the within transformation}
\label{sec:framework-leakage}

\begin{proposition}[Within-transformation leakage endogeneity]\label{prop:leakage}
Let $\varepsilon_{i,t+1} = \rho_e\varepsilon_{it} + \eta_{i,t+1}$ with $E[\eta_{i,t+1}\varepsilon_{is}] = 0$ for all $s \le t$ and stationary variance $\sigma^2$, so that $E[\varepsilon_{it}\varepsilon_{is}] = \sigma^2\rho_e^{|t-s|}$. Let $C_{it} = \kappa_t\varepsilon_{i,t+1}$ and let a tilde denote unit demeaning over $t = 1, \ldots, T$. Then, with the convention $0^0 = 1$,
\begin{equation}
\sum_{t=1}^{T}E\bigl[\widetilde C_{it}\widetilde\varepsilon_{it}\bigr]
=\sigma^2\sum_{t=1}^{T}\kappa_t\Bigl[\rho_e-\frac{S_t(\rho_e)}{T}\Bigr],
\qquad S_t(\rho_e)=\sum_{s=1}^{T}\rho_e^{|t+1-s|}.
\label{eq:withinleakage}
\end{equation}
In particular, when $\rho_e = 0$,
\begin{equation}
\sum_{t=1}^{T}E\bigl[\widetilde C_{it}\widetilde\varepsilon_{it}\bigr]=-\frac{\sigma^2}{T}\sum_{t=1}^{T-1}\kappa_t,
\label{eq:demeaningchannel}
\end{equation}
which is strictly negative under the loading profile (\ref{eq:contamination}) whenever $\kappa > 0$ and $T \ge 3$.
\end{proposition}

Equation~(\ref{eq:withinleakage}) contains two channels. The serial-dependence channel, $\rho_e\sigma^2\sum_t\kappa_t$, is the one the raw covariance identifies. The demeaning channel, $-(\sigma^2/T)\sum_t\kappa_tS_t(\rho_e)$, arises because $C_{it}$ contains $\varepsilon_{i,t+1}$, which also enters the unit mean of the disturbance. At $\rho_e = 0$ only the demeaning channel remains, so future-shock contamination is endogenous for the within estimator even when the disturbances are serially independent; for $\rho_e > 0$ the channels have opposite signs and can offset. The per-observation demeaning moment is of order $1/T$, but three steps separate the covariance from the displacement of a coefficient: the ordinal discretization, residualization on the control and period effects, and the inverse of the procedure's own Gram matrix. A monotone discretization preserves the sign of (\ref{eq:demeaningchannel}) (Supplementary Section~S1.2), but Proposition~\ref{prop:leakage} implies no rate for the coefficient. The study tested a proposed $1/T$ coefficient-displacement law, and the law was refuted in the simulated design (Section~\ref{sec:results-contamination}). At fixed $T$ the covariance does not depend on $N$, so any displacement it induces persists as $N$ grows.

\begin{corollary}[Fixed bias and shrinking intervals]\label{cor:coverage}
If $\hat\theta_N = \theta_0 + b + O_p(N^{-1/2})$ with $b \neq 0$, while the reported standard error is $O_p(N^{-1/2})$, then the coverage probability of a Wald interval for $\theta_0$ with a fixed critical value converges to zero.
\end{corollary}

Coverage that worsens as $N$ grows while standard errors shrink is therefore the signature of a persistent centering bias rather than of insufficient variance; the corollary applies to the selected-mixture displacement and to a contamination displacement at fixed $T$ (proofs in Supplementary Section~S1).

\section{Estimators}
\label{sec:methods}

Sixteen procedures were applied to the same simulated panel in each replication. Table~\ref{tab:procedures} lists the thirteen discussed here; Supplementary Section~S2 defines all sixteen, including E-8, which adds a cluster jackknife variance to E-6, the H\'ajek point-estimator variant with a clustered-sandwich convention (E-6H) and a stabilized E-12a (HT-TDS-CF). The codes denote the implementations evaluated, not published methods as their authors specify them.

\begin{table}[t]
\caption{Procedures discussed in the main text. CR1 is the unit-clustered sandwich with factor $N/(N-1)$ ($G_S/(G_S-1)$ over labeled units for E-2). The cross-fitted procedures use the same five folds of whole labeled units.}
\label{tab:procedures}
\footnotesize\setlength{\tabcolsep}{3pt}\renewcommand{\arraystretch}{1.05}
\begin{tabularx}{\textwidth}{@{}l>{\raggedright\arraybackslash}X>{\raggedright\arraybackslash}p{0.27\textwidth}l>{\raggedright\arraybackslash}p{0.235\textwidth}@{}}
\toprule
Code & Procedure & Prediction rule (calibration fit) & Rectifier weight & Variance; critical value\\
\midrule
\multicolumn{5}{@{}l}{\textit{Benchmarks}}\\
E-1 & Naive regression & $Z_L$ for every unit; no labels & --- & CR1; $t(N-1)$\\
E-2 & Labeled-only IPW & $Z_H$ on labeled units, weights $1/\pi_{s_i}$ & --- & CR1 over labeled units; $t(G_S-1)$\\
\multicolumn{5}{@{}l}{\textit{Identity predictor, uniform rectifier weight}}\\
E-3 & PPI, observation-level SE & $Z_L$ & $N/G_S$ & Observation-level sandwich; normal\\
E-4 & Cluster-robust PPI & $Z_L$ & $N/G_S$ & CR1; normal\\
\multicolumn{5}{@{}l}{\textit{Cross-fitted calibration rectifiers}}\\
E-5 & Unweighted cross-fitted rectifier & Cross-fitted, unweighted fit & $N/G_S$ & CR1; normal\\
E-12a & Cross-fitted, HT rectifier & Cross-fitted, unweighted fit & $1/\pi_{s_i}$ & CR1; normal\\
E-12b & Design-aware cross-fitted rectifier & Cross-fitted, fit weights $1/\pi_{s_i}$ & $1/\pi_{s_i}$ & CR1; normal\\
E-12c & Negative control & Cross-fitted, fit weights $1/\pi_{s_i}$ & $N/G_S$ & CR1; normal\\
\multicolumn{5}{@{}l}{\textit{Identity predictor, design-unbiased rectifier weight}}\\
E-6 & HT-weighted rectifier (Horvitz--Thompson form of IPW-PPI) & $Z_L$ & $1/\pi_{s_i}$ & CR1; normal\\
\multicolumn{5}{@{}l}{\textit{Imputation, stabilization and historical comparator}}\\
E-7 & Regression calibration & Weighted calibration, imputed for all & --- & Joint two-stage sandwich; normal\\
HT-TDS-I & E-6 with target-direction stabilization & $Z_L$ & $1/\pi_{s_i}$ & CR1, stabilized bread; normal\\
PS-TDS-I & Post-stratified rectifier with stabilization & $Z_L$ & $N_{s_i}/n_{s_i}$ & CR1, stabilized bread; normal\\
E-9 & Historical CDA (full-Gram spectral floor) & $Z_L$ & $N_{s_i}/n_{s_i}$ & Cluster jackknife; $t(\nu_{\mathrm{eff}})$\\
\bottomrule
\end{tabularx}
\end{table}

\subsection{Benchmarks and cross-fitted rectifiers}
\label{sec:methods-crossfit}

E-1, the naive estimator, uses $Z_L$ in place of $Z_H$ throughout. Labeled-only IPW, E-2, solves the within estimating equation over the labeled units alone, with weights $1/\pi_{s_i}$, and never uses $Z_L$; it is the benchmark that any procedure using the machine measurement has to beat.

Four procedures replace the identity predictor by a linear calibration of $Z_H$ on $h_{it} = (1, Z_{L,it}, X_{it}, \bar Z_{L,i})^{\top}$, learned from the labeled units by cross-fitting over five folds of whole units, either by ordinary least squares (an unweighted fit) or by weighted least squares with weights $1/\pi_{s_i}$ (a design-weighted fit). A labeled unit enters the rectifier through its out-of-fold prediction, and every unit enters the first moment through the prediction from the fold-averaged coefficients. The four procedures cross the two weights that Proposition~\ref{prop:selection} and Remark~\ref{rem:fitted} distinguish. E-5, the unweighted cross-fitted rectifier, combines an unweighted fit with the uniform weight; E-12a combines an unweighted fit with the Horvitz--Thompson weight; E-12b, the design-aware cross-fitted rectifier, weights both; and E-12c, a negative control, weights the fit but not the rectifier. Because they share their folds, E-5 and E-12a differ only in the rectifier weight, as do E-12c and E-12b. With the Horvitz--Thompson weight the rectifier is design-unbiased for the limiting rule, so E-12a and E-12b target $\theta_0$ whatever the fit weight, which affects only precision. E-5 is motivated by Cross-PPI\citep{zrnic2024} but is deliberately left unweighted under a known unequal-probability design, to exhibit the failure of Proposition~\ref{prop:selection}; it is not a reproduction of cross-prediction methods generally.

The design-aware rectifiers carry the paper's positive conclusions, so their inference needs a justification beyond conditioning on the learned rule.

\begin{proposition}[Design-aware cross-fitted rectifiers]\label{prop:crossfit}
Suppose that the unit records are independent and identically distributed with $T$ fixed and finite fourth moments; that units are validated independently with known probabilities $\pi_{s_i} \ge \pi_{\min} > 0$ that depend only on an observed stratum, with $f$ fixed as $N \to \infty$; that the labeled units are split into a fixed number of folds independently of the data; that the calibration is (weighted) least squares on a fixed number of regressors with a nonsingular limiting Gram matrix and limit $\beta^{*}$; and that $A^{*} = E\{\sum_tW_{it}(Z_H)W_{it}(Z_H)^{\top}\}$ is nonsingular. Then E-12a and E-12b satisfy
\[
N^{1/2}(\hat\theta - \theta_0) = A^{*-1}N^{-1/2}\sum_i\phi_i + o_p(1),\qquad
\phi_i = \sum_t\Bigl[\psi_{it}(\theta_0; Z^{*}) + \frac{R_i}{\pi_{s_i}}\bigl\{\psi_{it}(\theta_0; Z_H) - \psi_{it}(\theta_0; Z^{*})\bigr\}\Bigr],
\]
with $Z^{*}_{it} = h_{it}^{\top}\beta^{*}$, and the CR1 sandwich of Section~\ref{sec:methods-inference} is consistent for the asymptotic variance $A^{*-1}E(\phi_i\phi_i^{\top})A^{*-1}$.
\end{proposition}

The fitted calibration drops out at first order because the first moment uses the average of the fold coefficients while each fold's rectifier is design-unbiased, so the two derivatives with respect to the calibration cancel (proof in Supplementary Section~S1.5). The limit $\beta^{*}$ differs between E-12a and E-12b, but either is admissible. The argument fails for the uniform weight: E-5 and E-12c converge to the selected-mixture limit of Proposition~\ref{prop:selection}, and both their fitted calibration and their random normalization contribute to the first-order variance. The proposition also requires a fixed labeled fraction; it says nothing about a bounded number of labeled clusters.

\subsection{Identity-predictor rectifiers, regression calibration and stabilization}
\label{sec:methods-other}

E-3 and E-4 are PPI\citep{angelopoulos2023a} with the identity predictor and the uniform weight; they share a point estimate, and their observation-level and CR1 variances isolate the effect of variance accounting under panel dependence. E-6 is the HT-weighted rectifier (Horvitz--Thompson form of IPW-PPI), which follows the design-based logic of \citet{egami2023} and \citet{datta2025} without a cross-fitted calibration. Because the labeled units' machine Gram matrix enters $\widehat A$ with weights $1/\pi_{s_i}$, its rectified system can be nearly singular when few units are labeled. Regression calibration, E-7, imputes a design-weighted calibration of $Z_H$ for every unit-period and runs the within regression on the imputation; no human label enters its second stage. E-9, the historical CDA, combines post-stratified weights with a spectral floor on the full rectified Gram matrix, a cluster jackknife and Satterthwaite degrees of freedom\citep{satterthwaite1946}; the floor is not coding-invariant, and E-9 is retained only as a comparator.

Target-direction stabilization (TDS) addresses near-singularity in the target direction. Let $s = 1/(\widehat A^{-1})_{11}$ be the target-direction Schur information of $\widehat A$, and $s_M > 0$ the same quantity for the full-sample prediction design. TDS replaces $s$ by
\begin{equation}
s_\delta=\max\{s,\delta s_M\},\qquad \delta=0.10,
\label{eq:tds}
\end{equation}
and solves (\ref{eq:estimating}) in Schur form. Only the target diagonal entry of $\widehat A$ changes, the estimate is unchanged whenever $s \ge \delta s_M$, and TDS is coding-invariant because $s$, $s_M$ and the target coefficient are invariant to nonsingular reparametrizations of the nuisance regressors. It leaves the rectifier weights unchanged and is not a correction for informative-validation bias. TDS stabilizes the point estimate, not the inference. Its interval is the CR1 interval with the stabilized matrix as bread. HT-TDS-I applies TDS to E-6 and PS-TDS-I to the post-stratified identity-predictor rectifier; the floor $\delta = 0.10$, fixed before the final study, is the only one evaluated.

\subsection{Inference and eligibility}
\label{sec:methods-inference}

Unless Table~\ref{tab:procedures} states otherwise, standard errors are CR1 sandwiches clustered by unit, with the factor $N/(N-1)$ as the only small-sample adjustment; calibration coefficients and rectifier weights are treated as fixed. That is correct for the Horvitz--Thompson weight, but the uniform, H\'ajek and post-stratified weights divide by a realized quantity, and this random normalization adds a term to the influence function that the CR1 sandwich omits; for E-5 and E-12c the fitted calibration adds another. Linearized standard errors that include both terms (Supplementary Section~S2.5) were evaluated after the frozen study, together with small-cluster intervals (Section~\ref{sec:results-postfrozen}). A replication fails for a procedure if it does not converge, gives a singular or invalid covariance or a non-finite estimate, or violates a pre-specified eligibility rule, such as at least ten labeled units (two per fold) for the cross-fitted procedures (Supplementary Section~S2.8). Failures are excluded and reported by type, and procedure--cell combinations with failure rates above 5\% are reported conditional on success. The rules bind with appreciable probability only under sparse validation: with nine expected labeled units, the probability that fewer than ten units are labeled is 0.587. No substitute was constructed for E-10 or E-13.

\section{Simulation design}
\label{sec:design}

\paragraph{Prospective freezing.} Every element of the final study, FINAL\_V1, was fixed in a pre-run record sealed on 3 November 2026, before any replication was generated: the data-generating process, configurations, replication counts, procedures, eligibility rules, seeds, performance measures, hypotheses and the rules for interpreting them. Pre-performance gates checked dependency integrity, bit-for-bit reproduction and coding invariance; all passed except the validation gate of E-10. No configuration or procedure was added or dropped after results were seen, and every computed procedure is reported. The study was not publicly preregistered. Supplementary Section~S3 gives the full ADEMP specification and the development history.

\paragraph{Baseline and modules.} The baseline has $N = 300$, $T = 8$, intraclass correlation (ICC) 0.30, $\rho_e = 0.60$, $\kappa = 0$, $\tau = 0.10$, $\pi = (0.15, 0.30, 0.60)$, $\sigma_e = 0.55$, $\lambda_1 = (1.20, 1.05, 0.45)$ and $\gamma_W = 0.15$, with $\gamma_W = 0$ companions for size. The primary grid crosses ICC $\in \{0.10, 0.30, 0.50\}$, $\rho_e \in \{0, 0.60\}$, $\kappa \in \{0, 0.60\}$ and $\gamma_W \in \{0.15, 0\}$ (24 cells). Experiment~1, a contamination ladder, crosses $\kappa \in \{0, 0.15, \ldots, 0.90\}$ with $\rho_e \in \{0, 0.60\}$ (28 cells). Experiment~2 crosses uniform ($\pi_s = 0.35$) or unequal validation with $\tau \in \{0, 0.30\}$ at $\kappa = 0$, with a constant-loading arm (10 cells). Experiment~3 varies $T \in \{4, 6, 8, 10, 12, 16\}$ at $\rho_e = 0$ with $\bar\kappa \in \{0, 0.60\}$ (12 cells). Experiment~4 crosses $f \in \{0.03, 0.05, 0.10, 0.20, 0.35, 0.50\}$ (9 to 150 expected labeled clusters) with $\sigma_e \in \{0.15, 0.25, 0.35, 0.55, 0.80\}$, plus a uniform-validation pair (62 cells). A stress grid makes sixteen one-factor departures, including validation intensities from 34.65 to 210 expected labeled clusters (34 cells), and a dissociation module follows agreement, predictive value and naive bias for $\kappa \in \{0, 0.2, \ldots, 1.0\}$ (6 cells). The modules contain 176 cells, and the 20 configurations needed by more than one module are generated once, so the study comprises 149 configurations and 567,000 panel replications: 5,000 per cell, except 2,000 in the Experiment-4 grid and 1,000 in the dissociation module. All procedures use the same panel in each replication, and configurations that differ only in $\kappa$ share their draws. The hypotheses of Experiment~5, a development study of the design-aware cross-fitted rectifiers, are re-evaluated with their frozen rules on 32 of the configurations.

\paragraph{Prospective tests and confirmatory re-estimates.} The reconstruction of an earlier simulation and the development studies that followed it had already run some FINAL\_V1 configurations on other seeds: the 24 primary cells, the $\rho_e = 0.60$ arm of the ladder, the stress cells for $\tau$ (which are also the unequal-validation cells of Experiment~2) and for $N$, and the baseline pair of Experiment~4. Results for these configurations are confirmatory re-estimates on fresh seeds; they guard against seed-specific chance, not against design choices made after development results were seen. All other configurations are prospective tests, among them the $\rho_e = 0$ ladder points other than $\kappa = 0$ and 0.60, the uniform-validation and constant-loading cells of Experiment~2, 11 of the 12 cells of Experiment~3 and 60 of the 62 cells of Experiment~4. Development results also shaped the design: E-12a, E-12b, E-12c, E-6H and the TDS procedures were added before the study was frozen, partly in response to them. Supplementary Table~S1 gives the status of each of the 32 pre-specified hypotheses.

\paragraph{Performance measures.} Bias and RMSE are measured against $\theta_0$, coverage refers to nominal 95\% intervals, and $\RRMSE = \mathrm{RMSE}(\text{procedure})/\mathrm{RMSE}(\text{E-2})$ is computed on paired replications. By bands fixed before the run, coverage from 0.940 to 0.960 is near-nominal, from 0.920 to below 0.940 mild undercoverage, below 0.920 material undercoverage and above 0.960 conservative. A procedure is centered if $|\text{bias}| \le 3$ Monte Carlo standard errors (MCSE), shows a small but detectable displacement if $3\,\mathrm{MCSE} < |\text{bias}| < 0.02$, and is materially displaced if $|\text{bias}| \ge 0.02$; Type I error is inflated above $0.05 + 3\,\mathrm{MCSE}$. At 5,000 replications the MCSE of a 0.95 coverage estimate is about 0.0031. An entry is tail-driven if its RMSE is unstable across batches of replications or dominated by a single replication. REFUTED requires a hypothesis's own refutation criterion; NOT SUPPORTED means that a predicted clause fails without that criterion being met.

\paragraph{Analyses after the frozen study.} After the frozen study was complete, we examined further questions about variance estimation, contamination, competing methods, validation strata and small-cluster intervals, two of which we first checked with diagnostics on panels of the frozen study. The analyses were specified in a plan fixed on 13 November 2026, before any of them was run on production panels, and are reported separately (Section~\ref{sec:results-postfrozen} and Supplementary Section~S8); they change no FINAL\_V1 hypothesis classification. Where they re-examine a configuration of the frozen study they use its production panels and folds, and new random draws come from a separate seed namespace.

\section{Main results}
\label{sec:results}

Outcomes of pre-specified hypotheses are cited by their protocol labels (Supplementary Table~S1); Supplementary Section~S4 reports the secondary comparisons.

\subsection{Informative validation generates selected-mixture centering bias}
\label{sec:results-mechanism}

Table~\ref{tab:primary} summarizes the 12 non-null cells of the primary grid, where validation is unequal and slopes differ modestly across strata ($\tau = 0.10$). The unweighted cross-fitted rectifier E-5 is materially displaced in every cell (mean bias $+0.0354$), its coverage (0.877--0.902) is material undercoverage throughout, and its Type I error is 0.097, yet its RMSE (0.0618) is smaller than that of labeled-only IPW (0.0658): RMSE does not rank procedures by validity. E-12a, which differs from E-5 only in the rectifier weight, is centered in 10 of the 12 cells, whereas the negative control E-12c, which weights the fit but not the rectifier, behaves like E-5. The two PPI specifications share a point estimate with a small but detectable displacement (mean bias $+0.0067$). The observation-level SE of E-3 understates the empirical SE (0.0611 against 0.0651), and E-3 covers below 0.940 in 6 of the 12 cells, whereas the unit-clustered SE of E-4 overstates it (median coverage 0.970), because the variance calculation treats the uniform normalization as fixed (Section~\ref{sec:results-postfrozen}).

\begin{table}[t]
\caption{Primary grid: the 12 non-null cells (ICC $\times$ $\rho_e$ $\times$ $\kappa$, other factors at the baseline), 5,000 replications per cell; Type I error from the 12 null companions. Cell means of bias, median bias, empirical and mean estimated SE, RMSE and median interval width; median, minimum and maximum of coverage across cells; mean rejection rates.}
\label{tab:primary}
\footnotesize\setlength{\tabcolsep}{0pt}\renewcommand{\arraystretch}{1.05}
\begin{tabular*}{\textwidth}{@{\extracolsep{\fill}}lrrrrrrrrrrr@{}}
\toprule
 & & & & & & \multicolumn{3}{c}{Coverage} & & & \\
\cmidrule(lr){7-9}
Code & Bias & Med.\ bias & Emp.\ SE & Mean SE & RMSE & med. & min & max & Width & Type I & Power\\
\midrule
E-1 & $-$0.0826 & $-$0.0825 & 0.0220 & 0.0221 & 0.0864 & 0.016 & 0.001 & 0.812 & 0.087 & 0.310 & 0.665\\
E-2 & +0.0012 & +0.0010 & 0.0658 & 0.0644 & 0.0658 & 0.942 & 0.940 & 0.947 & 0.252 & 0.058 & 0.641\\
\addlinespace[2pt]
E-3 & +0.0067 & +0.0055 & 0.0651 & 0.0611 & 0.0656 & 0.940 & 0.927 & 0.946 & 0.236 & 0.066 & 0.732\\
E-4 & +0.0067 & +0.0055 & 0.0651 & 0.0687 & 0.0656 & 0.970 & 0.961 & 0.974 & 0.264 & 0.039 & 0.663\\
\addlinespace[2pt]
E-5 & +0.0354 & +0.0351 & 0.0507 & 0.0506 & 0.0618 & 0.892 & 0.877 & 0.902 & 0.197 & 0.097 & 0.950\\
E-12a & +0.0016 & +0.0015 & 0.0555 & 0.0549 & 0.0555 & 0.944 & 0.937 & 0.948 & 0.213 & 0.056 & 0.775\\
E-12b & +0.0015 & +0.0014 & 0.0552 & 0.0547 & 0.0553 & 0.945 & 0.938 & 0.950 & 0.212 & 0.056 & 0.778\\
E-12c & +0.0343 & +0.0341 & 0.0506 & 0.0505 & 0.0612 & 0.896 & 0.881 & 0.906 & 0.197 & 0.093 & 0.948\\
\addlinespace[2pt]
E-6 & +0.0096 & +0.0019 & 0.1076 & 0.1068 & 0.1081 & 0.969 & 0.961 & 0.982 & 0.330 & 0.023 & 0.412\\
HT-TDS-I & +0.0097 & +0.0019 & 0.0971 & 0.0963 & 0.0976 & 0.969 & 0.961 & 0.982 & 0.330 & 0.023 & 0.412\\
E-7 & +0.0268 & +0.0267 & 0.0586 & 0.0590 & 0.1029 & 0.887 & 0.063 & 0.946 & 0.230 & 0.309 & 0.665\\
E-9 & +0.0028 & +0.0007 & 0.0844 & 0.0865 & 0.0844 & 0.973 & 0.967 & 0.978 & 0.339 & 0.026 & 0.394\\
\bottomrule
\end{tabular*}
\par\smallskip\parbox{\textwidth}{\footnotesize\textit{Note.} Largest MCSE (joint bootstrap, $B = 2{,}000$) over the procedures other than E-6: bias 0.0005; RMSE 0.0008; median coverage 0.0026, minimum 0.0036, maximum 0.0045; Type I error 0.0016; power 0.0028. For E-6 the MCSE of the empirical SE and of the RMSE is 0.0055; E-6 is tail-driven in 3 of the 12 cells and HT-TDS-I in none. No procedure fails in more than 5\% of replications in any primary cell. E-8, E-6H, PS-TDS-I and HT-TDS-CF, and robust measures for every procedure, are in Supplementary Table~S2.}
\end{table}

\begin{figure}[t]
\centering
\includegraphics{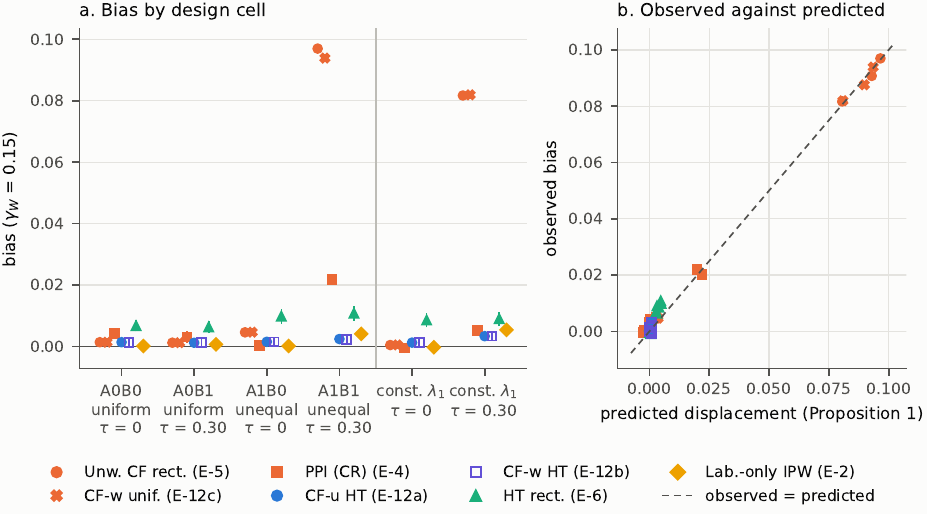}
\caption{Experiment~2 ($\kappa = 0$, $\rho_e = 0.60$, ICC 0.30, $\gamma_W = 0.15$; 5,000 replications per cell): uniform (A0) or unequal (A1) validation $\times$ $\tau \in \{0, 0.30\}$, with the constant-loading arm. (a) Bias per cell, bars $\pm 1.96$ MCSE. (b) Observed bias against the selected-mixture displacement predicted by Proposition~\ref{prop:selection}, evaluated replication by replication, in all ten Experiment-2 cells, null companions included.}
\label{fig:mechanism}
\end{figure}

Experiment~2 isolates the mechanism (Figure~\ref{fig:mechanism}) by crossing uniform validation ($\pi_s = 0.35$, so $q_s = p_s$) or unequal validation with homogeneous ($\tau = 0$) or heterogeneous ($\tau = 0.30$) slopes at $\kappa = 0$. E-5 is essentially centered under uniform validation ($+0.0014$ and $+0.0012$ for $\tau = 0$ and 0.30) and slightly displaced under unequal validation with homogeneous slopes ($+0.0046$). With unequal validation and heterogeneous slopes its bias is $+0.0970$ (MCSE 0.0007), about two-thirds of $\gamma_W$ (H2.1 SUPPORTED). Evaluating (\ref{eq:selectionbias}) in each replication at $\theta_0$, with the realized rectifier stratum shares and the stratum corrections of E-5's own fitted rule, and mapping it to the coefficient scale predicts $+0.0965$ (MCSE 0.0003), a ratio of 1.004 (H2.3 SUPPORTED; Figure~\ref{fig:mechanism}b). For the coefficient of interest the stratum corrections are $-0.52$, $-0.02$ and $+0.64$ when $\tau = 0.30$ but $-0.03$, $-0.02$ and $+0.01$ when $\tau = 0$, while the unweighted rectifier weights the strata as $q = (0.14, 0.29, 0.57)$. In the constant-loading arm E-5 is centered at $\tau = 0$ ($+0.0005$) and displaced at $\tau = 0.30$ ($+0.0817$, predicted $+0.0806$), so slope heterogeneity suffices once validation is unequal.

The displacement disappears when the rectifier carries the design weight. For E-12a and E-12b the difference between unequal and uniform validation is at most 0.0012 (MCSE 0.0010) for either $\tau$ (H2.4b SUPPORTED), and their coverage is 0.939--0.959 in all six cells. The negative control E-12c follows E-5 (H2.5 SUPPORTED), with a displacement of $+0.0939$ against a predicted $+0.0935$: weighting the fit alone removes almost none of the displacement. E-4, which uses the uniform weight without cross-fitting, is displaced by $+0.0219$ (predicted $+0.0199$). Exposure to the mechanism therefore comes from a rectifier weight that ignores the validation design, with or without cross-fitting; design-valid rectification, rather than cross-fitting itself, determines population centering. The displacement turns directly into interval failure: E-5 covers 0.958 under uniform validation with $\tau = 0.30$ but 0.510 under unequal validation. H2.2 is NOT SUPPORTED only because E-5's coverage in the uniform cell with $\tau = 0$, 0.9396, lies 0.0004 below the pre-set threshold of 0.940. In the stress grid, increasing $N$ from 250 to 600 lowers E-5's coverage from 0.882 to 0.805, as Corollary~\ref{cor:coverage} predicts, whereas E-12a and E-12b change little (0.941 to 0.937 and 0.943 to 0.937). The Experiment-5 re-evaluation confirms the classifications obtained during development (H5.1--H5.3 SUPPORTED; Supplementary Figure~S1). The unequal-validation and stress cells are confirmatory re-estimates; the uniform-validation cells and the constant-loading arm, which isolate the mechanism, are prospective.

\subsection{Design-aware cross-fitted rectifiers restore centering and improve efficiency}
\label{sec:results-efficiency}

In the primary grid, E-12a and E-12b are as well centered as E-2 (each is centered in 10 of the 12 cells) and more precise. Their coverage is near-nominal in 11 cells and mildly below 0.940 in one (0.937 and 0.938), their RMSE is 0.0555 and 0.0553 against 0.0658, their $\RRMSE$ is 0.82--0.87 in every non-null cell with a bootstrap 95\% interval below 1 in each (Table~\ref{tab:efficiency}), and at a Type I error of 0.056, against 0.058, their power is 0.775 and 0.778, against 0.641. These cells had been run during development, so the gains are confirmatory re-estimates.

\begin{table}[t]
\caption{Efficiency relative to labeled-only IPW (E-2): $\RRMSE$ on paired replications. Primary grid: range over the 12 non-null cells and number of cells whose bootstrap 95\% interval lies below or above 1. Experiment~4 ($\gamma_W = 0.15$): baseline cell ($f = 0.35$, $\sigma_e = 0.55$) and its classification; uniform-validation cell; unflagged grid cells classified as paying; and, at the baseline, width at matched coverage relative to E-2 and power at matched size.}
\label{tab:efficiency}
\footnotesize\setlength{\tabcolsep}{0pt}\renewcommand{\arraystretch}{1.05}
\begin{tabular*}{\textwidth}{@{\extracolsep{\fill}}llrlrrrr@{}}
\toprule
 & \multicolumn{2}{c}{Primary grid} & \multicolumn{5}{c}{Experiment 4}\\
\cmidrule(lr){2-3}\cmidrule(l){4-8}
 & & & \multicolumn{2}{c}{Baseline} & Uniform & Grid & \\
\cmidrule(lr){4-5}
Code & $\RRMSE$ range & CI $<1$\,/\,$>1$ & $\RRMSE$ & Class & $\RRMSE$ & pays & Matched width; power\\
\midrule
E-12a & 0.823--0.874 & 12\,/\,0 & 0.831 (0.009) & pays & 0.866 (0.006) & 20\,/\,20 & 0.844 (0.016); 0.8430 (0.0103)\\
E-12b & 0.817--0.872 & 12\,/\,0 & 0.827 (0.010) & pays & 0.866 (0.006) & 20\,/\,20 & 0.839 (0.017); 0.8495 (0.0119)\\
\addlinespace[2pt]
E-5 & 0.894--0.967 & 12\,/\,0 & 0.955 (0.017) & pays & 0.869 (0.006) & 17\,/\,20 & 0.938 (0.024); 0.9565 (0.0059)\\
E-4 & 0.941--1.067 & 4\,/\,4 & 0.986 (0.022) & indet. & 1.266 (0.018) & 14\,/\,26 & 0.908 (0.027); 0.8205 (0.0115)\\
\addlinespace[2pt]
E-6 & 1.410--2.575 & 0\,/\,12 & 1.523 (0.055) & E-2 better & 1.375 (0.022) & 0\,/\,26 & 1.189 (0.046); 0.6280 (0.0238)\\
HT-TDS-I & 1.368--1.619 & 0\,/\,12 & 1.523 (0.055) & E-2 better & 1.375 (0.022) & 0\,/\,26 & 1.189 (0.046); 0.6280 (0.0238)\\
PS-TDS-I & 1.239--1.390 & 0\,/\,12 & 1.293 (0.029) & E-2 better & 1.272 (0.018) & 1\,/\,20 & 1.150 (0.036); 0.6210 (0.0248)\\
E-9 & 1.212--1.358 & 0\,/\,12 & 1.265 (0.028) & E-2 better & 1.246 (0.018) & 2\,/\,15 & 1.149 (0.038); 0.5800 (0.0277)\\
\addlinespace[2pt]
E-2 & 1 (ref.) & -- & 1 (ref.) & -- & 1 (ref.) & -- & 1 (width 0.238); 0.6635 (0.0194)\\
\bottomrule
\end{tabular*}
\par\smallskip\parbox{\textwidth}{\footnotesize\textit{Note.} Bootstrap MCSEs ($B = 2{,}000$) in parentheses. Class: bootstrap 95\% interval for $\log\RRMSE$ entirely below 0 (pays), entirely above 0 (E-2 better), otherwise indeterminate. A grid cell is flagged, and excluded, when the procedure or E-2 fails in more than 5\% of samples, so the number of unflagged cells differs by procedure; for the cross-fitted procedures every cell with $f \le 0.05$ is flagged. In the uniform-validation cell the matched-coverage width ratio of E-12a and E-12b is 0.851 and their size-adjusted power 0.902, against 0.808 for E-2. Cell-level values: Supplementary Table~S5.}
\end{table}

\begin{figure}[t]
\centering
\includegraphics{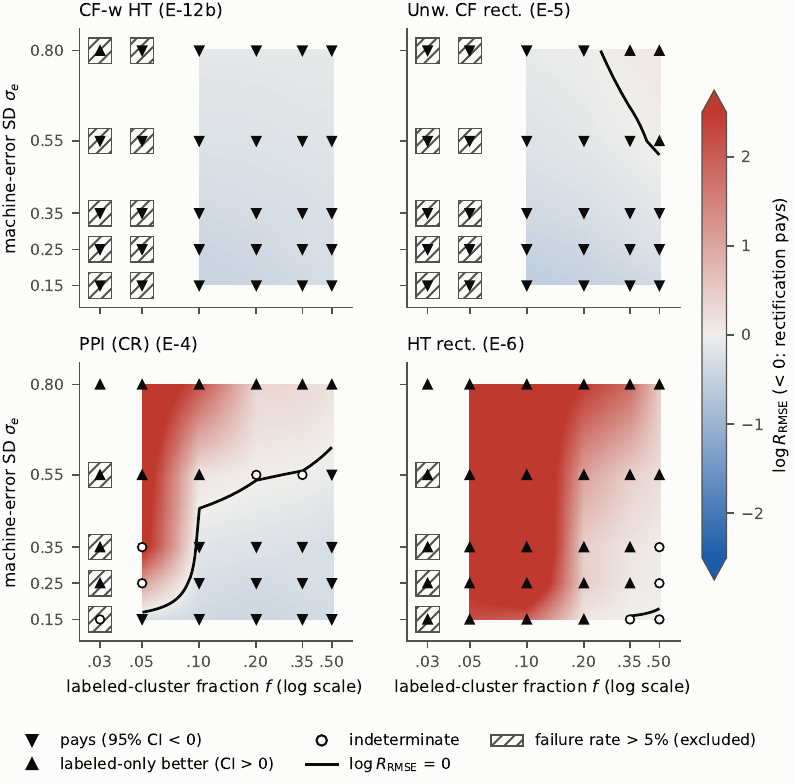}
\caption{Experiment~4 ($\gamma_W = 0.15$, 2,000 replications per cell): $\log\RRMSE$ over $f$ (log scale) and $\sigma_e$ for E-12b, E-5, E-4 and E-6. Shading: interpolation over rectangles with four unflagged corners; black line: $\log\RRMSE = 0$; markers: classification by the bootstrap 95\% interval; hatched: failure rate above 5\% (excluded). E-12a (classified as E-12b in every cell), HT-TDS-I, PS-TDS-I and E-9: Supplementary Figure~S2; null companions: Supplementary Figure~S3.}
\label{fig:efficiency}
\end{figure}

Experiment~4 maps the comparison over the expected labeled-cluster fraction and the machine-error SD (Figure~\ref{fig:efficiency}), excluding cells in which a procedure or E-2 fails in more than 5\% of samples (for the cross-fitted procedures, every cell with $f \le 0.05$). E-12a and E-12b are classified ``rectification pays'' in all 20 unflagged cells, with ratios of 0.831 and 0.827 at the baseline and 0.866 in the uniform-validation cell, which had not been run before; at matched empirical coverage and size they are narrower and more powerful than E-2 (Table~\ref{tab:efficiency}), and they are narrower than E-2 at every validation intensity of the stress grid (Supplementary Table~S6). Under the rule fixed in advance for H4.2, labeled-only analysis is therefore no longer described as the more efficient analysis but is retained as a reporting requirement; the E-10 part of H4.2 could not be evaluated.

The other rectified procedures do not share this behavior: E-5 pays in 17 of its 20 unflagged cells, but as a materially displaced estimator, E-4 in 14 of 26, mainly where machine error is small, and the identity-predictor rectifiers almost never (E-6 and HT-TDS-I in none of 26 unflagged cells, PS-TDS-I in 1 of 20 and E-9 in 2 of 15). The calibration accounts for the difference: it rescales the demeaned machine covariate toward the human construct, so the two moments of a labeled unit nearly cancel in the rectifier while the first moment carries the information of the unlabeled majority. H4.3, which predicted that the crossover boundary would move toward larger $f$ as machine error falls, is SUPPORTED for E-5 and NOT SUPPORTED for the other seven rectified procedures. These efficiency statements are specific to the studied data-generating process and validation designs and do not establish that design-aware cross-fitted rectification dominates labeled-only analysis in general.

\subsection{Temporal contamination can invalidate inference while predictive value rises}
\label{sec:results-contamination}

\begin{figure}[t]
\centering
\includegraphics{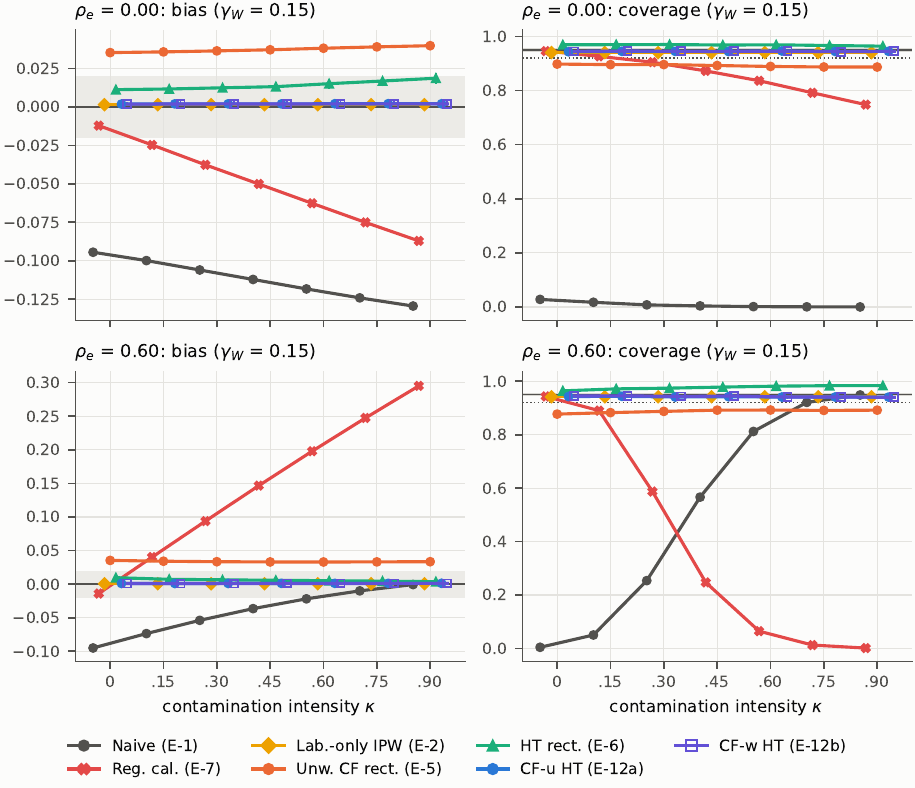}
\caption{Experiment~1: bias and coverage along the contamination ladder at ICC 0.30, $\rho_e = 0$ (top) and 0.60 (bottom), $\gamma_W = 0.15$, 5,000 replications per point on common random numbers. Gray bands: $|\text{bias}| < 0.02$ and $0.95 \pm 1.96$ MCSE; dotted line: 0.920; bars $\pm 1.96$ MCSE. Type I error, SE ratios and the other procedures: Supplementary Figures~S6 and~S7.}
\label{fig:ladder}
\end{figure}

Experiment~1 raises the contamination loading from 0 to 0.90 under the primary validation design, with serially independent or dependent disturbances and common random numbers along each ladder (Figure~\ref{fig:ladder}; Supplementary Table~S7). Regression calibration deteriorates sharply. At $\rho_e = 0.60$ its bias rises monotonically from $-0.014$ at $\kappa = 0$ to $+0.295$ at $\kappa = 0.90$, its coverage falls from 0.943 to 0.001, and its Type I error rises from 0.058 to 0.998. At $\rho_e = 0$, where only the demeaning channel of Proposition~\ref{prop:leakage} operates, the change is smaller and of the opposite sign, from $-0.012$ to $-0.087$, and coverage falls from 0.946 to 0.748 (H1.2 SUPPORTED). Because the contaminated measurement enters the imputed regressor of every unit, the damage reaches the whole sample. Label-anchored procedures with design-unbiased weights remain centered: at every $\kappa$ under both regimes, E-12a and E-12b have $|\text{bias}| \le 0.0021$, coverage between 0.940 and 0.946 and Type I error between 0.056 and 0.063 (H1.3b SUPPORTED), and E-6, E-8 and E-9 keep $|\text{bias}|$ below 0.02 (H1.3 SUPPORTED). E-5 and E-12c carry their validation-design displacement, which changes by at most 0.005 along either ladder, so their undercoverage is an informative-validation failure, not a contamination failure.

Contamination can also make a biased estimate look acceptable. With $\rho_e = 0.60$ the naive bias rises from $-0.095$ toward zero and the naive coverage from 0.004 to 0.949 at $\kappa = 0.90$, because positive contamination bias partly cancels negative attenuation bias; in the null companions the same contamination drives its Type I error to 0.999. The bias does not change sign on $[0, 0.90]$: extrapolation places the zero crossing at $\kappa^{*} = 0.912$ (bootstrap 95\% interval $[0.902, 0.923]$), so H1.1 is REFUTED by its range clause. H1.4, that the mean estimated SE tracks the empirical SE within 10\% for E-4, E-6, E-8 and E-9, is REFUTED in two cells (Supplementary Section~S4.5).

Experiment~3 tested the proposed $1/T$ law at $\rho_e = 0$ for $T = 4$ to 16, holding the mean loading at $\bar\kappa = 0.60$ and pairing each contaminated cell with an uncontaminated control. The naive displacement is negative and detectable at every $T$, from $-0.0441$ at $T = 4$ to $-0.0269$ at $T = 16$, but it does not decay as $1/T$: $T|d(T)|$, which the law would hold flat, rises from 0.176 to 0.431, and the weighted regression of $\log|d(T)|$ on $\log T$ has slope $-0.379$ with 95\% interval $[-0.389, -0.370]$, which excludes $-1$. H3.2 is REFUTED, and with it the scaling clause of H3.1b. Because the naive bias in the uncontaminated arm also varies with $T$ (H3.4 REFUTED), the experiment does not isolate the demeaning channel (Supplementary Table~S8 and Figure~S8). The independent-shock control of Section~\ref{sec:results-postfrozen} separates the leakage-specific part.

Predictive performance does not reveal these failures. In the dissociation module, as $\kappa$ rises from 0 to 1.0, the incremental out-of-sample $R^2$ of the machine covariate rises from 0.19 to 2.21 percentage points, while its agreement with the human construct falls (quadratic weighted kappa from 0.726 to 0.670) and the naive bias moves from $-0.096$ to $+0.004$ (Supplementary Table~S11 and Figure~S9). The measurement with the highest predictive value has the lowest agreement with the construct and yields the naive coefficient closest to its target only because two biases cancel. These results are descriptive; no test, threshold or detection rate was defined.

\subsection{Stabilization controls numerical instability, but sparse validation remains difficult}
\label{sec:results-sparse}

The identity-predictor Horvitz--Thompson family has a numerical problem distinct from the bias mechanisms. Under sparse validation the target-direction Schur information of its rectified system, $s/(NT)$, is below 0.05 in up to 33\% of replications and negative in up to 29\%, and nearly singular solves produce extreme estimates: E-6 is tail-driven in 61 of the 170 procedure--cell entries in which it is evaluated, and at 34.65 expected labeled clusters its RMSE is 12.11 although its MAD-based SD is 0.142. TDS controls these consequences without changing how often near-singularity occurs. HT-TDS-I is tail-driven in 4 of 159 entries, and in the Experiment-4 cell with $f = 0.03$ and $\sigma_e = 0.55$ its RMSE is 0.868, against 23.8 for E-6. HT-TDS-I covers at least 0.951 in all 30 non-null cells of the Experiment-4 grid (H4.4b SUPPORTED for HT-TDS-I), but only because its intervals are wide, and its mean error is materially displaced in 18 of the 31 non-null Experiment-4 cells. The cross-fitted rectifiers do not show the instability: for E-12a, E-12b and E-12c, $s/(NT)$ is never below 0.05, no entry is tail-driven, and the largest RMSE of E-12a or E-12b anywhere in the study is 0.195. TDS is thus a numerical device for the identity family; the correction for informative-validation bias comes from the design-unbiased rectifier weight (Supplementary Section~S5).

Sparse validation remains a problem for inference. Across the primary grid, the ladder, Experiment~2 and the stress and validation-intensity conditions, the coverage of E-12a and E-12b is near-nominal or mildly below nominal (0.929--0.959), lowest at 34.65 and 52.5 expected labeled clusters. In the four Experiment-4 cells with $f \le 0.05$ (9 or 15 expected labeled clusters) and $\sigma_e \ge 0.55$, their coverage is 0.895--0.922, material undercoverage in three of the four, so H4.4b is REFUTED for E-12a and E-12b. These results are conditional on successful evaluation, since the eligibility rule excludes the cross-fitted procedures in 58--60\% of samples at $f = 0.03$, and conditional on success E-12a and E-12b are materially displaced in three of the five cells with $f = 0.03$. The benchmark offers no refuge: E-2 shows material undercoverage in all ten Experiment-4 cells with $f \le 0.05$ (0.893--0.918), and across modules its Type I error is inflated in 37 of 78 null cells, against 18 for E-12a. The frozen study evaluated no small-cluster correction, so the coverages reported here are those of CR1 intervals with normal critical values and should not be described as nominal; Section~\ref{sec:results-postfrozen} evaluates two corrections.

\subsection{Analyses after the frozen study}
\label{sec:results-postfrozen}

These analyses were specified after the FINAL\_V1 results were known (Section~\ref{sec:design}); Supplementary Section~S8 reports them in full.

\paragraph{Variance with a random normalization.} Linearizing the uniform, H\'ajek and post-stratified normalizations (Supplementary Section~S2.5) removes the excess in the frozen-study standard errors of the identity-predictor rectifiers. For E-4 the mean standard error falls from 0.0687 to 0.0652, against an empirical SD of 0.0651, and median coverage from 0.970 to 0.954; E-6H and PS-TDS-I behave in the same way. The conservative coverage of E-4 in Table~\ref{tab:primary} therefore reflects the variance calculation, not the behavior of clustered PPI. The standard errors of E-5 and E-12c barely change, and their undercoverage remains (median coverage 0.892 and 0.897). For E-12a and E-12b the frozen-study standard errors agree with the linearized ones and, within 0.0010, with a pairs cluster bootstrap that recomputes the labeled count, weights, folds and calibration in each resample, as Proposition~\ref{prop:crossfit} implies.

\paragraph{Leakage and added measurement error.} A variance-matched independent shock, added to the latent index with the same loading schedule, separates leakage from added measurement error. Regression calibration absorbs the independent shock (in the non-null cells, displacement at most 0.0004 and coverage 0.943--0.948), so its failure in Section~\ref{sec:results-contamination} is entirely leakage; for the naive estimator the independent shock adds an attenuation of about $-0.010$ at $\kappa = 0.90$, which is part of the displacement reported in Section~\ref{sec:results-contamination}. In Experiment~3 the leakage-specific displacement of the naive estimator decays from $-0.0329$ at $T = 4$ to $-0.0156$ at $T = 16$, with a log-log slope of $-0.557$ (95\% interval $[-0.574, -0.540]$): the $1/T$ law is refuted for the leakage-specific part as well as for the combined displacement.

\paragraph{Competing methods.} In six representative cells and their null companions, the predict-then-debias (PTD) estimator of \citet{kluger2025} and the design-weighted, power-tuned PPI++ (E-10w) behaved much like E-12a and E-12b: all four had $|\text{bias}| \le 0.0053$, coverage 0.923--0.961 and Type I error 0.041--0.074, and $R_{\mathrm{RMSE}}$ was 0.721--0.865 for E-10w, 0.696--0.879 for PTD and 0.693--0.872 for E-12a and E-12b, with no procedure best in every cell. Our PTD implementation was not checked against the authors' R package. The efficiency gains of Section~\ref{sec:results-efficiency} therefore belong to design-weighted use of the machine measurement rather than to cross-fitting in particular.

\paragraph{Strata observable before annotation.} With tertiles of the unit mean of the machine score, or of a noisy proxy of the construct with reliability 0.5, in place of the oracle strata, the displacement of E-5 falls from $+0.0345$ to $+0.0255$ and $+0.0207$ when $\tau = 0.10$ and from $+0.0977$ to $+0.0758$ and $+0.0600$ when $\tau = 0.30$, and remains material in every case; E-10w, PTD, E-12a and E-12b stay within 0.0044 of the target, with $R_{\mathrm{RMSE}}$ 0.803--0.864 in the non-null cells.

\paragraph{Sparse validation.} In the Experiment-4 cells with $f \le 0.10$, $t(G_S - 1)$ critical values bring the conditional coverage of E-12b to 0.931--0.952, against 0.896--0.935 with normal critical values, while an unrestricted wild cluster score bootstrap undercovers more than CR1. At $f = 0.03$, however, the cross-fitted procedures produce an interval in only 0.415 and 0.416 of samples in the non-null cells, so even with $t$ critical values the probability of obtaining a covering interval is 0.386--0.393. PTD, which needs five labeled units, produces an interval in 0.889 and 0.900 of samples in the same cells, with conditional coverage 0.943--0.944 and Type I error 0.061--0.073.

\section{Implications for applied work}
\label{sec:discussion}

The results point to five requirements for applied work in finance and business that uses AI-generated covariates. Each follows from a mechanism isolated above and is scoped to the implementations and design studied; none ranks estimator families in general.
\begin{enumerate}[leftmargin=*,label=\arabic*.]
\item \emph{Use the validation design in the rectifier.} Stratify on variables observed for every firm before selection, record the inclusion probability of every validated firm, and use it in the rectifier, not only in the calibration. A uniformly weighted rectifier is centered on the labeled firms' mixture of strata, also when the strata are built from the machine score or a noisy proxy of the construct; a larger panel does not cure the problem, and at moderate $N$ a displacement that is small relative to its standard error can leave coverage close to nominal, as it did for E-4. With post-stratified weights, report the realized stratum counts, since these weights fail when a stratum has no labeled cluster.
\item \emph{Estimate uncertainty at the firm level.} Repeated firm-years of a labeled firm do not provide independent correction information: the observation-level standard error of E-3 was too small. Cluster standard errors by firm, and plan annotation budgets in labeled firms rather than labeled rows.
\item \emph{Report a design-weighted labeled-only benchmark.} In the studied designs the design-aware cross-fitted rectifiers, predict-then-debias and a design-weighted, tuned PPI++ improved on it, whereas the identity-predictor rectifiers almost never did; the gain depends on how closely the calibrated prediction tracks the human construct and has to be demonstrated in each application.
\item \emph{Audit temporal integrity before interpreting historical measurements.} Knowledge cutoffs and retrieval filters do not guarantee that a model lacks post-date knowledge, and a within-firm specification does not neutralize leakage. An audit should include dated factual probes, a positive leakage control, point-in-time models where feasible, and a comparison of predictive gain with agreement with human labels. Label-anchored procedures with design-unbiased weights are preferable when leakage cannot be ruled out, although this evidence comes from a single contamination mechanism.
\item \emph{Label enough firms, and use small-sample critical values.} With very few labeled clusters, CR1 intervals with normal critical values did not deliver reliable coverage, the labeled-only benchmark included, and the cross-fitted procedures could not be computed in most samples; $t(G_S - 1)$ critical values improved conditional coverage, and predict-then-debias produced an interval far more often (Section~\ref{sec:results-postfrozen}). Report the realized number of labeled firms, how often the chosen procedure could be computed, its coverage conditional on computation and, for a stabilized estimator, how often the stabilization binds; do not describe sparse-validation intervals as nominal.
\end{enumerate}
These requirements become concrete in a proposed application to corporate defined-benefit pension risk, in which a language model measures changes in sponsors' risk disclosures and sponsors are validated as whole clusters; Supplementary Section~S7 condenses the protocol and its binding stop-or-redesign gates. It is a proposed use case only: no filings have been collected, no labels coded and no estimates computed.

\section{Limitations and conclusion}
\label{sec:conclusion}

The AI-generated measurement is a stylized parametric process, so the reported magnitudes should not be transferred mechanically to a real corpus without first calibrating the loading heterogeneity, ordinal error structure, cluster dependence and temporal instability against paired human and machine annotations. The validation strata of the frozen study are oracle-defined from the human construct, so its magnitudes are those of a stratifier that is maximally informative about the construct's level; strata built from the machine score or from a noisy proxy were evaluated after the frozen study in two designs only. Temporal contamination is represented by a single mechanism; the panels are balanced and the estimand is linear, so informative attrition lies outside the design; several factors are varied one at a time, and TDS is evaluated at $\delta = 0.10$ only. Under sparse validation only $t(G_S - 1)$ critical values and an unrestricted wild score bootstrap were evaluated, after the frozen study; bias-reduced variances and restricted wild bootstraps were not. Proposition~\ref{prop:crossfit} requires a fixed labeled fraction, the full probability limit of the uniform-weight cross-fitted rectifiers is not derived, Proposition~\ref{prop:leakage} characterizes a covariance rather than a coefficient displacement, and how the displacement scales with panel length is not established. The protocol's E-10 and E-13 were not evaluated, the predict-then-debias and tuned PPI++ comparators were run in twelve cells after the frozen study, and our predict-then-debias implementation was not checked against the authors' software. The paper contains no completed real-data application.

Generated-covariate inference in short clustered panels does not succeed or fail as a single class of methods. Its validity depends on whether the rectifier uses the validation design and whether the machine measurement is temporally clean, and its value on whether the measurement carries enough information to justify a correction estimated from a limited number of labeled clusters. Under informative validation, uniform rectification targets the wrong stratum mixture, and weighting the rectifier, rather than the calibration fit, restores centering; design-weighted procedures, cross-fitted or not, then improved on human labels alone in the designs studied, though not reliably when very few clusters were labeled. Temporal contamination is a separate failure that unit demeaning does not remove and predictive accuracy can conceal. Valid inference therefore requires an auditable chain from point-in-time evidence, through a recorded validation design that the estimator actually uses, to cluster-level uncertainty and a labeled-only benchmark.

\section*{Author contributions}
\noindent\textbf{Yousef Nejatbakhsh:} conceptualization, methodology, software, formal analysis, investigation, data curation, visualization, writing (original draft, review and editing). \textbf{Malihe Aliasgari:} conceptualization, methodology, validation, investigation, writing (review and editing). \textbf{Sina Shokoohyar:} validation, writing (review and editing). \textbf{Reza Kia:} formal analysis, writing (review and editing). \textbf{Mahshid Fahanzadesaadi:} software, writing (review and editing).

\section*{Funding, conflicts of interest and data availability}
\noindent This research received no specific grant from funding agencies in the public, commercial or not-for-profit sectors. The authors declare no competing interests. This study uses simulated data only. The frozen experimental protocol, simulation code, random seed specifications, simulation outputs, and analysis scripts supporting the reported findings are publicly available at \ArchiveLink{} (Supplementary Section~S6).\citep{nejatbakhsh2026repo} The plan, code and summary outputs of the analyses after the frozen study (Supplementary Section~S8) are in the same repository.


\section*{Supporting information}
\noindent Additional supporting information can be found online in the Supporting Information section at the end of this article. The Supplementary Material contains: proofs of Propositions~\ref{prop:selection}--\ref{prop:crossfit} and Corollary~\ref{cor:coverage}, with a lemma on the sign of the leakage covariance under discretization (Section~S1; Proposition~\ref{prop:crossfit} in Section~S1.5); the implementation of all sixteen procedures, their variances, stabilization and eligibility rules (Section~S2); the ADEMP specification, configuration registry and development history (Section~S3); extended results, Tables~S1--S11 and Figures~S1--S9 (Section~S4); numerical diagnostics (Section~S5); reproducibility records, gates, seeds, software and data availability (Section~S6); the protocol of the proposed pension-risk application with its binding gates, Table~S12 (Section~S7); and the analyses run after the frozen study, Tables~S13--S19 (Section~S8): standard errors for random normalizations, an independent-shock control for leakage, the predict-then-debias and design-weighted PPI++ comparators, strata observed before annotation, and small-cluster intervals under sparse validation.

{\small\raggedright

}

\end{document}


\begin{center}
{\large\bfseries Supplementary Material for ``Valid Inference with AI-Generated Covariates in Clustered Business Panels: Informative Validation, Temporal Contamination and Stabilization''\par}
\vspace{0.5em}
{Yousef~Nejatbakhsh, Malihe~Aliasgari, Sina~Shokoohyar, Reza~Kia and Mahshid~Fahanzadesaadi\par}
{\small Corresponding author: Malihe Aliasgari, maliasga@kean.edu\par}
\end{center}

\noindent Equations, sections, tables and figures without the prefix S refer to the main article. Section~\ref{sec:proofs} gives the proofs; Section~\ref{sec:implementation} defines the sixteen evaluated procedures; Section~\ref{sec:design-supp} records the design of the final prospectively frozen study FINAL\_V1; Section~\ref{sec:results-supp} reports extended results (Tables~\ref{tab:S1}--\ref{tab:S11} and Figures~\ref{fig:S1}--\ref{fig:S9}); Section~\ref{sec:diagnostics} collects the numerical diagnostics; Section~\ref{sec:repro} documents reproducibility; Section~\ref{sec:application} condenses the protocol of a proposed financial application, with its binding gates in Table~\ref{tab:S12}, and reports no empirical results; and Section~\ref{sec:postfrozen} reports the analyses run after the frozen study: linearized and bootstrap standard errors for rectifiers with a random normalization (Tables~\ref{tab:S13} and~\ref{tab:S14}), an independent-shock control that separates leakage from added measurement error (Tables~\ref{tab:S15} and~\ref{tab:S16}), the predict-then-debias and design-weighted PPI++ comparators (Table~\ref{tab:S17}), validation strata observed before annotation (Table~\ref{tab:S18}), and interval availability and small-cluster intervals under sparse validation (Table~\ref{tab:S19}).

\section{Proofs}
\label{sec:proofs}

\subsection{Proof of Proposition 1}
\label{sec:proof-prop1}

Throughout this subsection the prediction rule $\widehat Z$ is fixed, with $\widehat Z = Z_L$ for the identity rule. Write $d_i(\theta) = \sum_t\{\psi_{it}(\theta; Z_H) - \psi_{it}(\theta; \widehat Z)\}$ for unit $i$'s moment correction, so that $D_s(\theta) = E\{d_i(\theta) \mid s_i = s\}$. Assume that (A1) the unit records $(Y_i, Z_{H,i}, Z_{L,i}, X_i, s_i)$, each collecting the $T$ periods of unit $i$, are independent and identically distributed, with $E\|d_i(\theta)\|^2 < \infty$ and $p_s = \Pr(s_i = s) > 0$; and that (A2) given the records, the validation indicators $R_i$ are independent Bernoulli variables with success probabilities $\pi_{s_i} > 0$. The argument is stated for fixed population strata; the rank tertiles used in the simulation differ from population tertiles only for a vanishing fraction of units.

\paragraph{Uniform weight.} With $w_i = N/G_S$ the per-unit rectifier is
\begin{equation}
\frac{1}{N}\sum_i R_i\,\frac{N}{G_S}\,d_i(\theta)=\frac{N^{-1}\sum_iR_id_i(\theta)}{N^{-1}\sum_iR_i}.
\label{eq:S-ratio}
\end{equation}
By the law of large numbers and (A2), the numerator converges almost surely to $E\{R_id_i(\theta)\} = E\{\pi_{s_i}d_i(\theta)\} = \sum_sp_s\pi_sD_s(\theta)$ and the denominator to $\sum_sp_s\pi_s > 0$. The ratio therefore converges to $\sum_sq_sD_s(\theta)$ with $q_s = p_s\pi_s/\sum_rp_r\pi_r$, whereas the population correction, the limit of $N^{-1}\sum_id_i(\theta)$, is $E\{d_i(\theta)\} = \sum_sp_sD_s(\theta)$. Their difference is Equation~(6).

\paragraph{Design-unbiased weights.} With $w_i = 1/\pi_{s_i}$, (A2) gives $E\{R_id_i(\theta)/\pi_{s_i}\} = E\{d_i(\theta)\}$, so the Horvitz--Thompson rectifier is unbiased for the population correction at every $N$ and converges to it. The H\'ajek weight $w_i = N\pi_{s_i}^{-1}/\sum_jR_j\pi_{s_j}^{-1}$ divides the Horvitz--Thompson rectifier by $N^{-1}\sum_jR_j/\pi_{s_j}$, which converges to one. For the post-stratified weight $w_i = N_{s_i}/n_{s_i}$, on the event that every $n_s \ge 1$, the rectifier equals $\sum_s(N_s/N)\bar d_s$, where $\bar d_s$ is the mean correction of the labeled units of stratum $s$. Given the strata and the counts, Bernoulli selection within a stratum is exchangeable, so the labeled units of a stratum are a simple random sample of its units; as $n_s \to \infty$ almost surely and $N_s/N \to p_s$, the rectifier converges to $\sum_sp_sD_s(\theta)$. The probability that some $n_s = 0$ is at most $\sum_s(1-\pi_s)^{N_s}$, which tends to zero.

\paragraph{Coefficient scale.} Every moment above is affine in $\theta$. Write $M^{*}(\theta) = E\{\sum_t\psi_{it}(\theta; Z_H)\} = g^{*} - A^{*}\theta$ for the per-unit moment of the infeasible full-information estimator, whose root $\theta^{\circ}$ has target coordinate $\theta_0$, and write $B_U(\theta) = b_U - \Delta_U\theta$. Because $E\{\sum_t\psi_{it}(\theta; \widehat Z)\} + \sum_sp_sD_s(\theta) = M^{*}(\theta)$, the per-unit left side of (5), multiplied by $T$, converges under the uniform weight to
\begin{equation}
E\Bigl\{\sum_t\psi_{it}(\theta;\widehat Z)\Bigr\}+\sum_sq_sD_s(\theta)=M^{*}(\theta)+B_U(\theta).
\label{eq:S-limit}
\end{equation}
The limiting equation is $A_U\theta = g_U$, with $A_U = A^{*} + \Delta_U$ the limit of $\widehat A/N$ and $g_U = g^{*} + b_U$. If $A_U$ is nonsingular, its root $\theta_U$ satisfies $A_U(\theta_U - \theta^{\circ}) = (g^{*} - A^{*}\theta^{\circ}) + (b_U - \Delta_U\theta^{\circ}) = B_U(\theta^{\circ})$, that is, $\theta_U - \theta^{\circ} = A_U^{-1}B_U(\theta^{\circ})$, and $\hat\theta = (\widehat A/N)^{-1}(\hat g/N)$ converges to $\theta_U$ in probability. With a design-unbiased weight the same calculation gives the limiting equation $M^{*}(\theta) = 0$, whose root is $\theta^{\circ}$. \hfill$\square$

\paragraph{Cross-fitted rules.} For the cross-fitted procedures the proposition is applied conditionally on the learned rule (Remark~1): a unit's own labels never enter the calibration that corrects it, and the fold-specific rule converges to a fixed limiting calibration, so the Horvitz--Thompson argument applies to that limit whether or not the fit is weighted, and the diagnostic of Section~\ref{sec:impl-diagnostics} evaluates (6) for each procedure's own learned rule. For the design-aware rectifiers E-12a and E-12b the fitted calibration drops out at first order (Section~\ref{sec:proof-prop3}); for the uniform-weight rectifiers the full probability limit, and its decomposition into calibration-transport, selected-mixture and interaction components, is not derived.

\subsection{Proof of Proposition 2 and the sign under discretization}
\label{sec:proof-prop2}

Fix a unit and drop the index $i$. With $\bar C = T^{-1}\sum_tC_t$ and $\bar\varepsilon = T^{-1}\sum_t\varepsilon_t$, the identity $\sum_t(a_t - \bar a)(b_t - \bar b) = \sum_ta_tb_t - T\bar a\bar b$ gives
\begin{equation}
\sum_{t=1}^{T}\widetilde C_t\widetilde\varepsilon_t=\sum_{t=1}^{T}C_t\varepsilon_t-\frac{1}{T}\sum_{t=1}^{T}\sum_{s=1}^{T}C_t\varepsilon_s .
\label{eq:S-demean}
\end{equation}
Under the stated conditions the autoregression is stationary, so $E[\varepsilon_{t+1}\varepsilon_s] = \sigma^2\rho_e^{|t+1-s|}$ for all $s$ and $t$, including the period $T + 1$ beyond the panel. Hence $E\sum_tC_t\varepsilon_t = \sum_t\kappa_tE[\varepsilon_{t+1}\varepsilon_t] = \rho_e\sigma^2\sum_t\kappa_t$ and
\begin{equation}
\frac{1}{T}\sum_{t=1}^{T}\sum_{s=1}^{T}E[C_t\varepsilon_s]=\frac{\sigma^2}{T}\sum_{t=1}^{T}\kappa_t\sum_{s=1}^{T}\rho_e^{|t+1-s|}=\frac{\sigma^2}{T}\sum_{t=1}^{T}\kappa_tS_t(\rho_e).
\label{eq:S-cross}
\end{equation}
Subtracting (\ref{eq:S-cross}) from the first term gives Equation~(7). When $\rho_e = 0$, $\rho_e^{|t+1-s|}$ equals one if $s = t + 1$ and zero otherwise, so $S_t(0) = 1$ for $t \le T - 1$ and $S_t(0) = 0$ for $t = T$, which gives Equation~(8). Under the loading profile (4) with $T \ge 3$, the cutoff $c = \lfloor T/2\rfloor$ satisfies $c \le T - 2$, so the period $c + 1 \le T - 1$ carries the loading $\kappa_{c+1} = \kappa/(T - c) > 0$ whenever $\kappa > 0$, and (8) is strictly negative. For $|\rho_e| < 1$, $|S_t(\rho_e)| \le \sum_{k=-\infty}^{\infty}|\rho_e|^{|k|} = (1 + |\rho_e|)/(1 - |\rho_e|)$ uniformly in $t$ and $T$. With bounded loadings the demeaning term $(\sigma^2/T)\sum_t\kappa_tS_t(\rho_e)$ therefore stays bounded, whereas the serial-dependence term $\rho_e\sigma^2\sum_t\kappa_t$ grows with $\sum_t\kappa_t$, which is of order $T$ when the loadings are bounded away from zero on a fixed fraction of periods; per observation, the demeaning moment is then of order $1/T$. \hfill$\square$

These orders concern the within covariance of the latent term. The sign at $\rho_e = 0$ survives the ordinal discretization under the independence structure of the simulation design.

\begin{lemma}\label{lem:sign}
Suppose $\rho_e = 0$, the disturbances $\varepsilon_{i1}, \ldots, \varepsilon_{i,T+1}$ are independent with mean zero, and they are independent of $A_{it} = \lambda_1(s_i)Z_{H,it} + \lambda_2X_{it} + \nu_i + e_{it}$ for all $t$. Let $Z_{L,it} = g(A_{it} + \kappa_t\varepsilon_{i,t+1})$ with $g$ nondecreasing, $\kappa_t \ge 0$ and $E\,Z_{L,it}^2 < \infty$. Then
\[
\sum_{t=1}^{T}E\bigl[\widetilde Z_{L,it}\widetilde\varepsilon_{it}\bigr]=-\frac{1}{T}\sum_{t=1}^{T-1}E\bigl[Z_{L,it}\varepsilon_{i,t+1}\bigr]\le 0,
\]
with strict inequality whenever $\mathrm{Cov}(Z_{L,it}, \varepsilon_{i,t+1}) > 0$ for some $t \le T - 1$.
\end{lemma}

\begin{proof}
Apply (\ref{eq:S-demean}) with $C_t$ replaced by $Z_{L,t}$. Among the disturbances, $Z_{L,t}$ depends only on $\varepsilon_{t+1}$, so independence gives $E[Z_{L,t}\varepsilon_s] = E[Z_{L,t}]E[\varepsilon_s] = 0$ for $s \neq t + 1$, in particular for $s = t$. The only nonzero cross moments are those with $s = t + 1 \le T$, which gives the equality. For each $t$, conditional on $A_t$ the map $x \mapsto g(A_t + \kappa_tx)$ is nondecreasing, and two nondecreasing functions of one random variable are nonnegatively correlated (Chebyshev's association inequality), so $E[Z_{L,t}\varepsilon_{t+1} \mid A_t] \ge E[Z_{L,t} \mid A_t]\,E[\varepsilon_{t+1}] = 0$. Taking expectations, $E[Z_{L,t}\varepsilon_{t+1}] = \mathrm{Cov}(Z_{L,t}, \varepsilon_{t+1}) \ge 0$.
\end{proof}

\paragraph{From the covariance to the coefficient.} Neither Proposition~2 nor Lemma~\ref{lem:sign} gives a rate for the coefficient displacement. Dividing (8) by a within signal moment of order one per observation suggests a displacement of order $1/T$ that is free of $N$. That heuristic treats the discretized covariate as linear in the latent index and ignores both the residualization on the control and period effects and the change that contamination induces in the procedure's Gram matrix. The $1/T$ coefficient-displacement law it suggests was pre-specified as hypothesis H3.2 and refuted in the simulated design (Section~5.3 of the main article; Section~\ref{sec:supp-exp3}). The refutation does not affect Proposition~2, which is exact for the latent term, nor the conclusion that, at fixed $T$, a contamination displacement does not shrink as $N$ grows.

\subsection{Label anchoring and contamination}
\label{sec:proof-anchoring}

Consider a label-anchored procedure with a fixed rule $\widehat Z = \widehat Z^{(-i)}$, which may be built from the contaminated $Z_L$, and the Horvitz--Thompson rectifier weight. Multiplying (5) by $T$ and rearranging,
\begin{equation}
\frac{1}{N}\sum_i\Bigl[\frac{R_i}{\pi_{s_i}}\sum_t\psi_{it}(\theta;Z_H)+\Bigl(1-\frac{R_i}{\pi_{s_i}}\Bigr)\sum_t\psi_{it}(\theta;\widehat Z)\Bigr]=0 .
\label{eq:S-anchor}
\end{equation}
The machine moment enters only through the weights $1 - R_i/\pi_{s_i}$, which have mean zero given the unit's data under (A2). Its contribution to the estimating function therefore has expectation zero for every $\theta$ and variance of order $1/N$, the limiting equation is $M^{*}(\theta) = 0$, which involves $Z_H$ only, and contamination affects the sampling variability of the estimator but not, under the usual regularity conditions, its probability limit. Under the uniform weight the machine moment enters the limit through the corrections $D_s$ of (6); a contamination effect that shifts $E\{\sum_t\psi_{it}(\theta;\widehat Z) \mid s_i = s\}$ equally in every stratum cancels from $B_U$ because $\sum_s(q_s - p_s) = 0$. The naive estimator solves $\sum_i\sum_t\psi_{it}(\theta; Z_L) = 0$, and regression calibration replaces $Z_L$ by an imputation that loads on $Z_L$ for every unit, so the limits of both depend on the within covariance of Proposition~2.

\subsection{Proof of Corollary 1}
\label{sec:proof-cor1}

Let $z$ be the fixed critical value and $C_N = \{|\hat\theta_N - \theta_0| \le z\,\mathrm{se}_N\}$ the event that the Wald interval covers $\theta_0$. Write $\hat\theta_N - \theta_0 = b + r_N$ with $r_N = O_p(N^{-1/2})$, so that $r_N$ converges to zero in probability; because $\mathrm{se}_N = O_p(N^{-1/2})$, $z\,\mathrm{se}_N$ also converges to zero in probability. On $C_N$, the triangle inequality gives $|b| \le |\hat\theta_N - \theta_0| + |r_N| \le z\,\mathrm{se}_N + |r_N|$, so at least one of $z\,\mathrm{se}_N \ge |b|/2$ and $|r_N| \ge |b|/2$ holds. Hence
\[
\Pr(C_N) \le \Pr\bigl(z\,\mathrm{se}_N \ge |b|/2\bigr) + \Pr\bigl(|r_N| \ge |b|/2\bigr),
\]
and both terms converge to zero because $|b|/2 > 0$ is fixed. The coverage probability therefore converges to zero. The argument uses only the stated rates; it requires neither a positive limit for $N^{1/2}\mathrm{se}_N$ nor a distributional approximation, and it holds whenever $\mathrm{se}_N$ converges to zero in probability. \hfill$\square$

If, in addition, $\mathrm{se}_N = cN^{-1/2}\{1 + o_p(1)\}$ with $c > 0$ and $N^{1/2}(\hat\theta_N - \theta_0 - b)/c$ converges in distribution to a standard normal variable, the coverage probability is approximately $\Phi(z - N^{1/2}b/c) - \Phi(-z - N^{1/2}b/c)$, which falls toward zero as $N$ grows. This is the pattern tested by increasing $N$ in the stress grid (Section~5.1 of the main article).

\subsection{Proof of Proposition~3}
\label{sec:proof-prop3}

Keep (A1) and (A2) of Section~\ref{sec:proof-prop1}, with $\pi_s \ge \pi_{\min} > 0$ and the labeled-cluster fraction $f$ fixed as $N \to \infty$, and assume that (A3) each unit record has finite fourth moments; (A4) given $R$, the labeled units are split into $K$ folds $F_1, \ldots, F_K$, with $K$ fixed and fold sizes differing by at most one, independently of the records; (A5) the calibration regressors $h_{it}$ have fixed dimension, $Q_\omega = E\{\omega_iR_i\sum_th_{it}h_{it}^{\top}\}$ is nonsingular, with $\omega_i = 1$ for E-12a and $\omega_i = 1/\pi_{s_i}$ for E-12b, and $\beta^{*} = Q_\omega^{-1}E\{\omega_iR_i\sum_th_{it}Z_{H,it}\}$; and (A6) $A^{*} = E\{\sum_tW_{it}(Z_H)W_{it}(Z_H)^{\top}\}$ is nonsingular. The strata are treated as a fixed function of the unit record; for the rank-based tertiles of the simulation this holds up to a perturbation that vanishes as $N$ grows.

Write $m_i(\theta, b) = \sum_t\psi_{it}(\theta; h^{\top}b)$ and $d_i(\theta, b) = \sum_t\{\psi_{it}(\theta; Z_H) - \psi_{it}(\theta; h^{\top}b)\}$. E-12a and E-12b solve
\begin{equation}
\widehat M(\theta) = \frac{1}{N}\sum_i m_i(\theta, \bar\beta) + \frac{1}{N}\sum_{j=1}^{K}\sum_{i \in F_j}\frac{R_i}{\pi_{s_i}}\,d_i\bigl(\theta, \hat\beta_{(-j)}\bigr) = 0,
\qquad \bar\beta = \frac{1}{K}\sum_{j=1}^{K}\hat\beta_{(-j)},
\label{eq:S-cf}
\end{equation}
where $\hat\beta_{(-j)}$ is the (weighted) least-squares calibration on the labeled units outside $F_j$.

\emph{Calibration.} Each training set contains a fraction $(K-1)/K$ of the labeled units, whose number is $Nf\{1 + o_p(1)\}$, so (A1)--(A5) give $\hat\beta_{(-j)} - \beta^{*} = O_p(N^{-1/2})$ for every $j$.

\emph{Expansion.} The estimating function is linear in $\theta$, and the first column of $W_{it}(h^{\top}b)$ is linear in $b$, so $m_i$ and $d_i$ are quadratic in $b$ with coefficients that have finite second moments under (A3). Expanding around $\beta^{*}$, and using $\partial d_i/\partial b = -\partial m_i/\partial b$,
\[
\widehat M(\theta_0) = \frac{1}{N}\sum_i\phi_i + \widehat D_f(\bar\beta - \beta^{*}) - \sum_{j=1}^{K}\widehat D_j\bigl(\hat\beta_{(-j)} - \beta^{*}\bigr) + O_p(N^{-1}),
\]
with $\phi_i = m_i(\theta_0, \beta^{*}) + (R_i/\pi_{s_i})d_i(\theta_0, \beta^{*})$ and
\[
\widehat D_f = \frac{1}{N}\sum_i\frac{\partial m_i(\theta_0, \beta^{*})}{\partial b^{\top}},\qquad
\widehat D_j = \frac{1}{N}\sum_{i \in F_j}\frac{R_i}{\pi_{s_i}}\,\frac{\partial m_i(\theta_0, \beta^{*})}{\partial b^{\top}}.
\]

\emph{Cancellation.} Let $D = E\{\partial m_i(\theta_0, \beta^{*})/\partial b^{\top}\}$. Then $\widehat D_f = D + O_p(N^{-1/2})$. Under (A4) a labeled unit belongs to $F_j$ with probability $1/K + O(N^{-1})$ given the records, and under (A2) $E(R_i/\pi_{s_i} \mid \text{records}) = 1$, so $\widehat D_j = D/K + O_p(N^{-1/2})$. Hence
\[
\widehat D_f(\bar\beta - \beta^{*}) - \sum_j\widehat D_j\bigl(\hat\beta_{(-j)} - \beta^{*}\bigr) = D\Bigl(\bar\beta - \frac{1}{K}\sum_j\hat\beta_{(-j)}\Bigr) + O_p(N^{-1}) = O_p(N^{-1}),
\]
because $\bar\beta$ is exactly the average of the fold coefficients. The fitted calibration therefore contributes nothing at order $N^{-1/2}$.

\emph{Asymptotic linearity.} By (A2), $E\phi_i = E\{m_i(\theta_0, \beta^{*}) + d_i(\theta_0, \beta^{*})\} = E\{\sum_t\psi_{it}(\theta_0; Z_H)\} = 0$, and the $\phi_i$ are independent and identically distributed with finite variance. The same expansion, applied to the Jacobian of (\ref{eq:S-cf}), which does not depend on $\theta$, shows that $\widehat A/N$ converges to $A^{*}$: the machine Gram terms enter with weights $1 - R_i/\pi_{s_i}$, which have mean zero given the records. Because (\ref{eq:S-cf}) is linear in $\theta$, $\hat\theta - \theta_0 = (\widehat A/N)^{-1}\widehat M(\theta_0)$, and the central limit theorem gives $N^{1/2}(\hat\theta - \theta_0) = A^{*-1}N^{-1/2}\sum_i\phi_i + o_p(1)$.

\emph{Variance estimation.} The cluster score $\hat\psi_i$ of (\ref{eq:S-cr1}) is $\phi_i$ evaluated at $(\hat\theta, \bar\beta, \hat\beta_{(-j)})$ instead of $(\theta_0, \beta^{*})$. The difference is linear in $\hat\theta - \theta_0$ and quadratic in the coefficient errors, with unit-level multipliers that have finite second moments, so $N^{-1}\sum_i\hat\psi_i\hat\psi_i^{\top} - N^{-1}\sum_i\phi_i\phi_i^{\top} = o_p(1)$. With the law of large numbers and $\widehat A/N \to A^{*}$, $N$ times the CR1 variance converges to $A^{*-1}E(\phi_i\phi_i^{\top})A^{*-1}$, the asymptotic variance. \hfill$\square$

Three remarks bound the result. With the uniform weight $N/G_S$ (E-5, E-12c), $\widehat D_j$ converges to $D_q/K$, where $D_q = E\{R_i\,\partial m_i/\partial b^{\top}\}/f$ is the selected-mixture average of the derivative; when validation is unequal and the derivative varies across strata, the term $(D - D_q)(\bar\beta - \beta^{*})$ is of order $N^{-1/2}$, so the fitted calibration contributes at first order, in addition to the random normalization of Section~\ref{sec:impl-linearized}. The stability condition of cross-prediction-powered inference\citep{zrnic2024} holds trivially here, because the learner is least squares in a fixed number of regressors. And the result requires $f$ fixed: with a bounded number of labeled clusters the remainder terms are of order $G_S^{-1}$ rather than $N^{-1}$, which is the regime of sparse validation in which the intervals of E-12a and E-12b undercover.

\section{Estimator implementation}
\label{sec:implementation}

\subsection{Common framework}
\label{sec:impl-framework}

All procedures share one estimating-equation implementation, so that differences between them are attributable to the prediction rule, the weights, the stabilization and the variance estimator. Outcome, control and covariate are demeaned within unit, and period effects enter as $T - 1$ indicators demeaned within unit, so no second, sample-dependent demeaning step is needed. Gram matrices and right-hand sides are accumulated by unit; because the transformation is computed within each unit, deleting a unit leaves the other units' transformed data unchanged, and delete-one solutions, obtained by batched solution of small linear systems, are exact. Each procedure is called separately on the same panel, so a failure of one never removes another's result.

\subsection{The sixteen procedures}
\label{sec:impl-procedures}

Table~1 of the main article gives the prediction rule, rectifier weight, variance and critical value of thirteen procedures. The list below adds the eligibility rules (Section~\ref{sec:impl-eligibility}) and the three procedures not listed there.

\begin{description}[style=unboxed,leftmargin=0pt,itemsep=1pt,font=\normalfont\itshape]
\item[E-1, naive regression.] $Z_L$ for every unit-period, no rectifier term; no minimum number of labels.
\item[E-2, labeled-only IPW.] Solves $\sum_iR_i\pi_{s_i}^{-1}\sum_t\psi_{it}(\theta; Z_H) = 0$ without the first moment; fails if $G_S < 5$.
\item[E-3 and E-4, PPI.] Identity predictor, $w_i = N/G_S$; observation-level sandwich for E-3, CR1 for E-4; fail if $G_S < 5$.
\item[E-5, E-12a, E-12b and E-12c, cross-fitted rectifiers.] Section~\ref{sec:impl-crossfit}, with the fit and rectifier weights of Table~1; fail if $G_S < 10$.
\item[E-6 and E-8.] E-6 is the HT-weighted rectifier (Horvitz--Thompson form of IPW-PPI), with the identity predictor and $w_i = 1/\pi_{s_i}$; E-8 has its point estimate and the exact cluster jackknife variance. Both fail if $G_S < 5$, and E-8 also if every delete-one deviation is zero.
\item[E-6H, H\'ajek point-estimator variant with a clustered-sandwich convention.] Identity predictor, $w_i = \pi_{s_i}^{-1}N/\sum_jR_j\pi_{s_j}^{-1}$, CR1 with the normalizer treated as fixed at its realized value. The convention was not verified against a reference implementation, so E-6H is reported for completeness only; fails if $G_S < 5$.
\item[E-7, regression calibration.] Design-weighted calibration of $Z_H$ on $h_{it}$ among labeled units, imputed for every unit-period, then the within regression on the imputation; no minimum, but the first stage is singular with fewer than two labeled units, because the intercept and the unit mean of $Z_L$ then coincide.
\item[HT-TDS-I, PS-TDS-I and HT-TDS-CF.] Target-direction stabilization (Section~\ref{sec:impl-tds}) applied to E-6; to the identity predictor with post-stratified weights $w_i = N_{s_i}/n_{s_i}$, whose realized values are treated as fixed; and to E-12a. They fail if $G_S < 5$; if $G_S < 5$ or some $n_s = 0$; and if $G_S < 10$, respectively.
\item[E-9, historical CDA.] Section~\ref{sec:impl-cda}; fails if some stratum has at most one labeled unit, because a jackknife deletion would then leave a post-stratum empty.
\item[Absent and coincident comparators.] E-10, the PPI++-style general M-estimation comparator, unweighted for the validation design, and E-13, the predict-then-debias bootstrap for imputed covariates in nonuniform, stratified and clustered samples,\citep{kluger2025} were specified but not evaluated (Section~\ref{sec:repro-gates}). E-11, the protocol's design-aware IPW-PPI estimator, coincides with E-6.
\end{description}

\subsection{Cross-fitting}
\label{sec:impl-crossfit}

The folds of Section~3.1 come from one random stream: E-5, E-12a, E-12b, E-12c and HT-TDS-CF each draw a fresh generator from the same key, so their folds are identical. The labeled units are permuted and split into five folds of nearly equal size; the rule $G_S \ge 10$ guarantees at least two labeled units per fold and is an eligibility rule of the implementation, not a claim that five-fold cross-fitting is impossible with fewer labeled units. After demeaning, the intercept and $\bar Z_{L,i}$ drop out of $h_{it}$, so the demeaned prediction is $\hat c_1\widetilde Z_{L,it} + \hat c_2\widetilde X_{it}$, with $\hat c_1$ and $\hat c_2$ the coefficients on $Z_L$ and $X$. The same identity explains a property of regression calibration: because its demeaned imputation is a linear combination of $\widetilde Z_{L,it}$ and $\widetilde X_{it}$, the second stage of E-7 spans the same column space as the naive regression, so the point estimate of E-7 equals the naive estimate divided by the first-stage coefficient on $Z_L$, and only the standard error differs.

\subsection{Variance estimators and critical values}
\label{sec:impl-variance}

The CR1 sandwich of Section~3.3 of the main article uses unit $i$'s contribution to (5) at $\hat\theta$,
\begin{equation}
\hat\psi_i=\sum_t\Bigl[\psi_{it}(\hat\theta;\widehat Z)+R_iw_i\bigl\{\psi_{it}(\hat\theta;Z_H)-\psi_{it}(\hat\theta;\widehat Z^{(-i)})\bigr\}\Bigr],
\label{eq:S-cr1}
\end{equation}
with the matrix actually inverted as bread (the stabilized matrix for the TDS procedures) and the factor $N/(N-1)$; no $(n-1)/(n-k)$ factor is applied, and calibration coefficients and rectifier weights, including the H\'ajek normalizer and the realized post-stratified weights, are treated as fixed. For E-1, $\hat\psi_i = \sum_t\psi_{it}(\hat\theta; Z_L)$. E-2 uses the sandwich over its $G_S$ labeled units with factor $G_S/(G_S - 1)$; E-3 the observation-level sandwich, which sums the outer products of the unit-period scores without clustering or finite-sample factor; and E-7 a joint sandwich for its two stages, clustered by unit, with factor $N/(N-1)$. E-8 and E-9 use the exact leave-one-cluster-out jackknife
\begin{equation}
\widehat V_{\mathrm{JK}}=\frac{N-1}{N}\sum_i\bigl(\hat\theta_{(-i)}-\bar\theta\bigr)^2,
\label{eq:S-jk}
\end{equation}
where $\hat\theta_{(-i)}$ solves the procedure's equation without unit $i$ and $\bar\theta$ is the mean of the $N$ delete-one solutions; for E-9 each delete-one sample is re-post-stratified and floored. Critical values are normal except $t(N-1)$ for E-1, $t(G_S - 1)$ for E-2 and $t(\nu_{\mathrm{eff}})$ for E-9, and intervals are evaluated against $\theta_0$. No small-cluster correction was evaluated in the frozen study; Section~\ref{sec:pf-sparse} evaluates two after it.

\subsection{Linearized variances for random normalizations and fitted calibration}
\label{sec:impl-linearized}

The sandwich (\ref{eq:S-cr1}) treats the rectifier weights as fixed. That is correct for the Horvitz--Thompson weight $1/\pi_{s_i}$, whose normalization is known. It is not correct for the uniform, H\'ajek and post-stratified weights, which divide by a realized quantity (the labeled count $G_S$, the sum of the Horvitz--Thompson weights, or the stratum counts $n_s$). With these weights the rectifier term is a ratio, and its linearization subtracts the deviation of the normalized weight from one times the mean correction. Writing $\hat d_i = d_i(\hat\theta)$ for unit $i$'s correction,
\begin{equation}
\hat\psi_i^{\mathrm{lin}} = \hat\psi_i - (R_iw_i - 1)\,\hat\mu_{(i)},
\label{eq:S-lin}
\end{equation}
where
\[
\hat\mu_{(i)} = \frac{1}{N}\sum_jR_jw_j\hat d_j \ \ \text{(uniform, H\'ajek)},\qquad
\hat\mu_{(i)} = \frac{1}{N_{s_i}}\sum_{j:\,s_j = s_i}R_jw_j\hat d_j \ \ \text{(post-stratified)}.
\]
For the cross-fitted procedures with the uniform weight (E-5, E-12c), the fitted calibration also contributes at first order (Section~\ref{sec:proof-prop3}). For a labeled unit $i$ in fold $k(i)$ the score is then augmented by
\[
\sum_{j \neq k(i)}\Bigl(\frac{\widehat J_f}{K} - \widehat J_j\Bigr)\widehat Q_{(-j)}^{-1}\,\omega_i\sum_th_{it}\bigl(Z_{H,it} - h_{it}^{\top}\hat\beta_{(-j)}\bigr),
\]
where $\widehat J_f = \sum_i\partial m_i(\hat\theta, \bar\beta)/\partial b^{\top}$, $\widehat J_j = \sum_{i \in F_j}R_iw_i\,\partial m_i(\hat\theta, \hat\beta_{(-j)})/\partial b^{\top}$ and $\widehat Q_{(-j)} = \sum_{i \notin F_j,\,R_i = 1}\omega_i\sum_th_{it}h_{it}^{\top}$. For E-12a and E-12b this term is asymptotically negligible by Proposition~3, and their ratio term is zero. The linearized standard error uses the same bread and factor $N/(N-1)$ as (\ref{eq:S-cr1}). The FINAL\_V1 results use (\ref{eq:S-cr1}); the linearized versions were computed after the frozen study and are reported in Section~\ref{sec:postfrozen}.

\subsection{Target-direction stabilization}
\label{sec:impl-tds}

Partition the rectified Gram matrix with the target coordinate first,
\[
\widehat A=\begin{pmatrix} a & b^{\top}\\ b & C\end{pmatrix},\qquad s=a-b^{\top}C^{-1}b=1/(\widehat A^{-1})_{11},
\]
and write $\hat g = (\hat g_1, \hat g_{-1}^{\top})^{\top}$. With $s_\delta = \max\{s, \delta s_M\}$ as in (9), TDS solves
\begin{equation}
\hat\theta_1=\frac{\hat g_1-b^{\top}C^{-1}\hat g_{-1}}{s_\delta},\qquad \hat\theta_{-1}=C^{-1}\bigl(\hat g_{-1}-b\,\hat\theta_1\bigr),
\label{eq:S-tds}
\end{equation}
which is the solution of (5) with $\widehat A$ replaced by $\widehat A + (s_\delta - s)e_1e_1^{\top}$: only the target diagonal entry changes, and the nuisance block $C$ and the cross-products $b$ are untouched.

\paragraph{Coding invariance.} A nonsingular reparametrization of the nuisance regressors, such as a different coding of the period indicators, maps $\widehat A$ to $P^{\top}\widehat AP$ and $\hat g$ to $P^{\top}\hat g$ with $P = \mathrm{diag}(1, Q)$. Because $P^{-1} = \mathrm{diag}(1, Q^{-1})$, $\{(P^{\top}\widehat AP)^{-1}\}_{11} = (\widehat A^{-1})_{11}$, so $s$ and, by the same argument, $s_M$ are unchanged; and because $b \mapsto Q^{\top}b$, $C \mapsto Q^{\top}CQ$ and $\hat g_{-1} \mapsto Q^{\top}\hat g_{-1}$ leave $b^{\top}C^{-1}\hat g_{-1}$ unchanged, so is $\hat\theta_1$ in (\ref{eq:S-tds}). The floor is relative to the target information of the full-sample prediction design, so it adapts to the scale of the covariate and the size of the panel.

\paragraph{Inference and variants.} TDS does not change the rectifier weights or correct informative-validation bias. TDS stabilizes the point estimate, not the inference. The interval is the CR1 interval with the stabilized bread and a normal critical value, without adjustment when the floor binds; binding is recorded and is not a failure. For HT-TDS-CF, $s_M$ comes from E-12a's fold-averaged prediction design, and HT-TDS-CF coincides with E-12a whenever its floor does not bind. Only $\delta = 0.10$, fixed before the final study, was evaluated.

\subsection{The historical CDA}
\label{sec:impl-cda}

E-9, the historical cluster-and-design-aware construction, is retained as a comparator and a negative methodological lesson, not as a candidate procedure. It combines the identity predictor with (i) post-stratified ratio weights $w_i = N_{s_i}/n_{s_i}$, a calibrated ratio construction rather than an exactly design-unbiased one; (ii) a spectral floor on the full rectified Gram matrix, applied after symmetrization to the full-sample matrix and to every delete-one matrix,
\begin{equation}
\widehat A_\delta=\widehat A+\max\Bigl\{0,\ \delta\,\frac{\operatorname{tr}(\widehat A)}{K}-\lambda_{\min}(\widehat A)\Bigr\}I_K,\qquad \delta=0.10,
\label{eq:S-floor}
\end{equation}
where $K$ is the number of coefficients; (iii) the jackknife (\ref{eq:S-jk}) with re-post-stratified delete-one samples; and (iv) a two-sided $t$ critical value with Satterthwaite effective degrees of freedom,\citep{satterthwaite1946} not floored,
\begin{equation}
\nu_{\mathrm{eff}}=\frac{\bigl(\sum_id_i^2\bigr)^2}{\sum_id_i^4},\qquad d_i=\hat\theta_{(-i)}-\bar\theta .
\label{eq:S-df}
\end{equation}
The floor shifts every direction of $\widehat A$, including the nuisance block, by an amount set by $\operatorname{tr}(\widehat A)/K$ and $\lambda_{\min}(\widehat A)$, which depend on the units and coding of all regressors; unlike TDS, the floored estimate is therefore not invariant to an equivalent recoding of the period indicators or a rescaling of the control. Post-stratification fails whenever a stratum has no labeled unit, in the sample or in a delete-one sample. When the floor binds, E-9 solves a modified equation whose solution need not be centered on $\theta_0$; its intervals are still evaluated against $\theta_0$, so any displacement introduced by the floor is part of what the comparison measures.

\subsection{Eligibility rules, failures and their probabilities}
\label{sec:impl-eligibility}

Under the frozen rule a replication fails for a procedure if the procedure does not converge, yields a singular or invalid covariance, produces a non-finite estimate or interval, raises a numerical exception, or violates its eligibility rule. Failures are recorded by type (below minimum; empty post-stratum, in the full sample or after a deletion; singular system; non-finite output; exception) and excluded from the performance measures; procedure--cell combinations whose failure rate exceeds 5\% are flagged and reported conditional on success, and paired comparisons use only replications in which both procedures succeed. A binding stabilization is not a failure. With nine expected labeled units ($f = 0.03$ at $N = 300$), the probabilities implied by the validation design alone are 0.052 that $G_S < 5$, 0.587 that $G_S < 10$, 0.331 that some stratum has no labeled unit and 0.739 that some stratum has at most one; with fifteen ($f = 0.05$) they are 0.001, 0.064, 0.126 and 0.410. With 30 to 60 expected labeled units only the post-stratum rules can bind, with probabilities of at most 0.013 and 0.070; in the remaining designs every one of these probabilities is below 0.0001.

\subsection{Diagnostics recorded in each replication}
\label{sec:impl-diagnostics}

Every replication records each procedure's failure type, $G_S$ and the counts $n_s$; $s/(NT)$, $s_M/(NT)$ and, for the TDS procedures, whether the floor binds, for each rectifier that solves (5) directly; $s/(NT)$ and the smallest eigenvalue of the unstabilized matrix for E-8 and E-9, with the binding indicator, the shift, the fraction of floored delete-one matrices and $\nu_{\mathrm{eff}}$ for E-9; and the first-stage coefficient on $Z_L$ for E-7. For E-4, E-5, E-6, E-6H and the three E-12 procedures, every replication also records the realized rectifier stratum shares and the stratum moment corrections of the procedure's prediction rule,
\begin{equation}
\tilde p_s=\frac{1}{N}\sum_{i:\,s_i=s}R_iw_i,\qquad
\widehat D_s=\frac{1}{N_s}\sum_{i:\,s_i=s}\sum_t\bigl\{\psi_{it}(\theta^{*};Z_H)-\psi_{it}(\theta^{*};\widehat Z)\bigr\},
\label{eq:S-diag}
\end{equation}
and the predicted selected-mixture displacement $e_1^{\top}(\widehat A/N)^{-1}\sum_s(\tilde p_s - p_s)\widehat D_s$, the sample analogue of (6) mapped to the coefficient scale with the procedure's own rectified Gram matrix. The expectation of $\tilde p_s$ is $p_s$ for the Horvitz--Thompson weight and approximately $q_s$ for the uniform weight. The corrections use the human construct of every unit in the stratum, which the simulation makes available, and are evaluated at the vector $\theta^{*}$ whose target coordinate is $\theta_0$ and whose other coordinates take their data-generating values. Because the calculation conditions on the learned rule, it evaluates only the selected-mixture component of Remark~1; it is computed only for procedures that succeeded, and for the cross-fitted rules only when $G_S \ge 10$.

\section{Simulation design}
\label{sec:design-supp}

\subsection{ADEMP specification}
\label{sec:design-ademp}

The specification below is that of the pre-run record sealed on 3 November 2026. The validation strata are oracle-defined: the generator computes them as the rank tertiles of each unit's mean human construct over all periods and passes them to the validation step and to every estimator, for labeled and unlabeled units alike (Section~2.1 of the main article). Factors not listed in a row are at the baseline of the second row. Evidence status: \emph{prospective}, configurations never run before FINAL\_V1; \emph{confirmatory}, configurations run during development on other seeds, whose results are confirmatory re-estimates (status by hypothesis in Table~\ref{tab:S1}).

\begingroup\small\setlength{\tabcolsep}{3pt}\renewcommand{\arraystretch}{1.0}
\setlength{\LTleft}{0pt}\setlength{\LTright}{0pt}
\begin{longtable}{@{}>{\raggedright\arraybackslash}p{0.145\textwidth}>{\raggedright\arraybackslash}p{0.835\textwidth}@{}}
\toprule
\textbf{ADEMP element} & \textbf{Specification}\\
\midrule
\endfirsthead
\toprule
\textbf{ADEMP element} & \textbf{Specification} (continued)\\
\midrule
\endhead
\bottomrule
\endlastfoot
Aims & Bias, empirical and model-based standard errors, coverage of nominal 95\% intervals, interval width, Type I error, power, RMSE, numerical stability and failure of the 16 procedures of Section~\ref{sec:impl-procedures} for the within-unit coefficient, in short clustered panels with informative cluster-sampled validation, ordinal non-classical measurement error, heterogeneous within-unit effects, serial dependence and temporal contamination; the mechanisms of Propositions~1 and~2; efficiency relative to design-weighted labeled-only analysis (E-2). \\
\addlinespace[2pt]
Baseline mechanism (Section~2 of the main article) & $N = 300$, $T = 8$; ICC $= \mathrm{Var}(u_i)/\{\mathrm{Var}(u_i) + \mathrm{Var}(\varepsilon_{it})\} = 0.30$, with $\sigma^2 = 1$; $\rho_e = 0.60$; $\kappa = 0$; $\tau = 0.10$; $\pi = (0.15, 0.30, 0.60)$, so $f = 0.35$ and 105 expected labeled clusters; $\sigma_e = 0.55$; $\lambda_1 = (1.20, 1.05, 0.45)$; SDs of the unit mean and of the within-unit component of $Z_H$ 0.80 and 0.62; $\gamma_W = 0.15$, with $\gamma_W = 0$ null companions where listed. Fixed throughout: $\beta = \gamma_B = 0.50$; $\lambda_2 = 0.30$; SD of $X$ 1.00 and its correlation with $Z_H$ 0.30; SDs of $\nu_i$ and $\delta_t$ 0.20; ordinal thresholds $(-1.2075, -0.4025, 0.4025, 1.2075)$. A labeled fraction other than 0.35 scales the baseline $\pi$, capped at 1, so that the mean of $\pi_s$ equals $f$. This is also the stress baseline. \\
\addlinespace[2pt]
Primary grid & ICC $\in \{0.10, 0.30, 0.50\}$ $\times$ $\rho_e \in \{0, 0.60\}$ $\times$ $\kappa \in \{0, 0.60\}$ $\times$ $\gamma_W \in \{0.15, 0\}$: 24 cells, 5,000 replications each. Confirmatory. \\
\addlinespace[2pt]
Experiment 1: contamination ladder & ICC 0.30; $\kappa \in \{0, 0.15, 0.30, 0.45, 0.60, 0.75, 0.90\}$ $\times$ $\rho_e \in \{0, 0.60\}$ $\times$ $\gamma_W \in \{0.15, 0\}$: 28 cells, 5,000 replications each; the seven points of each arm share their draws. Confirmatory for $\rho_e = 0.60$; prospective for $\rho_e = 0$, except at $\kappa = 0$ and 0.60. \\
\addlinespace[2pt]
Experiment 2: validation design $\times$ slope heterogeneity & $\kappa = 0$. Uniform ($\pi_s = 0.35$) or unequal (baseline $\pi$) validation $\times$ $\tau \in \{0, 0.30\}$ $\times$ $\gamma_W \in \{0.15, 0\}$, plus a constant-loading arm (unequal validation, $\lambda_1(s) = 0.90$ in every stratum, $\tau \in \{0, 0.30\}$, $\gamma_W = 0.15$): 10 cells, 5,000 replications each, independent streams. Unequal-validation cells confirmatory; uniform-validation cells and constant-loading arm prospective. \\
\addlinespace[2pt]
Experiment 3: panel length & $\rho_e = 0$, $\gamma_W = 0.15$; $T \in \{4, 6, 8, 10, 12, 16\}$ $\times$ $\bar\kappa \in \{0, 0.60\}$: 12 cells, 5,000 replications each, the two arms paired at each $T$. Controls: onset $c = \lfloor T/2\rfloor$; peak loading $\kappa_T$ from 0.80 at $T = 4$ to 1.07 at $T = 16$; within-unit SD of $Z_H$ set for each $T$ so that the within signal moment equals its $T = 8$ value, with a pre-specified check at 5\%; thresholds fixed; $\theta_0$ computed for each $T$. Procedures E-1, E-2, E-6 and E-7. Prospective, except the cell $T = 8$, $\bar\kappa = 0$. \\
\addlinespace[2pt]
Experiment 4: efficiency grid & $\kappa = 0$. $f \in \{0.03, 0.05, 0.10, 0.20, 0.35, 0.50\}$ (9 to 150 expected labeled clusters) $\times$ $\sigma_e \in \{0.15, 0.25, 0.35, 0.55, 0.80\}$ $\times$ $\gamma_W \in \{0.15, 0\}$: 60 cells, 2,000 replications each; plus a uniform-validation cell and its null companion ($\pi_s = 0.35$, $\sigma_e = 0.55$), 5,000 replications each. Baseline $f = 0.35$, $\sigma_e = 0.55$. Prospective, except the baseline pair, which is a primary-grid configuration. \\
\addlinespace[2pt]
Stress grid and validation intensity & One factor at a time from the stress baseline, each condition with a $\gamma_W = 0$ companion: $N \in \{250, 600\}$; $T \in \{5, 10\}$ at a fixed annotation budget of 840 expected labeled unit-periods; $\tau \in \{0, 0.30\}$; $\kappa \in \{0.30, 0.90\}$; $\sigma_e \in \{0.35, 0.80\}$; low within-unit variation (within-unit SD of $Z_H$ 0.31); validation intensity $m \in \{0.33, 0.50, 0.75, 1.50, 2.00\}$, with $f = 0.35m$ (34.65 to 210 expected labeled clusters; $m = 2.00$ gives $\pi = (0.367, 0.733, 1.000)$). Sixteen conditions $\times$ 2, plus the baseline pair: 34 cells, 5,000 replications each, not crossed. Confirmatory for $N$, $\tau$ and $\kappa$; prospective for $T$, $\sigma_e$, within-unit variation and validation intensity. \\
\addlinespace[2pt]
Dissociation module & ICC 0.30, $\rho_e = 0.60$, $\gamma_W = 0.15$; $\kappa \in \{0, 0.2, 0.4, 0.6, 0.8, 1.0\}$: 6 cells, 1,000 replications each. E-1, with agreement (quadratic weighted kappa against the discretized human construct; Spearman correlation with $Z_H$) and the incremental out-of-sample $R^2$ of $Z_L$ in the within regression, over a five-fold split of units. The $R^2$ definition is new, because the original is not recoverable. Descriptive only. Prospective at $\kappa \in \{0.2, 0.4, 0.8, 1.0\}$. \\
\addlinespace[2pt]
Experiment-5 re-evaluation & The hypotheses of the development study Experiment~5, re-evaluated with their frozen rules on 32 configurations: the 24 primary-grid cells and the stress cells for $\tau$ and $N$ with their null companions. Confirmatory. \\
\addlinespace[2pt]
Totals & Seven modules with 176 cells. The 20 configurations shared between modules are generated once, at the largest replication count required. This gives 149 configurations and 567,000 panel replications: 91 configurations at 5,000, 54 at 2,000 and 4 at 1,000. \\
\addlinespace[2pt]
Estimand & $\theta_0$ (Section~2.1 of the main article), the probability limit of the infeasible full-information within estimator. It is computed before any replication as the mean over 20 auxiliary panels of 120,000 units with contamination disabled. Because $\theta_0$ does not depend on $N$, the validation probabilities, the machine-measurement parameters or the contamination loading, the 149 configurations require 27 distinct values. \\
\addlinespace[2pt]
Methods & The 16 procedures of Section~\ref{sec:impl-procedures}, applied to the same panel in each replication. E-1--E-9, E-6H, E-12a, E-12b, E-12c and the TDS procedures HT-TDS-I, PS-TDS-I and HT-TDS-CF ($\delta = 0.10$) are computed in the primary grid, the ladder, the stress grid and Experiments~2 and~4; E-1, E-2, E-6 and E-7 in Experiment~3; and E-1 in the dissociation module. E-5, E-12a, E-12b, E-12c and HT-TDS-CF share their folds. E-10, the PPI++-style general M-estimation comparator, unweighted for the validation design, and E-13 were specified but not evaluated (Section~\ref{sec:repro-gates}). E-6H and HT-TDS-CF are reported in the Supplementary Material only. No small-cluster correction was evaluated. \\
\addlinespace[2pt]
Performance measures & \textit{Conventional:} bias, empirical SE, mean estimated SE and its ratio to the empirical SE, RMSE, coverage, mean and median interval width, Type I error ($\gamma_W = 0$), power ($\gamma_W = 0.15$), failure and binding rates. \textit{Robust,} added without replacing them: median bias, MAD-based SD, median estimated SE, median absolute error, batch stability of the RMSE, the largest single-replication share of the squared errors, tail quantiles and the frequency of near-singular target-direction information. \textit{Paired and derived:} bias differences and $R_{\mathrm{RMSE}}$ on the replications in which both procedures succeed; matched-coverage width and size-adjusted power (Experiment~4); the interaction contrast (Experiment~2); the displacement $d(T)$ and its log--log slope in $T$ (Experiment~3); the zero-bias crossing of the naive estimator (Experiment~1). Descriptive bands as stated in the text. \\
\addlinespace[2pt]
Monte Carlo error & Analytic MCSEs for means and rates. Bootstrap MCSEs ($B = 2{,}000$) for medians, ratios, quantiles, matched-size quantities, the zero-bias crossing and cross-cell aggregates; the bootstrap resamples replication indices jointly across cells, which preserves the pairing over $\kappa$. The MCSE of a 0.95 coverage estimate is 0.0031 at 5,000 replications, 0.0049 at 2,000 and 0.0069 at 1,000. \\
\addlinespace[2pt]
Failure rule & As in Section~\ref{sec:impl-eligibility}. A replication fails for a procedure if the procedure does not converge, yields a singular or invalid covariance, produces a non-finite estimate or interval, or raises a numerical exception. The pre-specified eligibility rules also count as failures. A binding stabilization, TDS or the spectral floor of E-9, is not a failure. Failures are reported by type and excluded from the performance measures, and procedure--cell combinations with failure rates above 5\% are reported conditional on success. \\
\addlinespace[2pt]
Seeds and pairing & One study-wide seed hierarchy, whose key contains every factor except $\kappa$. All procedures in a replication use the same panel. Configurations that differ only in $\kappa$ share their draws, and configurations that differ in any other factor use independent streams. \\
\addlinespace[2pt]
Evidence status & \textit{Prospective:} configurations never run before FINAL\_V1. \textit{Confirmatory re-estimate:} configurations run during development, on other seeds. Status by module in the rows above; by hypothesis in Table~\ref{tab:S1}. \\
\end{longtable}
\endgroup\par

\subsection{Shared configurations and fixed thresholds}
\label{sec:design-seeds}

A configuration is the full set of factor levels, including $\kappa$. The 20 configurations that more than one module needs are generated once, at the largest replication count any of those modules requires, and a module with a smaller count uses the first replications, so no table reports two different estimates of one configuration. Seeds and pairing are described in Section~\ref{sec:repro-seeds}. The ordinal thresholds are fixed at their baseline values in every configuration. In the 62 configurations that change $\sigma_e$, the within-unit variation of $Z_H$ or $\lambda_1$, this convention is part of the intervention, because the reconstructed process would rescale the thresholds with the latent index; in the other 87 configurations the panels are those of the reconstructed generator, bit for bit.

\subsection{Development history and evidence status}
\label{sec:design-history}

The code of the earlier simulation was not available, so its data-generating process was reconstructed from the published description and frozen before any of the experiments reported here. Five of the six pre-specified reconstruction checks passed. The sixth, the bias of the historical CDA, failed, and the reconstruction was not recalibrated to remove the failure. Three one-time holdout comparisons with published values, for the contamination ladder at $\rho_e = 0.60$ and for the stress cells for $\tau$ and $N$, failed their numerical tolerances but reproduced the qualitative mechanisms. FINAL\_V1 therefore uses the frozen reconstruction as a fresh, fully explicit simulation environment, not as a recovery of the earlier code, and its results are not interchangeable with those of the earlier study.

The reconstruction and the development studies that followed it (the holdout comparisons, Experiment~5 on design-aware cross-fitted rectifiers and a stabilization study that introduced TDS) had already run several FINAL\_V1 configurations on other seeds, and their results were inspected. These are the 24 primary-grid cells; the $\rho_e = 0.60$ arm of the contamination ladder, 14 cells that include the stress cells for $\kappa = 0.30$ and 0.90; the stress cells for $\tau$, which are also the unequal-validation cells of Experiment~2; the stress cells for $N$; and the baseline pair of Experiment~4, which is a primary-grid configuration. The stabilization study also ran two validation intensities, but at settings other than the stress baseline. No other configuration had been run. The new configurations are the $\rho_e = 0$ arm of the ladder at $\kappa \in \{0.15, 0.30, 0.45, 0.75, 0.90\}$ (10 cells); the uniform-validation cells and the constant-loading arm of Experiment~2 (6 cells); 11 of the 12 cells of Experiment~3; 60 of the 62 cells of Experiment~4; the stress cells for $T$, $\sigma_e$, within-unit variation and all five validation intensities (20 cells, four of which are also Experiment-4 cells); and the dissociation points $\kappa \in \{0.2, 0.4, 0.8, 1.0\}$. Results for the configurations run during development are confirmatory re-estimates on fresh, never-used seeds (Section~4 of the main article). Within the configurations already run, the TDS procedures had been evaluated in only four primary-grid cells, so their results elsewhere are new.

Development results shaped the design and are disclosed here: the displacement of the unweighted cross-fitted rectifier E-5 and the centering of E-12a and E-12b; an RMSE of E-12a below that of E-2; mild undercoverage of E-12a with 35 to 53 labeled clusters; extreme estimates of the identity-predictor rectifiers under sparse validation, and their control by TDS, which never bound for the cross-fitted procedures with 35 or more labeled clusters; the coding non-invariance of the historical CDA; and the tail-driven mean standard error of E-8. Before any FINAL\_V1 replication existed, the protocol of Experiments~1--4 was amended in dated steps, partly in response to these results. E-12a, E-12b, E-12c, E-6H and the three TDS procedures were added, with their eligibility rules; E-10 was defined and its inclusion made conditional on a validation gate; the robust performance measures and seven hypotheses (H1.3b, H1.3c, H2.4b, H2.5, H4.4b, H4.5 and H4.6) were added; the machine-error level 0.50 of Experiment~4 was replaced by the baseline value 0.55; and the controls of Experiment~3, the constant-loading arm of Experiment~2, the seed hierarchy and the fixed ordinal thresholds were specified.

\subsection{Reporting conventions and decision rules}
\label{sec:design-reporting}

The descriptive bands of Section~4 of the main article and the Monte Carlo error rules of the table above were fixed before the run, as was the aggregation rule for cross-cell summaries stated with Table~2 of the main article. Differences between procedures are called detectable only when they exceed three MCSE of the paired difference or when a bootstrap interval excludes the null value; the language of statistical significance is not used. A procedure--cell combination is tail-driven if the ratio of the largest to the smallest RMSE over ten consecutive batches of replications exceeds 2, or if a single replication contributes more than 10\% of the sum of squared errors. Hypotheses carry the labels of the protocol and are decided by their own rules: SUPPORTED and REFUTED have their usual meaning, REFUTED requires the hypothesis's own refutation criterion to be met, NOT SUPPORTED means that a predicted clause fails without that criterion being met, REPORTED marks an open question without a prediction, and ABSENT marks the parts that concern E-10.

\section{Extended simulation results}
\label{sec:results-supp}

All values in this section are from the final prospectively frozen study FINAL\_V1 (pre-run record sealed 3 November 2026), with the package's own rounding; procedure codes are those of Section~\ref{sec:impl-procedures}. A FINAL\_V1 file named in a note is one of the sealed analysis outputs (directory \texttt{analysis/} of the FINAL\_V1 package). The tables and figures follow the order of the experiments.

\subsection{Pre-specified hypotheses}
\label{sec:supp-hypotheses}

Table~\ref{tab:S1} lists the 32 hypotheses with their outcomes under their own decision rules and their evidence status. H1.1, H1.4, H3.2 and H3.4 are REFUTED; the scaling clause of H3.1b is REFUTED and its sign clause SUPPORTED; H4.4b is REFUTED for E-12a and E-12b and SUPPORTED for HT-TDS-I; H2.2 is NOT SUPPORTED, as is H4.3 for every procedure except E-5. Seven entries (H1.3c, H3.5, H4.5, H4.6 and H5.4--H5.6) carry no prediction and are reported, and the parts of H4.2, H4.4 and H4.4b that concern E-10 are ABSENT.

\supptab{tab:S1}{Pre-specified hypotheses and their outcomes under their own decision rules. SUPPORTED; REFUTED: the hypothesis's own refutation criterion is met; NOT SUPPORTED: a predicted clause fails without the refutation criterion being met; REPORTED: open question, no prediction; ABSENT: E-10 (validation gate failed). Evidence status: \emph{prospective} if the cells had never been run before FINAL\_V1, \emph{confirmatory re-estimate} if they had been run during development.}
\begingroup\small\setlength{\tabcolsep}{3pt}\renewcommand{\arraystretch}{1.0}\setlength{\LTleft}{0pt}\setlength{\LTright}{0pt}
\begin{longtable}{>{\raggedright\arraybackslash}p{0.055\textwidth}>{\raggedright\arraybackslash}p{0.37\textwidth}>{\raggedright\arraybackslash}p{0.245\textwidth}>{\raggedright\arraybackslash}p{0.17\textwidth}>{\raggedright\arraybackslash}p{0.10\textwidth}@{}}
\toprule
\multicolumn{1}{@{}l}{ID} & \multicolumn{1}{l}{Prediction (abbreviated)} & \multicolumn{1}{l}{Outcome} & \multicolumn{1}{l}{Evidence status} & \multicolumn{1}{l}{Reported in}\\
\midrule
\endfirsthead
\multicolumn{5}{@{}l}{\textit{Table S1 (continued)}}\\
\toprule
\multicolumn{1}{@{}l}{ID} & \multicolumn{1}{l}{Prediction (abbreviated)} & \multicolumn{1}{l}{Outcome} & \multicolumn{1}{l}{Evidence status} & \multicolumn{1}{l}{Reported in}\\
\midrule
\endhead
\bottomrule
\endlastfoot
H1.1 & Naive bias negative at $\kappa = 0$, increasing in $\kappa$ at $\rho_e = 0.60$, with a zero crossing in $(0, 0.90]$ & REFUTED & Confirmatory re-estimate & \S5.3\\
H1.2 & E-7 bias grows monotonically in $\kappa$ under both $\rho_e$; growth at $\rho_e = 0$ nonzero but smaller & SUPPORTED & Conf.\ ($\rho_e = 0.60$); prosp.\ ($\rho_e = 0$) & \S5.3\\
H1.3 & E-6, E-8, E-9: $|$bias$| < 0.02$ at every $\kappa$, both $\rho_e$ & SUPPORTED & Conf.\ ($\rho_e = 0.60$); prosp.\ ($\rho_e = 0$) & \S5.3\\
H1.3b & E-12a, E-12b: $|$bias$| < 0.02$ at every $\kappa$, both $\rho_e$ & SUPPORTED & Prospective ($\kappa = 0$, 0.60: conf.) & \S5.3\\
H1.3c & E-5, E-12c: $\kappa = 0$ displacement and its change along the ladder & REPORTED & Mixed & \S5.3\\
H1.4 & Mean SE within 10\% of empirical SE for E-4, E-6, E-8, E-9 at every $\kappa$ & REFUTED & Conf.\ ($\rho_e = 0.60$); prosp.\ ($\rho_e = 0$) & \S5.3; Fig.~S6\\
\addlinespace[2pt]
H2.1 & E-5 within 3 MCSE of zero under uniform validation; displaced by $\ge 3$ MCSE in (A1, $\tau = 0.30$) & SUPPORTED & (i) prospective; (ii) confirmatory & \S5.1\\
H2.1b & Interaction contrast $\Delta$ nonzero by $\ge 3$ MCSE & SUPPORTED & Prospective & \S5.1\\
H2.2 & E-5 coverage $\ge 0.940$ in both uniform cells and $< 0.920$ in (A1, $\tau = 0.30$) & NOT SUPPORTED & A0 prospective; A1 confirmatory & \S5.1\\
H2.3 & E-5 bias in (A1, $\tau = 0.30$) has the sign of the predicted displacement (magnitude reported) & SUPPORTED & Confirmatory re-estimate & \S5.1\\
H2.4 & E-2, E-6, E-8, E-9: A1 $-$ A0 bias differences within 3 MCSE & SUPPORTED & A1 confirmatory; A0 prospective & \S5.1; Table~S3\\
H2.4b & E-12a, E-12b: A1 $-$ A0 bias differences within 3 MCSE & SUPPORTED & A0 prospective; A1 confirmatory & \S5.1; Table~S3\\
H2.5 & E-12c centered under uniform validation and displaced wherever E-5 is & SUPPORTED & A0 prospective; A1 confirmatory & \S5.1\\
\addlinespace[2pt]
H3.1 & E-1 displacement detectable at $T = 8$ & SUPPORTED & Prospective & \S5.3\\
H3.1b & Sign of $d(T)$ consistent across $T$; magnitude follows H3.2 & Sign clause SUPPORTED; scaling clause REFUTED & Prospective & \S5.3\\
H3.2 & Log--log slope consistent with $-1$ (95\% interval contains $-1$) & REFUTED & Prospective & \S5.3\\
H3.3 & Displacement negative; no detectable positive $d(T)$ & SUPPORTED & Prospective & \S5.3\\
H3.4 & Control-arm bias ($\bar\kappa = 0$) shows no $T$-dependence & REFUTED & Prospective ($T = 8$: conf.) & \S5.3\\
H3.5 & Positioning: strict-exogeneity violation of Nickell type (no test) & REPORTED & -- & Table~S8\\
\addlinespace[2pt]
H4.1 & Some rectified procedure pays in at least one unflagged grid cell & SUPPORTED & Prospective; not informative for E-12a, E-12b & \S5.2\\
H4.2 & E-10 at the baseline (open question); record interpretation rule for E-6, E-12a, E-12b & E-10 part ABSENT; rule applied to E-6, E-12a, E-12b: branch 1 (E-12a, E-12b attain $R_{\mathrm{RMSE}} < 1$ at the baseline) & Baseline conf.; uniform cell prosp. & \S5.2\\
H4.3 & Crossover boundary moves toward larger $f$ as machine error falls & SUPPORTED for E-5; NOT SUPPORTED for E-4, E-6, HT-TDS-I, PS-TDS-I, E-9, E-12a, E-12b & Prospective & \S5.2; Fig.~S2\\
H4.4 & E-6 coverage $\ge 0.93$ across the grid & E-10 ABSENT; E-6 SUPPORTED & Prospective & \S5.4\\
H4.4b & As H4.4 for E-12a, E-12b, HT-TDS-I & E-10 ABSENT; HT-TDS-I SUPPORTED; E-12a, E-12b REFUTED & Prospective & \S5.4\\
H4.5 & Cells where E-12a, E-12b do not pay or are excluded in $> 5$\% of samples (open) & REPORTED (open question) & Prospective & Table~S5\\
H4.6 & TDS against unstabilized identity rectifiers under sparse validation (open) & REPORTED (open question) & Prospective & Table~S10\\
\addlinespace[2pt]
H5.1 & E-12a, E-12b not materially displaced in any of 32 cells; median coverage $\ge 0.93$ & SUPPORTED & Confirmatory re-estimate & \S5.1; Fig.~S1\\
H5.2 & E-12c displaced at $\tau = 0.30$ with the sign of E-5 & SUPPORTED & Confirmatory re-estimate & \S5.1; Fig.~S1\\
H5.3 & Coverage decline from $N = 250$ to 600 within 3 MCSE for E-12a, E-12b, beyond it for E-5, E-12c & SUPPORTED & Confirmatory re-estimate & \S5.1; Fig.~S1\\
H5.4 & RMSE and width of E-12a, E-12b against E-5 (open) & REPORTED (open question) & Confirmatory re-estimate & Table~S2\\
H5.5 & RMSE of E-12b against E-12a (open) & REPORTED (open question) & Confirmatory re-estimate & Table~S2\\
H5.6 & E-6H against E-6 (open) & REPORTED (open question) & Confirmatory re-estimate & Tables~S2, S10\\
\end{longtable}
\vspace{-0.6\baselineskip}\par\noindent\textit{Note.} Predictions are abbreviated; the full statements and refutation criteria are in the protocol and the pre-run record. ``Reported in'' gives the subsection of the main article (\S) or the table or figure of this Supplement that carries the evidence; the cell-level evidence for every hypothesis is in the FINAL\_V1 file \texttt{hypotheses/HYPOTHESIS\_EVIDENCE.json}. Procedure codes as in Table~1 of the main article and Section~\ref{sec:impl-procedures}; E-6H is the H\'ajek point-estimator variant with a clustered-sandwich convention.\par
\endgroup\par\medskip

\subsection{Primary grid}
\label{sec:supp-primary}

Table~2 of the main article reports the conventional measures for twelve procedures; Table~\ref{tab:S2} adds the remaining four (Panel A) and robust companion measures for all sixteen (Panel B). The jackknife variance of E-8 overstates the empirical SE of the point estimate it shares with E-6 (mean SE 0.1310 against 0.1076). The H\'ajek variant E-6H has a smaller RMSE than E-6, but its variance convention was not verified, so its coverage is reported for completeness only. The robust measures separate the tails from the bulk of the sampling distribution: E-6 and E-8 are tail-driven in 3 of the 12 cells, with a largest single-replication share of the squared errors of 0.410, whereas their MAD-based SD (0.0835) is well below their empirical SE. The naive estimator has the smallest RMSE in the three cells with $\rho_e = 0.60$ and $\kappa = 0.60$, where contamination bias partly offsets attenuation, and E-12b has the smallest RMSE in the other nine; the spectral floor of E-9 binds in every primary replication.

\supptab{tab:S2}{Primary grid ($\gamma_W = 0.15$; ICC $\in\{0.10, 0.30, 0.50\}$ $\times$ $\rho_e \in \{0, 0.60\}$ $\times$ $\kappa \in \{0, 0.60\}$; $N = 300$, $T = 8$, $\pi = (0.15, 0.30, 0.60)$, $\tau = 0.10$), 5,000 replications per cell. Panel A: conventional measures, aggregated as in Table~2 of the main article (frozen rule), for the four procedures not shown there. Panel B: robust companion measures for every procedure, means over the 12 non-null cells except where stated.}
\begingroup\small\setlength{\tabcolsep}{1.9pt}\renewcommand{\arraystretch}{1.0}\setlength{\LTleft}{0pt}\setlength{\LTright}{0pt}
\begin{longtable}{@{\extracolsep{\fill}}lrrrrrrrrrrr@{}}
\toprule
\multicolumn{1}{@{}l}{Procedure} & Bias & Med.\ bias & Emp.\ SE & Mean SE & RMSE & \multicolumn{3}{c}{Coverage} & Width & Type I & Power\\
\cmidrule(lr){7-9}
 & & & & & & med. & min & max & & & \\
\midrule
\endfirsthead
\multicolumn{12}{@{}l}{\textit{Table S2 (continued)}}\\
\toprule
\multicolumn{1}{@{}l}{Procedure} & Bias & Med.\ bias & Emp.\ SE & Mean SE & RMSE & \multicolumn{3}{c}{Coverage} & Width & Type I & Power\\
\cmidrule(lr){7-9}
 & & & & & & med. & min & max & & & \\
\midrule
\endhead
\bottomrule
\endlastfoot
\multicolumn{12}{@{}l}{\textit{Panel A. Conventional measures for the procedures not shown in Table~2 of the main article}}\\
E-6H\enspace H\'ajek variant & +0.0048 & +0.0026 & 0.0840 & 0.0896 & 0.0841 & 0.975 & 0.971 & 0.982 & 0.331 & 0.021 & 0.423\\
E-8\enspace HT rectifier, jackknife SE & +0.0096 & +0.0019 & 0.1076 & 0.1310 & 0.1081 & 0.967 & 0.959 & 0.980 & 0.326 & 0.025 & 0.429\\
PS-TDS-I\enspace Post-stratified, TDS & +0.0048 & +0.0026 & 0.0862 & 0.0922 & 0.0864 & 0.975 & 0.970 & 0.982 & 0.334 & 0.020 & 0.407\\
HT-TDS-CF\enspace CF (E-12a fit), HT, TDS & +0.0016 & +0.0015 & 0.0555 & 0.0549 & 0.0555 & 0.944 & 0.937 & 0.948 & 0.213 & 0.056 & 0.775\\
\end{longtable}
\par\smallskip\noindent\textit{Panel B. Robust companion measures}\par
\begin{longtable}{@{\extracolsep{\fill}}lrrrrrrrr@{}}
\toprule
\multicolumn{1}{@{}l}{Procedure} & MAD SD & Median SE & Med.\ SE/MAD & Med.\ $|$error$|$ & Mean/emp.\ SE & Tail-driven & Max batch & Max tail\\
 & & & & & & cells & RMSE ratio & share SSE\\
\midrule
\endfirsthead
\multicolumn{9}{@{}l}{\textit{Table S2, Panel B (continued)}}\\
\toprule
\multicolumn{1}{@{}l}{Procedure} & MAD SD & Median SE & Med.\ SE/MAD & Med.\ $|$error$|$ & Mean/emp.\ SE & Tail-driven & Max batch & Max tail\\
 & & & & & & cells & RMSE ratio & share SSE\\
\midrule
\endhead
\bottomrule
\endlastfoot
E-1\enspace Naive & 0.0221 & 0.0221 & 0.998 & 0.0826 & 1.003 & 0 of 12 & 1.13 & 0.002\\
E-2\enspace Labeled-only IPW & 0.0655 & 0.0636 & 0.971 & 0.0442 & 0.978 & 0 of 12 & 1.12 & 0.005\\
E-3\enspace PPI, obs.-level SE & 0.0638 & 0.0602 & 0.942 & 0.0432 & 0.938 & 0 of 12 & 1.21 & 0.006\\
E-4\enspace PPI, cluster-robust SE & 0.0638 & 0.0673 & 1.055 & 0.0432 & 1.055 & 0 of 12 & 1.21 & 0.006\\
E-5\enspace Unweighted CF rectifier & 0.0509 & 0.0504 & 0.991 & 0.0431 & 0.999 & 0 of 12 & 1.12 & 0.004\\
E-6\enspace HT rectifier & 0.0835 & 0.0842 & 1.008 & 0.0563 & 0.986 & 3 of 12 & 4.05 & 0.410\\
E-6H\enspace H\'ajek variant & 0.0803 & 0.0845 & 1.052 & 0.0543 & 1.066 & 0 of 12 & 1.17 & 0.008\\
E-7\enspace Regression calibration & 0.0585 & 0.0587 & 1.003 & 0.0853 & 1.005 & 0 of 12 & 1.15 & 0.004\\
E-8\enspace HT rectifier, jackknife SE & 0.0835 & 0.0832 & 0.996 & 0.0563 & 1.131 & 3 of 12 & 4.05 & 0.410\\
E-9\enspace Historical CDA & 0.0798 & 0.0815 & 1.021 & 0.0538 & 1.025 & 0 of 12 & 1.21 & 0.024\\
E-12a\enspace CF, unweighted fit, HT & 0.0553 & 0.0543 & 0.981 & 0.0373 & 0.989 & 0 of 12 & 1.14 & 0.004\\
E-12b\enspace CF, weighted fit, HT & 0.0550 & 0.0541 & 0.983 & 0.0371 & 0.990 & 0 of 12 & 1.14 & 0.004\\
E-12c\enspace CF, weighted fit, uniform & 0.0509 & 0.0503 & 0.990 & 0.0425 & 0.999 & 0 of 12 & 1.13 & 0.004\\
HT-TDS-I\enspace HT rectifier, TDS & 0.0835 & 0.0842 & 1.008 & 0.0563 & 0.992 & 0 of 12 & 1.38 & 0.038\\
PS-TDS-I\enspace Post-stratified, TDS & 0.0814 & 0.0852 & 1.046 & 0.0548 & 1.068 & 0 of 12 & 1.21 & 0.024\\
HT-TDS-CF\enspace CF (E-12a fit), HT, TDS & 0.0553 & 0.0543 & 0.981 & 0.0373 & 0.989 & 0 of 12 & 1.14 & 0.004\\
\end{longtable}
\vspace{-0.6\baselineskip}\par\noindent\textit{Note.} MAD SD: median-absolute-deviation-based SD of the estimates; median SE over MAD SD; median absolute error; mean SE over empirical SE. A cell is tail-driven if the ratio of the largest to the smallest RMSE over ten consecutive batches of replications exceeds 2, or if a single replication contributes more than 10\% of the sum of squared errors; the last two columns give the maxima of these two quantities over the 12 cells. Largest MCSE of the conventional measures over all procedures other than E-6 and E-8 (Table~2 of the main article and Panel A): bias 0.0005, RMSE 0.0008, median coverage 0.0026. E-8 has the point estimate of E-6; HT-TDS-CF applies TDS to the fit of E-12a, never binds and coincides with E-12a in every replication; the variance estimator of E-6H was not verified, so its coverage is reported for completeness only. Open questions H5.4 and H5.5: E-12a and E-12b have a smaller RMSE than E-5 (0.0555 and 0.0553 against 0.0618) and wider intervals (0.213 and 0.212 against 0.197), and differ little from each other.\par
\endgroup\par\medskip

\subsection{Informative validation}
\label{sec:supp-validation}

\begin{figure}[tbp]
\centering
\includegraphics{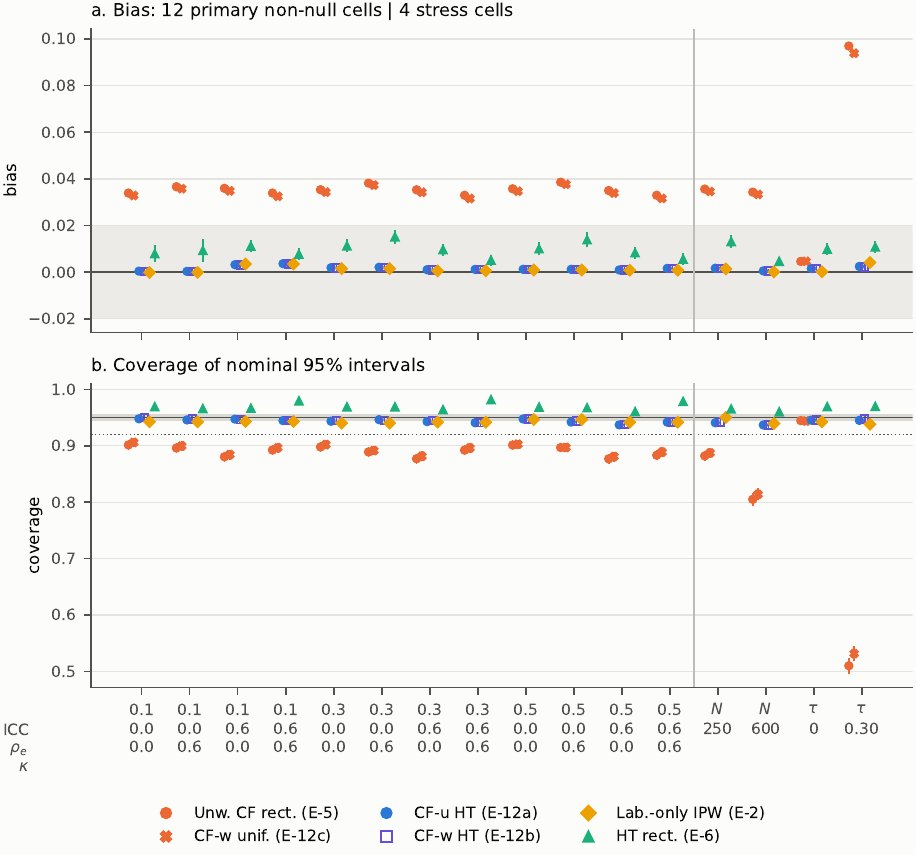}
\caption{Experiment-5 re-evaluation on FINAL\_V1 panels: (a) bias and (b) coverage of nominal 95\% intervals for E-5, E-12c, E-12a, E-12b, E-2 and E-6 in the 12 primary non-null cells and four stress cells ($N = 250$, $N = 600$, $\tau = 0$, $\tau = 0.30$; $\gamma_W = 0.15$), 5,000 replications per cell. The four cross-fitted procedures cross an unweighted or design-weighted calibration fit with a uniform or design-unbiased rectifier weight. Per-cell values (categories, not joined); bars $\pm 1.96$ MCSE; gray bands: $|\text{bias}| < 0.02$ and $0.95 \pm 1.96$ MCSE; dotted line: 0.920. Values for all 32 configurations (24 primary and 8 stress, with their $\gamma_W = 0$ companions) are in the FINAL\_V1 file \texttt{experiments/Exp5\_reevaluation/Exp5\_32\_cells\_paired.csv}.}
\label{fig:S1}
\end{figure}

Table~\ref{tab:S3} reports Experiment~2 for every procedure; its Panel~F gives the observed and predicted displacements that Figure~1(b) of the main article plots. Under unequal validation with heterogeneous slopes, the uniform-weight cross-fitted rectifiers also lose size: the Type I error of E-5 and E-12c is 0.4424 and 0.4206, against 0.0480 for E-12a. Regression calibration is displaced in the cells that combine heterogeneous slopes with stratum-varying loadings, under uniform as well as unequal validation (bias $-0.0456$ and $-0.0472$; coverage 0.8610 and 0.8620), but not in the constant-loading arm ($+0.0016$). The stress grid (Table~\ref{tab:S4}), whose baseline has unequal validation and $\tau = 0.10$, shows the consequence for inference: E-5 covers 0.945 at $\tau = 0$, 0.877 at the baseline and 0.510 at $\tau = 0.30$, whereas E-12a and E-12b stay between 0.943 and 0.947. Figure~\ref{fig:S1} shows the Experiment-5 re-evaluation, which confirms the three classifications obtained during development; the paired difference between the coverage declines of E-5 and E-12a as $N$ rises from 250 to 600, the contrast motivated by Corollary~1, is 0.073 (MCSE 0.007).

\supptab{tab:S3}{Experiment 2, every procedure. A0: uniform validation ($\pi_s = 0.35$); A1: unequal validation, $\pi = (0.15, 0.30, 0.60)$; constant-$\lambda_1$ arm: A1 with $\lambda_1(s) = 0.90$ in every stratum. ICC 0.30, $\rho_e = 0.60$, $\kappa = 0$, $N = 300$, $T = 8$; 5,000 replications per cell, independent streams per cell. Panels A--C: per-cell bias, coverage and Type I error; Panel D: difference between the bias under unequal (A1) and uniform (A0) validation; Panel E: realized stratum moment corrections $D_s$ for the coefficient of interest, by prediction rule; Panel F: observed bias against the displacement predicted by Proposition~1 (Figure~1(b) of the main article).}
\begingroup\small\setlength{\tabcolsep}{2.5pt}\renewcommand{\arraystretch}{1.0}\setlength{\LTleft}{0pt}\setlength{\LTright}{0pt}
\begin{longtable}{@{\extracolsep{\fill}}lrrrrrr@{}}
\toprule
 & \multicolumn{2}{c}{Uniform validation (A0)} & \multicolumn{2}{c}{Unequal validation (A1)} & \multicolumn{2}{c}{A1, constant $\lambda_1$}\\
\cmidrule(lr){2-3}\cmidrule(lr){4-5}\cmidrule(lr){6-7}
\multicolumn{1}{@{}l}{Procedure} & $\tau = 0$ & $\tau = 0.30$ & $\tau = 0$ & $\tau = 0.30$ & $\tau = 0$ & $\tau = 0.30$\\
\midrule
\endfirsthead
\multicolumn{7}{@{}l}{\textit{Table S3 (continued)}}\\
\toprule
 & \multicolumn{2}{c}{Uniform validation (A0)} & \multicolumn{2}{c}{Unequal validation (A1)} & \multicolumn{2}{c}{A1, constant $\lambda_1$}\\
\cmidrule(lr){2-3}\cmidrule(lr){4-5}\cmidrule(lr){6-7}
\multicolumn{1}{@{}l}{Procedure} & $\tau = 0$ & $\tau = 0.30$ & $\tau = 0$ & $\tau = 0.30$ & $\tau = 0$ & $\tau = 0.30$\\
\midrule
\endhead
\bottomrule
\endlastfoot
\multicolumn{7}{@{}l}{\textit{Panel A. Bias (MCSE), $\gamma_W = 0.15$}}\\
E-1 & $-$0.0878 (0.0003) & $-$0.1078 (0.0003) & $-$0.0878 (0.0003) & $-$0.1084 (0.0003) & $-$0.0845 (0.0003) & $-$0.0843 (0.0003)\\
E-2 & +0.0001 (0.0007) & +0.0007 (0.0008) & +0.0002 (0.0008) & +0.0041 (0.0010) & $-$0.0002 (0.0008) & +0.0054 (0.0010)\\
E-3 & +0.0042 (0.0009) & +0.0031 (0.0009) & +0.0002 (0.0008) & +0.0219 (0.0008) & $-$0.0005 (0.0009) & +0.0051 (0.0009)\\
E-4 & +0.0042 (0.0009) & +0.0031 (0.0009) & +0.0002 (0.0008) & +0.0219 (0.0008) & $-$0.0005 (0.0009) & +0.0051 (0.0009)\\
E-5 & +0.0014 (0.0006) & +0.0012 (0.0007) & +0.0046 (0.0006) & +0.0970 (0.0007) & +0.0005 (0.0006) & +0.0817 (0.0007)\\
E-6 & +0.0068 (0.0009) & +0.0064 (0.0010) & +0.0099 (0.0013) & +0.0108 (0.0012) & +0.0086 (0.0012) & +0.0090 (0.0012)\\
E-6H & +0.0042 (0.0009) & +0.0031 (0.0009) & +0.0049 (0.0010) & +0.0061 (0.0011) & +0.0047 (0.0011) & +0.0057 (0.0011)\\
E-7 & +0.0039 (0.0007) & $-$0.0456 (0.0007) & +0.0044 (0.0007) & $-$0.0472 (0.0007) & +0.0015 (0.0007) & +0.0016 (0.0007)\\
E-8 & +0.0068 (0.0009) & +0.0064 (0.0010) & +0.0099 (0.0013) & +0.0108 (0.0012) & +0.0086 (0.0012) & +0.0090 (0.0012)\\
E-9 & +0.0023 (0.0009) & +0.0011 (0.0009) & +0.0028 (0.0010) & +0.0041 (0.0011) & +0.0027 (0.0011) & +0.0039 (0.0011)\\
E-12a & +0.0014 (0.0006) & +0.0012 (0.0007) & +0.0015 (0.0007) & +0.0024 (0.0008) & +0.0013 (0.0007) & +0.0034 (0.0008)\\
E-12b & +0.0014 (0.0006) & +0.0012 (0.0007) & +0.0015 (0.0007) & +0.0023 (0.0008) & +0.0013 (0.0007) & +0.0034 (0.0008)\\
E-12c & +0.0014 (0.0006) & +0.0012 (0.0007) & +0.0047 (0.0006) & +0.0939 (0.0007) & +0.0005 (0.0006) & +0.0819 (0.0007)\\
HT-TDS-I & +0.0068 (0.0009) & +0.0064 (0.0010) & +0.0101 (0.0012) & +0.0108 (0.0012) & +0.0086 (0.0012) & +0.0090 (0.0012)\\
PS-TDS-I & +0.0041 (0.0009) & +0.0030 (0.0009) & +0.0047 (0.0011) & +0.0061 (0.0011) & +0.0047 (0.0011) & +0.0058 (0.0011)\\
HT-TDS-CF & +0.0014 (0.0006) & +0.0012 (0.0007) & +0.0015 (0.0007) & +0.0024 (0.0008) & +0.0013 (0.0007) & +0.0034 (0.0008)\\
\addlinespace[3pt]
\multicolumn{7}{@{}l}{\textit{Panel B. Coverage of nominal 95\% intervals, $\gamma_W = 0.15$}}\\
E-1 & 0.0102 & 0.0012 & 0.0094 & 0.0006 & 0.0150 & 0.0288\\
E-2 & 0.9404 & 0.9534 & 0.9426 & 0.9384 & 0.9436 & 0.9378\\
E-3 & 0.9476 & 0.9414 & 0.9384 & 0.9280 & 0.9302 & 0.9380\\
E-4 & 0.9716 & 0.9728 & 0.9616 & 0.9764 & 0.9598 & 0.9718\\
E-5 & 0.9396 & 0.9582 & 0.9448 & 0.5100 & 0.9426 & 0.6096\\
E-6 & 0.9646 & 0.9652 & 0.9694 & 0.9698 & 0.9586 & 0.9692\\
E-6H & 0.9716 & 0.9728 & 0.9742 & 0.9786 & 0.9668 & 0.9758\\
E-7 & 0.9504 & 0.8610 & 0.9520 & 0.8620 & 0.9520 & 0.9562\\
E-8 & 0.9648 & 0.9654 & 0.9686 & 0.9690 & 0.9572 & 0.9682\\
E-9 & 0.9666 & 0.9666 & 0.9734 & 0.9804 & 0.9648 & 0.9752\\
E-12a & 0.9394 & 0.9594 & 0.9456 & 0.9452 & 0.9408 & 0.9456\\
E-12b & 0.9394 & 0.9594 & 0.9456 & 0.9474 & 0.9402 & 0.9456\\
E-12c & 0.9396 & 0.9582 & 0.9440 & 0.5316 & 0.9422 & 0.6074\\
HT-TDS-I & 0.9646 & 0.9652 & 0.9694 & 0.9698 & 0.9586 & 0.9692\\
PS-TDS-I & 0.9708 & 0.9716 & 0.9764 & 0.9794 & 0.9672 & 0.9776\\
HT-TDS-CF & 0.9394 & 0.9594 & 0.9456 & 0.9452 & 0.9408 & 0.9456\\
\addlinespace[3pt]
\multicolumn{7}{@{}l}{\textit{Panel C. Type I error at nominal 0.05, $\gamma_W = 0$ companions (no companions in the constant-$\lambda_1$ arm)}}\\
E-1 & 0.0570 & 0.1534 & 0.0584 & 0.1596 & -- & --\\
E-2 & 0.0468 & 0.0452 & 0.0638 & 0.0608 & -- & --\\
E-3 & 0.0584 & 0.0606 & 0.0602 & 0.0800 & -- & --\\
E-4 & 0.0350 & 0.0322 & 0.0378 & 0.0398 & -- & --\\
E-5 & 0.0512 & 0.0428 & 0.0564 & 0.4424 & -- & --\\
E-6 & 0.0334 & 0.0316 & 0.0226 & 0.0218 & -- & --\\
E-6H & 0.0350 & 0.0322 & 0.0230 & 0.0238 & -- & --\\
E-7 & 0.0566 & 0.1536 & 0.0574 & 0.1600 & -- & --\\
E-8 & 0.0334 & 0.0314 & 0.0246 & 0.0238 & -- & --\\
E-9 & 0.0344 & 0.0350 & 0.0284 & 0.0264 & -- & --\\
E-12a & 0.0516 & 0.0428 & 0.0584 & 0.0480 & -- & --\\
E-12b & 0.0516 & 0.0428 & 0.0572 & 0.0478 & -- & --\\
E-12c & 0.0512 & 0.0428 & 0.0568 & 0.4206 & -- & --\\
HT-TDS-I & 0.0334 & 0.0316 & 0.0226 & 0.0218 & -- & --\\
PS-TDS-I & 0.0348 & 0.0336 & 0.0220 & 0.0222 & -- & --\\
HT-TDS-CF & 0.0516 & 0.0428 & 0.0584 & 0.0480 & -- & --\\
\end{longtable}
\par\smallskip\noindent\textit{Panel D. Bias under A1 minus bias under A0 (MCSE)}\par
\begin{longtable}{@{\extracolsep{\fill}}lrrrr@{}}
\toprule
 & \multicolumn{2}{c}{$\gamma_W = 0.15$} & \multicolumn{2}{c}{$\gamma_W = 0$}\\
\cmidrule(lr){2-3}\cmidrule(lr){4-5}
\multicolumn{1}{@{}l}{Procedure} & $\tau = 0$ & $\tau = 0.30$ & $\tau = 0$ & $\tau = 0.30$\\
\midrule
\endfirsthead
\multicolumn{5}{@{}l}{\textit{Table S3, Panel D (continued)}}\\
\toprule
 & \multicolumn{2}{c}{$\gamma_W = 0.15$} & \multicolumn{2}{c}{$\gamma_W = 0$}\\
\cmidrule(lr){2-3}\cmidrule(lr){4-5}
\multicolumn{1}{@{}l}{Procedure} & $\tau = 0$ & $\tau = 0.30$ & $\tau = 0$ & $\tau = 0.30$\\
\midrule
\endhead
\bottomrule
\endlastfoot
E-2 & 0.0000 (0.0011) & +0.0034 (0.0012) & $-$0.0008 (0.0011) & +0.0029 (0.0012)\\
E-6 & +0.0031 (0.0016) & +0.0045 (0.0016) & $-$0.0025 (0.0014) & $-$0.0029 (0.0015)\\
E-8 & +0.0031 (0.0016) & +0.0045 (0.0016) & $-$0.0025 (0.0014) & $-$0.0029 (0.0015)\\
E-9 & +0.0005 (0.0014) & +0.0030 (0.0014) & $-$0.0022 (0.0013) & $-$0.0029 (0.0014)\\
E-12a & +0.0001 (0.0009) & +0.0012 (0.0010) & $-$0.0014 (0.0009) & $-$0.0011 (0.0010)\\
E-12b & +0.0001 (0.0009) & +0.0010 (0.0010) & $-$0.0015 (0.0009) & $-$0.0013 (0.0010)\\
E-4 & $-$0.0039 (0.0012)$^{*}$ & +0.0188 (0.0012)$^{*}$ & $-$0.0015 (0.0012) & +0.0181 (0.0012)$^{*}$\\
E-5 & +0.0032 (0.0009)$^{*}$ & +0.0957 (0.0010)$^{*}$ & $-$0.0012 (0.0009) & +0.0903 (0.0010)$^{*}$\\
E-12c & +0.0033 (0.0009)$^{*}$ & +0.0926 (0.0010)$^{*}$ & $-$0.0012 (0.0009) & +0.0871 (0.0010)$^{*}$\\
\end{longtable}
\par\smallskip\noindent\textit{Panel E. Stratum moment corrections $D_s$ (MCSE), $\gamma_W = 0.15$}\par
\begin{longtable}{@{\extracolsep{\fill}}llrrr@{}}
\toprule
\multicolumn{1}{@{}l}{Cell} & Prediction rule & Stratum 1 & Stratum 2 & Stratum 3\\
\midrule
\endfirsthead
\multicolumn{5}{@{}l}{\textit{Table S3, Panel E (continued)}}\\
\toprule
\multicolumn{1}{@{}l}{Cell} & Prediction rule & Stratum 1 & Stratum 2 & Stratum 3\\
\midrule
\endhead
\bottomrule
\endlastfoot
A0, $\tau = 0$ & identity ($Z_L$) & +0.527 (0.002) & +0.789 (0.003) & +0.555 (0.003)\\
 & cross-fitted, unweighted fit & $-$0.021 (0.001) & $-$0.002 (0.001) & +0.026 (0.002)\\
 & cross-fitted, weighted fit & $-$0.021 (0.001) & $-$0.002 (0.001) & +0.026 (0.002)\\
\addlinespace[2pt]
A0, $\tau = 0.30$ & identity ($Z_L$) & +0.568 (0.002) & +0.792 (0.003) & +0.852 (0.003)\\
 & cross-fitted, unweighted fit & $-$0.492 (0.002) & $-$0.002 (0.001) & +0.635 (0.002)\\
 & cross-fitted, weighted fit & $-$0.492 (0.002) & $-$0.002 (0.001) & +0.635 (0.002)\\
\addlinespace[2pt]
A1, $\tau = 0$ & identity ($Z_L$) & +0.525 (0.002) & +0.792 (0.003) & +0.549 (0.003)\\
 & cross-fitted, unweighted fit & $-$0.028 (0.001) & $-$0.015 (0.001) & +0.013 (0.002)\\
 & cross-fitted, weighted fit & $-$0.020 (0.001) & $-$0.003 (0.001) & +0.022 (0.002)\\
\addlinespace[2pt]
A1, $\tau = 0.30$ & identity ($Z_L$) & +0.572 (0.003) & +0.789 (0.003) & +0.852 (0.003)\\
 & cross-fitted, unweighted fit & $-$0.519 (0.002) & $-$0.017 (0.001) & +0.636 (0.002)\\
 & cross-fitted, weighted fit & $-$0.489 (0.002) & $-$0.005 (0.001) & +0.634 (0.002)\\
\addlinespace[2pt]
A1, const.\ $\lambda_1$, $\tau = 0$ & identity ($Z_L$) & +0.526 (0.002) & +0.722 (0.003) & +0.527 (0.002)\\
 & cross-fitted, unweighted fit & $-$0.004 (0.002) & +0.010 (0.001) & $-$0.005 (0.002)\\
 & cross-fitted, weighted fit & $-$0.004 (0.002) & +0.010 (0.001) & $-$0.005 (0.002)\\
\addlinespace[2pt]
A1, const.\ $\lambda_1$, $\tau = 0.30$ & identity ($Z_L$) & +0.488 (0.002) & +0.725 (0.003) & +0.559 (0.002)\\
 & cross-fitted, unweighted fit & $-$0.489 (0.002) & +0.013 (0.001) & +0.478 (0.002)\\
 & cross-fitted, weighted fit & $-$0.490 (0.002) & +0.012 (0.001) & +0.479 (0.002)\\
\end{longtable}
\par\smallskip\noindent\textit{Panel F. Observed bias and predicted selected-mixture displacement, $\gamma_W = 0.15$}\par
\begin{longtable}{@{\extracolsep{\fill}}lrrrrrrrrr@{}}
\toprule
 & \multicolumn{3}{c}{E-5} & \multicolumn{3}{c}{E-12c} & \multicolumn{3}{c}{E-4}\\
\cmidrule(lr){2-4}\cmidrule(lr){5-7}\cmidrule(lr){8-10}
\multicolumn{1}{@{}l}{Cell} & Observed & Predicted & Ratio & Observed & Predicted & Ratio & Observed & Predicted & Ratio\\
\midrule
\endfirsthead
\multicolumn{10}{@{}l}{\textit{Table S3, Panel F (continued)}}\\
\toprule
 & \multicolumn{3}{c}{E-5} & \multicolumn{3}{c}{E-12c} & \multicolumn{3}{c}{E-4}\\
\cmidrule(lr){2-4}\cmidrule(lr){5-7}\cmidrule(lr){8-10}
\multicolumn{1}{@{}l}{Cell} & Observed & Predicted & Ratio & Observed & Predicted & Ratio & Observed & Predicted & Ratio\\
\midrule
\endhead
\bottomrule
\endlastfoot
A1, $\tau = 0$ & +0.0046 & +0.0036 (0.0002) & 1.288 & +0.0047 & +0.0036 (0.0002) & 1.284 & +0.0002 & $-$0.0022 (0.0003) & $-$0.105\\
A1, $\tau = 0.30$ & +0.0970 & +0.0965 (0.0003) & 1.004 & +0.0939 & +0.0935 (0.0003) & 1.004 & +0.0219 & +0.0199 (0.0003) & 1.098\\
A1, constant $\lambda_1$, $\tau = 0.30$ & +0.0817 & +0.0806 (0.0003) & 1.014 & +0.0819 & +0.0809 (0.0003) & 1.013 & +0.0051 & +0.0028 (0.0003) & 1.837\\
\end{longtable}
\vspace{-0.6\baselineskip}\par\noindent\textit{Note.} Largest MCSE: coverage 0.0071, Type I error 0.0070. Panel D (O2.4): $^{*}$ difference larger than three MCSE; H2.4 concerns E-2, E-6, E-8 and E-9 and H2.4b E-12a and E-12b. Panel E (O2.5): stratum means, evaluated at $\theta_0$ in each replication and averaged (MCSE in parentheses), of the unit moment difference between the human construct and the procedure's prediction rule; the identity rule is that of E-4, E-6, E-8 and E-9, the unweighted cross-fitted rule that of E-5 and E-12a, and the weighted rule that of E-12b and E-12c. The rectifier stratum shares of the unweighted rectifier are $q = (0.14, 0.29, 0.57)$ under A1, against $p = (1/3, 1/3, 1/3)$; under A0 they equal $p$. Panel F: predicted = selected-mixture displacement of Proposition~1 (Section~\ref{sec:impl-diagnostics}), evaluated in each replication at $\theta_0$ with the realized rectifier stratum shares and the realized stratum moment corrections $D_s$ of the procedure's own prediction rule, mapped to the coefficient scale, and averaged over replications (MCSE in parentheses); ratio = observed/predicted. For E-12a and E-12b the predicted displacement is at most 0.0010 in absolute value in these cells. Interaction contrast $\Delta = [b(\mathrm{A1},\tau{=}0.30) - b(\mathrm{A1},\tau{=}0)] - [b(\mathrm{A0},\tau{=}0.30) - b(\mathrm{A0},\tau{=}0)]$: E-5 +0.0925 (0.0013), E-12c +0.0894 (0.0013), E-4 +0.0227 (0.0017), E-12a +0.0011 (0.0014), E-12b +0.0009 (0.0014). No procedure fails in more than 5\% of replications in any cell.\par
\endgroup\par\medskip

\supptab{tab:S4}{Stress grid: 16 one-factor departures from the stress baseline and the baseline itself, each with its $\gamma_W = 0$ null companion; 5,000 replications per cell. Stress baseline: $N = 300$, $T = 8$, ICC 0.30, $\rho_e = 0.60$, $\kappa = 0$, $\tau = 0.10$, $\pi = (0.15, 0.30, 0.60)$ (105 expected labeled clusters), machine-error SD $\sigma_e = 0.55$, within-unit SD of $Z_H$ 0.62. Factors are varied one at a time and are not crossed. Per-cell values.}
\begingroup\small\setlength{\tabcolsep}{1.4pt}\renewcommand{\arraystretch}{1.0}\setlength{\LTleft}{0pt}\setlength{\LTright}{0pt}
\begin{longtable}{@{\extracolsep{\fill}}lrrrrrrrrrrrrr@{}}
\toprule
\multicolumn{1}{@{}l}{Condition} & E-1 & E-7 & E-2 & E-4 & E-5 & E-12c & E-12a & E-12b & E-6 & E-8 & HT-TDS-I & PS-TDS-I & E-9\\
\midrule
\endfirsthead
\multicolumn{14}{@{}l}{\textit{Table S4 (continued)}}\\
\toprule
\multicolumn{1}{@{}l}{Condition} & E-1 & E-7 & E-2 & E-4 & E-5 & E-12c & E-12a & E-12b & E-6 & E-8 & HT-TDS-I & PS-TDS-I & E-9\\
\midrule
\endhead
\bottomrule
\endlastfoot
\multicolumn{14}{@{}l}{\textit{Panel A. Coverage of nominal 95\% intervals ($\gamma_W = 0.15$)}}\\
Baseline & 0.004 & 0.943 & 0.942 & 0.972 & 0.877 & 0.882 & 0.943 & 0.945 & 0.964 & 0.963 & 0.964 & 0.971 & 0.969\\
$N = 250$ & 0.013 & 0.943 & 0.950 & 0.970 & 0.882 & 0.887 & 0.941 & 0.943 & 0.965 & 0.964 & 0.965 & 0.976 & 0.973\\
$N = 600$ & 0.000 & 0.931 & 0.940 & 0.963 & 0.805 & 0.814 & 0.937 & 0.937 & 0.960 & 0.959 & 0.960 & 0.967 & 0.963\\
$T = 5$ (budget) & 0.035 & 0.939 & 0.943 & 0.953 & 0.883 & 0.888 & 0.947 & 0.947 & 0.963 & 0.962 & 0.963 & 0.966 & 0.967\\
$T = 10$ (budget) & 0.001 & 0.933 & 0.946 & 0.974 & 0.879 & 0.884 & 0.947 & 0.947 & 0.965 & 0.963 & 0.965 & 0.973 & 0.973\\
$\tau = 0$ & 0.009 & 0.952 & 0.943 & 0.962 & 0.945 & 0.944 & 0.946 & 0.946 & 0.969 & 0.969 & 0.969 & 0.976 & 0.973\\
$\tau = 0.30$ & 0.001 & 0.862 & 0.938 & 0.976 & 0.510 & 0.532 & 0.945 & 0.947 & 0.970 & 0.969 & 0.970 & 0.979 & 0.980\\
$\kappa = 0.30$ & 0.254 & 0.587 & 0.942 & 0.965 & 0.887 & 0.892 & 0.941 & 0.943 & 0.974 & 0.972 & 0.974 & 0.974 & 0.971\\
$\kappa = 0.90$ & 0.949 & 0.001 & 0.942 & 0.966 & 0.892 & 0.898 & 0.941 & 0.940 & 0.984 & 0.982 & 0.984 & 0.984 & 0.978\\
$\sigma_e = 0.35$ & 0.102 & 0.937 & 0.941 & 0.959 & 0.902 & 0.903 & 0.945 & 0.945 & 0.964 & 0.963 & 0.964 & 0.969 & 0.967\\
$\sigma_e = 0.80$ & 0.000 & 0.941 & 0.941 & 0.982 & 0.859 & 0.862 & 0.940 & 0.938 & 0.967 & 0.964 & 0.967 & 0.976 & 0.974\\
Low within var. & 0.000 & 0.955 & 0.945 & 0.996 & 0.924 & 0.923 & 0.943 & 0.944 & 0.985 & 0.983 & 0.985 & 0.996 & 0.988\\
$m = 0.33$ (34.65) & 0.004 & 0.935 & 0.924 & 0.983 & 0.905 & 0.906 & 0.929 & 0.929 & 0.976 & 0.972 & 0.976 & 0.988 & 0.988\\
$m = 0.50$ (52.50) & 0.006 & 0.936 & 0.937 & 0.980 & 0.908 & 0.911 & 0.936 & 0.936 & 0.971 & 0.968 & 0.971 & 0.982 & 0.985\\
$m = 0.75$ (78.75) & 0.003 & 0.942 & 0.943 & 0.976 & 0.896 & 0.900 & 0.948 & 0.948 & 0.971 & 0.969 & 0.971 & 0.978 & 0.978\\
$m = 1.50$ (157.50) & 0.003 & 0.939 & 0.943 & 0.964 & 0.853 & 0.858 & 0.944 & 0.945 & 0.966 & 0.965 & 0.966 & 0.974 & 0.971\\
$m = 2.00$ (210.00) & 0.005 & 0.939 & 0.951 & 0.956 & 0.894 & 0.897 & 0.951 & 0.953 & 0.951 & 0.952 & 0.951 & 0.958 & 0.957\\
\addlinespace[3pt]
\multicolumn{14}{@{}l}{\textit{Panel B. Bias ($\gamma_W = 0.15$)}}\\
Baseline & $-$0.0951 & $-$0.0140 & +0.0006 & +0.0075 & +0.0353 & +0.0343 & +0.0010 & +0.0009 & +0.0096 & +0.0096 & +0.0093 & +0.0044 & +0.0025\\
$N = 250$ & $-$0.0946 & $-$0.0126 & +0.0014 & +0.0078 & +0.0356 & +0.0346 & +0.0017 & +0.0016 & +0.0131 & +0.0131 & +0.0130 & +0.0063 & +0.0043\\
$N = 600$ & $-$0.0953 & $-$0.0145 & +0.0001 & +0.0061 & +0.0343 & +0.0333 & +0.0005 & +0.0005 & +0.0046 & +0.0046 & +0.0046 & +0.0026 & +0.0009\\
$T = 5$ (budget) & $-$0.0948 & $-$0.0134 & +0.0011 & +0.0054 & +0.0342 & +0.0331 & +0.0009 & +0.0008 & +0.0049 & +0.0049 & +0.0049 & +0.0029 & +0.0029\\
$T = 10$ (budget) & $-$0.0950 & $-$0.0140 & +0.0016 & +0.0081 & +0.0358 & +0.0348 & +0.0020 & +0.0018 & +0.0138 & +0.0138 & +0.0132 & +0.0070 & +0.0042\\
$\tau = 0$ & $-$0.0878 & +0.0044 & +0.0002 & +0.0002 & +0.0046 & +0.0047 & +0.0015 & +0.0015 & +0.0099 & +0.0099 & +0.0101 & +0.0047 & +0.0028\\
$\tau = 0.30$ & $-$0.1084 & $-$0.0472 & +0.0041 & +0.0219 & +0.0970 & +0.0939 & +0.0024 & +0.0023 & +0.0108 & +0.0108 & +0.0108 & +0.0061 & +0.0041\\
$\kappa = 0.30$ & $-$0.0539 & +0.0938 & +0.0006 & +0.0022 & +0.0334 & +0.0322 & +0.0010 & +0.0009 & +0.0064 & +0.0064 & +0.0067 & +0.0034 & +0.0015\\
$\kappa = 0.90$ & $-$0.0006 & +0.2951 & +0.0006 & $-$0.0017 & +0.0334 & +0.0320 & +0.0012 & +0.0010 & +0.0036 & +0.0036 & +0.0034 & +0.0018 & $-$0.0001\\
$\sigma_e = 0.35$ & $-$0.0759 & $-$0.0131 & +0.0017 & $-$0.0021 & +0.0262 & +0.0258 & +0.0012 & +0.0012 & +0.0063 & +0.0063 & +0.0063 & +0.0034 & +0.0016\\
$\sigma_e = 0.80$ & $-$0.1117 & $-$0.0121 & +0.0022 & +0.0268 & +0.0418 & +0.0413 & +0.0035 & +0.0035 & +0.0338 & +0.0338 & +0.0229 & +0.0118 & +0.0096\\
Low within var. & $-$0.1297 & $-$0.0074 & +0.0015 & +0.0854 & +0.0423 & +0.0421 & +0.0020 & +0.0019 & $-$0.6110 & $-$0.6110 & +0.0152 & +0.0148 & +0.0404\\
$m = 0.33$ (34.65) & $-$0.0947 & $-$0.0120 & +0.0053 & +0.0202 & +0.0411 & +0.0401 & +0.0076 & +0.0075 & +0.1658 & +0.1658 & +0.0586 & +0.0313 & +0.0308\\
$m = 0.50$ (52.50) & $-$0.0951 & $-$0.0137 & +0.0040 & +0.0124 & +0.0379 & +0.0369 & +0.0047 & +0.0045 & +0.0379 & +0.0379 & +0.0346 & +0.0166 & +0.0153\\
$m = 0.75$ (78.75) & $-$0.0949 & $-$0.0131 & +0.0020 & +0.0070 & +0.0357 & +0.0346 & +0.0018 & +0.0016 & +0.0145 & +0.0145 & +0.0140 & +0.0057 & +0.0036\\
$m = 1.50$ (157.50) & $-$0.0951 & $-$0.0140 & +0.0008 & +0.0062 & +0.0348 & +0.0337 & +0.0010 & +0.0009 & +0.0052 & +0.0052 & +0.0052 & +0.0029 & +0.0012\\
$m = 2.00$ (210.00) & $-$0.0945 & $-$0.0128 & +0.0014 & +0.0088 & +0.0246 & +0.0242 & +0.0014 & +0.0013 & +0.0031 & +0.0031 & +0.0031 & +0.0021 & +0.0004\\
\addlinespace[3pt]
\multicolumn{14}{@{}l}{\textit{Panel C. RMSE ($\gamma_W = 0.15$)}}\\
Baseline & 0.0972 & 0.0523 & 0.0602 & 0.0580 & 0.0577 & 0.0570 & 0.0499 & 0.0497 & 0.0919 & 0.0919 & 0.0887 & 0.0771 & 0.0753\\
$N = 250$ & 0.0972 & 0.0576 & 0.0652 & 0.0654 & 0.0620 & 0.0613 & 0.0550 & 0.0548 & 0.1035 & 0.1035 & 0.1028 & 0.0886 & 0.0867\\
$N = 600$ & 0.0963 & 0.0388 & 0.0432 & 0.0415 & 0.0477 & 0.0470 & 0.0363 & 0.0361 & 0.0567 & 0.0567 & 0.0567 & 0.0527 & 0.0516\\
$T = 5$ (budget) & 0.0982 & 0.0643 & 0.0575 & 0.0538 & 0.0572 & 0.0565 & 0.0500 & 0.0498 & 0.0735 & 0.0735 & 0.0735 & 0.0702 & 0.0702\\
$T = 10$ (budget) & 0.0970 & 0.0498 & 0.0607 & 0.0606 & 0.0583 & 0.0576 & 0.0500 & 0.0498 & 0.1082 & 0.1082 & 0.0996 & 0.0823 & 0.0794\\
$\tau = 0$ & 0.0901 & 0.0510 & 0.0597 & 0.0580 & 0.0461 & 0.0460 & 0.0493 & 0.0491 & 0.0894 & 0.0894 & 0.0869 & 0.0760 & 0.0743\\
$\tau = 0.30$ & 0.1104 & 0.0699 & 0.0679 & 0.0625 & 0.1088 & 0.1060 & 0.0551 & 0.0545 & 0.0886 & 0.0886 & 0.0886 & 0.0790 & 0.0772\\
$\kappa = 0.30$ & 0.0576 & 0.1078 & 0.0602 & 0.0583 & 0.0568 & 0.0560 & 0.0508 & 0.0506 & 0.0866 & 0.0866 & 0.0851 & 0.0772 & 0.0755\\
$\kappa = 0.90$ & 0.0199 & 0.3027 & 0.0602 & 0.0666 & 0.0582 & 0.0575 & 0.0542 & 0.0541 & 0.0950 & 0.0950 & 0.0946 & 0.0870 & 0.0851\\
$\sigma_e = 0.35$ & 0.0794 & 0.0452 & 0.0609 & 0.0468 & 0.0491 & 0.0488 & 0.0455 & 0.0455 & 0.0703 & 0.0703 & 0.0703 & 0.0653 & 0.0639\\
$\sigma_e = 0.80$ & 0.1131 & 0.0660 & 0.0602 & 0.0815 & 0.0642 & 0.0640 & 0.0541 & 0.0537 & 0.3149 & 0.3149 & 0.1224 & 0.0969 & 0.0945\\
Low within var. & 0.1320 & 0.1719 & 0.1168 & 7.2769 & 0.1075 & 0.1075 & 0.1109 & 0.1104 & 25.8485 & 25.8485 & 0.3112 & 0.3042 & 0.4235\\
$m = 0.33$ (34.65) & 0.0969 & 0.0549 & 0.1087 & 0.1231 & 0.0897 & 0.0891 & 0.0865 & 0.0860 & 12.1129 & 12.1129 & 0.2754 & 0.2224 & 0.2463\\
$m = 0.50$ (52.50) & 0.0973 & 0.0542 & 0.0862 & 0.0910 & 0.0743 & 0.0737 & 0.0691 & 0.0686 & 0.6010 & 0.6010 & 0.1878 & 0.1425 & 0.1609\\
$m = 0.75$ (78.75) & 0.0971 & 0.0537 & 0.0690 & 0.0679 & 0.0628 & 0.0621 & 0.0564 & 0.0561 & 0.1158 & 0.1158 & 0.1115 & 0.0927 & 0.0904\\
$m = 1.50$ (157.50) & 0.0972 & 0.0528 & 0.0497 & 0.0453 & 0.0520 & 0.0513 & 0.0424 & 0.0421 & 0.0635 & 0.0635 & 0.0635 & 0.0586 & 0.0573\\
$m = 2.00$ (210.00) & 0.0968 & 0.0531 & 0.0392 & 0.0403 & 0.0420 & 0.0417 & 0.0355 & 0.0354 & 0.0461 & 0.0461 & 0.0461 & 0.0442 & 0.0433\\
\addlinespace[3pt]
\multicolumn{14}{@{}l}{\textit{Panel D. Type I error at nominal 0.05 ($\gamma_W = 0$ companions)}}\\
Baseline & 0.059 & 0.058 & 0.063 & 0.038 & 0.105 & 0.101 & 0.058 & 0.059 & 0.025 & 0.028 & 0.025 & 0.023 & 0.028\\
$N = 250$ & 0.067 & 0.066 & 0.061 & 0.037 & 0.102 & 0.100 & 0.059 & 0.058 & 0.015 & 0.016 & 0.015 & 0.014 & 0.018\\
$N = 600$ & 0.077 & 0.077 & 0.057 & 0.047 & 0.163 & 0.154 & 0.059 & 0.056 & 0.038 & 0.039 & 0.038 & 0.035 & 0.037\\
$T = 5$ (budget) & 0.060 & 0.060 & 0.054 & 0.051 & 0.105 & 0.102 & 0.051 & 0.051 & 0.038 & 0.039 & 0.038 & 0.039 & 0.036\\
$T = 10$ (budget) & 0.068 & 0.068 & 0.060 & 0.034 & 0.108 & 0.105 & 0.057 & 0.057 & 0.014 & 0.017 & 0.014 & 0.012 & 0.023\\
$\tau = 0$ & 0.058 & 0.057 & 0.064 & 0.038 & 0.056 & 0.057 & 0.058 & 0.057 & 0.023 & 0.025 & 0.023 & 0.022 & 0.028\\
$\tau = 0.30$ & 0.160 & 0.160 & 0.061 & 0.040 & 0.442 & 0.421 & 0.048 & 0.048 & 0.022 & 0.024 & 0.022 & 0.022 & 0.026\\
$\kappa = 0.30$ & 0.406 & 0.401 & 0.063 & 0.041 & 0.097 & 0.095 & 0.059 & 0.057 & 0.027 & 0.029 & 0.027 & 0.023 & 0.028\\
$\kappa = 0.90$ & 0.999 & 0.998 & 0.063 & 0.033 & 0.095 & 0.092 & 0.062 & 0.063 & 0.036 & 0.038 & 0.036 & 0.024 & 0.027\\
$\sigma_e = 0.35$ & 0.063 & 0.064 & 0.054 & 0.046 & 0.094 & 0.094 & 0.053 & 0.052 & 0.032 & 0.033 & 0.032 & 0.029 & 0.030\\
$\sigma_e = 0.80$ & 0.058 & 0.056 & 0.057 & 0.030 & 0.120 & 0.118 & 0.059 & 0.059 & 0.011 & 0.014 & 0.011 & 0.010 & 0.023\\
Low within var. & 0.047 & 0.041 & 0.056 & 0.000 & 0.071 & 0.068 & 0.050 & 0.052 & 0.001 & 0.002 & 0.001 & 0.000 & 0.004\\
$m = 0.33$ (34.65) & 0.065 & 0.061 & 0.072 & 0.007 & 0.077 & 0.076 & 0.066 & 0.065 & 0.003 & 0.006 & 0.003 & 0.002 & 0.008\\
$m = 0.50$ (52.50) & 0.066 & 0.064 & 0.057 & 0.022 & 0.087 & 0.083 & 0.060 & 0.061 & 0.009 & 0.013 & 0.009 & 0.006 & 0.016\\
$m = 0.75$ (78.75) & 0.066 & 0.064 & 0.063 & 0.035 & 0.106 & 0.101 & 0.057 & 0.056 & 0.014 & 0.016 & 0.014 & 0.012 & 0.022\\
$m = 1.50$ (157.50) & 0.068 & 0.068 & 0.061 & 0.048 & 0.128 & 0.125 & 0.060 & 0.061 & 0.041 & 0.041 & 0.041 & 0.040 & 0.040\\
$m = 2.00$ (210.00) & 0.069 & 0.069 & 0.053 & 0.053 & 0.099 & 0.096 & 0.052 & 0.051 & 0.043 & 0.042 & 0.043 & 0.042 & 0.037\\
\end{longtable}
\vspace{-0.6\baselineskip}\par\noindent\textit{Note.} Largest MCSE: coverage 0.0071, Type I error 0.0070, bias 0.1029 (procedures other than E-6 and E-8, whose bias and RMSE are tail-affected in some cells). Fixed-budget conditions hold the number of labeled unit-periods at its baseline value (168 and 84 expected labeled clusters for $T = 5$ and $T = 10$); \emph{low within var.} halves the within-unit SD of $Z_H$; $m$ scales the baseline selection probabilities (expected labeled clusters in parentheses). Procedure codes as in Table~1 of the main article. No procedure fails in more than 5\% of replications in any cell. \par
\endgroup\par\medskip

\subsection{Efficiency}
\label{sec:supp-efficiency}

\begin{figure}[tbp]
\centering
\includegraphics{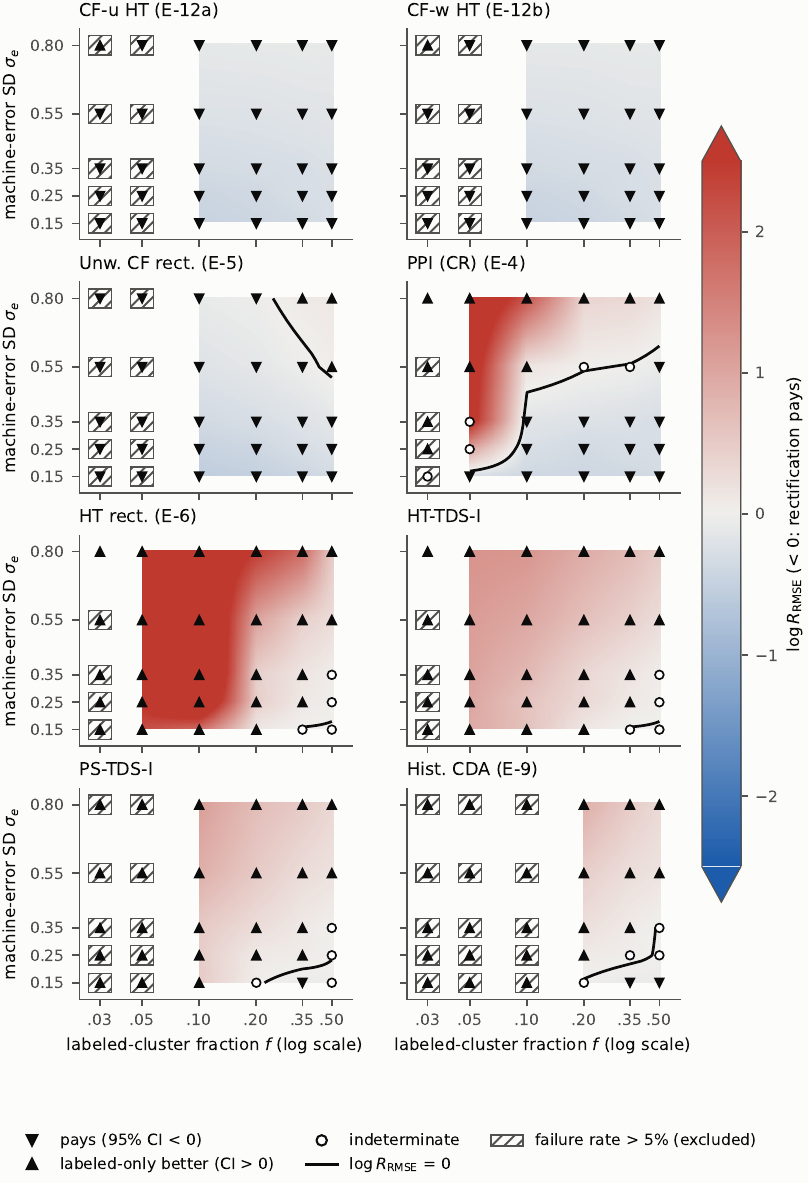}
\caption{Experiment 4, all eight rectified procedures: as Figure~2 of the main article, on the same color scale, for E-12a, E-12b, E-5, E-4, E-6, HT-TDS-I, PS-TDS-I and E-9 ($\gamma_W = 0.15$, 2,000 replications per cell). Shading: bilinear interpolation of $\log R_{\mathrm{RMSE}}$ in $(\log f, \sigma_e)$ over rectangles with four unflagged corners; black line: $\log R_{\mathrm{RMSE}} = 0$; markers: classification by the bootstrap 95\% interval; hatched: failure rate above 5\% for the procedure or for E-2 (excluded). Cell-level values are in Table~\ref{tab:S5}. E-10 is absent because its validation gate failed.}
\label{fig:S2}
\end{figure}

\begin{figure}[tbp]
\centering
\includegraphics{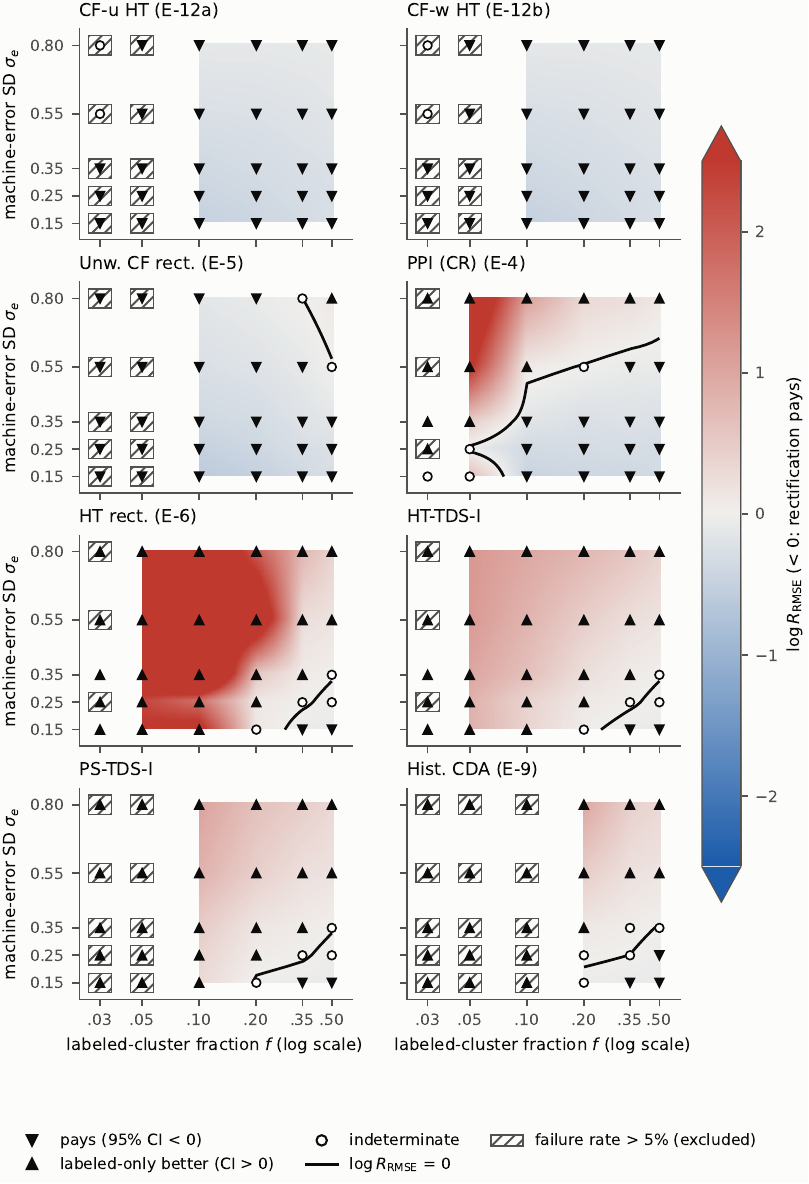}
\caption{Experiment 4, $\gamma_W = 0$ companion cells: as Figure~\ref{fig:S2}, on the same color scale.}
\label{fig:S3}
\end{figure}

\begin{figure}[tbp]
\centering
\includegraphics{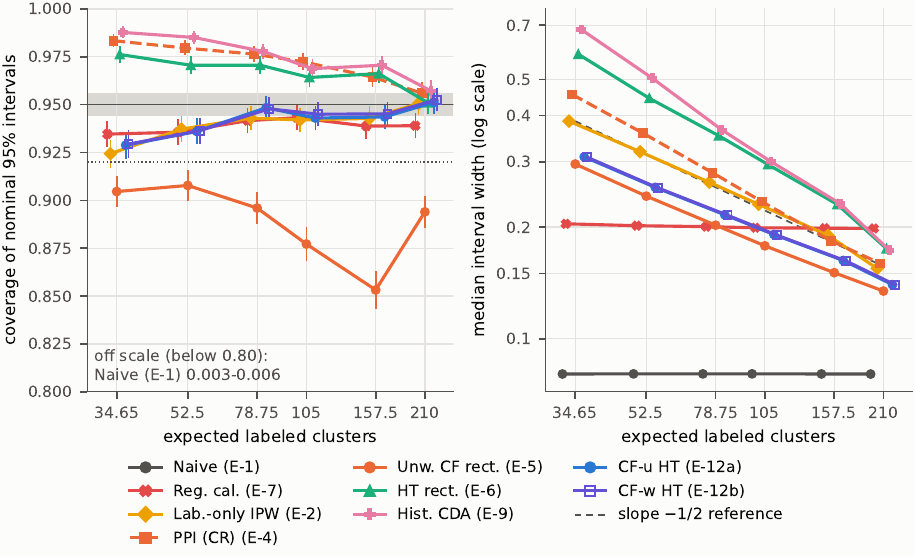}
\caption{Validation intensity at the stress baseline ($\gamma_W = 0.15$): 34.65, 52.5, 78.75, 105 (baseline), 157.5 and 210 expected labeled clusters (selection probabilities scaled by $m = 0.33$--$2.00$), 5,000 replications per cell. Left: coverage; right: median interval width on a log scale with a slope $-1/2$ reference. Per-cell values; bars $\pm 1.96$ MCSE. The naive estimator, whose coverage lies below the plotted range, is listed in the panel. Remaining procedures in Figure~\ref{fig:S5}.}
\label{fig:S4}
\end{figure}

\begin{figure}[tbp]
\centering
\includegraphics{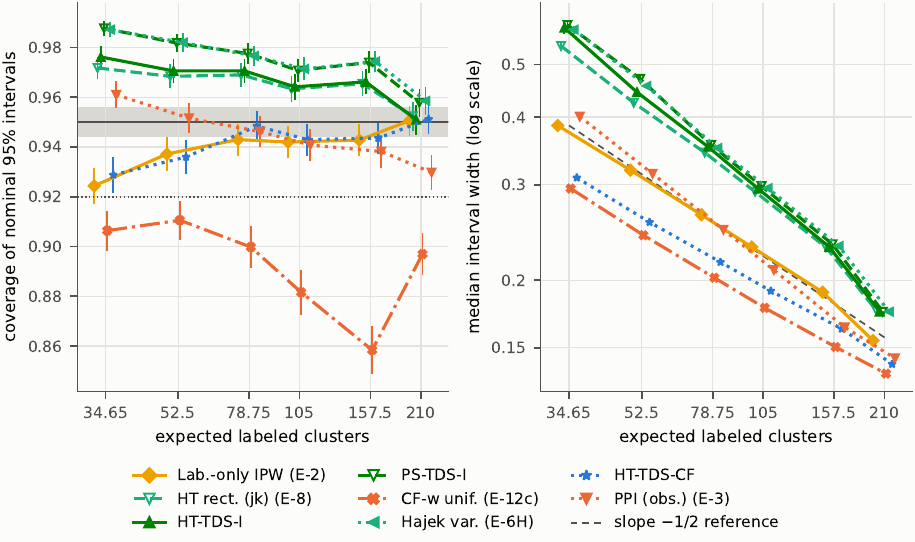}
\caption{Validation intensity: as Figure~\ref{fig:S4} for E-8 (whose point estimate is E-6's), HT-TDS-I, PS-TDS-I, E-12c (negative control), E-6H (H\'ajek point-estimator variant), HT-TDS-CF and E-3, with E-2 as reference.}
\label{fig:S5}
\end{figure}

Table~\ref{tab:S5} gives Experiment~4 cell by cell, and Figures~\ref{fig:S2} and~\ref{fig:S3} extend Figure~2 of the main article to all eight rectified procedures and to the null companions (open question H4.5 in the note to Table~\ref{tab:S5}). Along the annotation-budget path of the validation-intensity conditions (Table~\ref{tab:S6}; Figures~\ref{fig:S4} and~\ref{fig:S5}), E-12a and E-12b are narrower than E-2 at every intensity, with median widths of 0.309 and 0.308 against 0.386 at 34.65 expected labeled clusters and 0.140 against 0.155 at 210, whereas E-6, E-9 and the TDS variants are wider throughout.

\supptab{tab:S5}{Experiment 4, cell level (relative RMSE, coverage, Type I error and bias): expected labeled-cluster fraction $f$ (9 to 150 expected labeled clusters among $N = 300$) $\times$ machine-error SD $\sigma_e$, at ICC 0.30, $\rho_e = 0.60$, $\kappa = 0$, $\tau = 0.10$, $T = 8$; 2,000 replications per grid cell and 5,000 in the uniform-validation cell ($f = 0.35$, $\sigma_e = 0.55$). Per-cell values.}
\begingroup\small\setlength{\tabcolsep}{1.8pt}\renewcommand{\arraystretch}{1.0}\setlength{\LTleft}{0pt}\setlength{\LTright}{0pt}
\begin{longtable}{@{\extracolsep{\fill}}llrrrrrrrrrr@{}}
\toprule
\multicolumn{1}{@{}l}{$f$} & $\sigma_e$ & Excl. & E-2 & E-12a & E-12b & E-5 & E-4 & E-6 & HT-TDS-I & PS-TDS-I & E-9\\
\midrule
\endfirsthead
\multicolumn{12}{@{}l}{\textit{Table S5 (continued)}}\\
\toprule
\multicolumn{1}{@{}l}{$f$} & $\sigma_e$ & Excl. & E-2 & E-12a & E-12b & E-5 & E-4 & E-6 & HT-TDS-I & PS-TDS-I & E-9\\
\midrule
\endhead
\bottomrule
\endlastfoot
\multicolumn{12}{@{}l}{\textit{Panel A. $R_{\mathrm{RMSE}}$ against E-2 ($\gamma_W = 0.15$); $^\dagger$ flagged}}\\
0.03 & 0.15 & 0.5855 & 1 & 0.817$^\dagger$ & 0.778$^\dagger$ & 0.538$^\dagger$ & 1.054$^\dagger$ & 14.740$^\dagger$ & 3.346$^\dagger$ & 2.626$^\dagger$ & 1.370$^\dagger$\\
0.03 & 0.25 & 0.5890 & 1 & 0.811$^\dagger$ & 0.807$^\dagger$ & 0.606$^\dagger$ & 4.678$^\dagger$ & 13.180$^\dagger$ & 3.510$^\dagger$ & 3.009$^\dagger$ & 1.888$^\dagger$\\
0.03 & 0.35 & 0.6030 & 1 & 0.840$^\dagger$ & 0.839$^\dagger$ & 0.705$^\dagger$ & 8.035$^\dagger$ & 98.874$^\dagger$ & 3.624$^\dagger$ & 3.096$^\dagger$ & 2.803$^\dagger$\\
0.03 & 0.55 & 0.5835 & 1 & 0.945$^\dagger$ & 0.952$^\dagger$ & 0.826$^\dagger$ & 28.587$^\dagger$ & 107.142$^\dagger$ & 3.908$^\dagger$ & 3.482$^\dagger$ & 4.342$^\dagger$\\
0.03 & 0.80 & 0.5845 & 1 & 1.058$^\dagger$ & 1.071$^\dagger$ & 0.933$^\dagger$ & 46.612 & 127.939 & 3.973 & 3.964$^\dagger$ & 9.022$^\dagger$\\
\addlinespace[1pt]
0.05 & 0.15 & 0.0645 & 1 & 0.617$^\dagger$ & 0.608$^\dagger$ & 0.530$^\dagger$ & 0.774 & 9.247 & 2.576 & 2.360$^\dagger$ & 1.583$^\dagger$\\
0.05 & 0.25 & 0.0645 & 1 & 0.633$^\dagger$ & 0.635$^\dagger$ & 0.591$^\dagger$ & 2.868 & 13.114 & 2.710 & 2.140$^\dagger$ & 1.574$^\dagger$\\
0.05 & 0.35 & 0.0585 & 1 & 0.721$^\dagger$ & 0.725$^\dagger$ & 0.684$^\dagger$ & 18.169 & 86.369 & 2.844 & 2.809$^\dagger$ & 2.569$^\dagger$\\
0.05 & 0.55 & 0.0605 & 1 & 0.821$^\dagger$ & 0.818$^\dagger$ & 0.826$^\dagger$ & 23.046 & 38.390 & 3.126 & 3.296$^\dagger$ & 4.423$^\dagger$\\
0.05 & 0.80 & 0.0630 & 1 & 0.935$^\dagger$ & 0.926$^\dagger$ & 0.925$^\dagger$ & 31.432 & 50.277 & 3.552 & 3.751$^\dagger$ & 8.791$^\dagger$\\
\addlinespace[1pt]
0.10 & 0.15 & 0.0000 & 1 & 0.625 & 0.620 & 0.567 & 0.677 & 6.435 & 1.889 & 1.658 & 1.847$^\dagger$\\
0.10 & 0.25 & 0.0000 & 1 & 0.649 & 0.649 & 0.619 & 0.768 & 46.263 & 1.813 & 1.592 & 1.198$^\dagger$\\
0.10 & 0.35 & 0.0000 & 1 & 0.707 & 0.706 & 0.698 & 0.837 & 86.769 & 2.133 & 1.681 & 1.449$^\dagger$\\
0.10 & 0.55 & 0.0000 & 1 & 0.798 & 0.792 & 0.819 & 1.167 & 54.563 & 2.672 & 2.422 & 2.402$^\dagger$\\
0.10 & 0.80 & 0.0000 & 1 & 0.890 & 0.884 & 0.911 & 8.461 & 29.947 & 3.375 & 3.027 & 5.686$^\dagger$\\
\addlinespace[1pt]
0.20 & 0.15 & 0.0000 & 1 & 0.654 & 0.651 & 0.598 & 0.663 & 1.124 & 1.124 & 1.013 & 0.988\\
0.20 & 0.25 & 0.0000 & 1 & 0.682 & 0.683 & 0.665 & 0.701 & 1.558 & 1.355 & 1.083 & 1.078\\
0.20 & 0.35 & 0.0000 & 1 & 0.733 & 0.734 & 0.750 & 0.808 & 1.524 & 1.388 & 1.286 & 1.246\\
0.20 & 0.55 & 0.0000 & 1 & 0.806 & 0.801 & 0.870 & 1.017 & 2.874 & 1.911 & 1.665 & 1.569\\
0.20 & 0.80 & 0.0000 & 1 & 0.897 & 0.890 & 0.956 & 1.426 & 11.792 & 2.501 & 1.991 & 2.394\\
\addlinespace[1pt]
0.35 & 0.15 & 0.0000 & 1 & 0.695 & 0.693 & 0.655 & 0.682 & 0.991 & 0.991 & 0.942 & 0.922\\
0.35 & 0.25 & 0.0000 & 1 & 0.751 & 0.751 & 0.753 & 0.752 & 1.095 & 1.095 & 1.061 & 1.039\\
0.35 & 0.35 & 0.0000 & 1 & 0.749 & 0.747 & 0.810 & 0.776 & 1.155 & 1.155 & 1.092 & 1.069\\
0.35 & 0.55 & 0.0000 & 1 & 0.831 & 0.827 & 0.955 & 0.986 & 1.523 & 1.523 & 1.293 & 1.265\\
0.35 & 0.80 & 0.0000 & 1 & 0.907 & 0.903 & 1.081 & 1.373 & 6.054 & 2.041 & 1.663 & 1.621\\
\addlinespace[1pt]
0.50 & 0.15 & 0.0000 & 1 & 0.763 & 0.760 & 0.720 & 0.714 & 0.987 & 0.987 & 0.967 & 0.947\\
0.50 & 0.25 & 0.0000 & 1 & 0.762 & 0.762 & 0.799 & 0.749 & 1.032 & 1.032 & 1.007 & 0.988\\
0.50 & 0.35 & 0.0000 & 1 & 0.781 & 0.781 & 0.865 & 0.747 & 1.043 & 1.043 & 1.011 & 0.990\\
0.50 & 0.55 & 0.0000 & 1 & 0.842 & 0.838 & 1.035 & 0.925 & 1.286 & 1.286 & 1.202 & 1.176\\
0.50 & 0.80 & 0.0000 & 1 & 0.898 & 0.891 & 1.105 & 1.194 & 1.636 & 1.636 & 1.377 & 1.348\\
\addlinespace[1pt]
\multicolumn{2}{@{}l}{Uniform validation} & 0.0000 & 1 & 0.866 & 0.866 & 0.869 & 1.266 & 1.375 & 1.375 & 1.272 & 1.246\\
\addlinespace[3pt]
\multicolumn{12}{@{}l}{\textit{Panel B. Coverage of nominal 95\% intervals ($\gamma_W = 0.15$); $^\dagger$ failure rate above 5\%}}\\
0.03 & 0.15 & 0.5855 & 0.9077$^\dagger$ & 0.9638$^\dagger$ & 0.9614$^\dagger$ & 0.9397$^\dagger$ & 0.9731$^\dagger$ & 0.9742$^\dagger$ & 0.9742$^\dagger$ & 0.9903$^\dagger$ & 0.9920$^\dagger$\\
0.03 & 0.25 & 0.5890 & 0.9105$^\dagger$ & 0.9526$^\dagger$ & 0.9453$^\dagger$ & 0.9197$^\dagger$ & 0.9846$^\dagger$ & 0.9760$^\dagger$ & 0.9760$^\dagger$ & 0.9918$^\dagger$ & 0.9962$^\dagger$\\
0.03 & 0.35 & 0.6030 & 0.9059$^\dagger$ & 0.9433$^\dagger$ & 0.9484$^\dagger$ & 0.9207$^\dagger$ & 0.9836$^\dagger$ & 0.9736$^\dagger$ & 0.9752$^\dagger$ & 0.9881$^\dagger$ & 0.9902$^\dagger$\\
0.03 & 0.55 & 0.5835 & 0.8928$^\dagger$ & 0.8980$^\dagger$ & 0.9076$^\dagger$ & 0.8956$^\dagger$ & 0.9952$^\dagger$ & 0.9662$^\dagger$ & 0.9683$^\dagger$ & 0.9940$^\dagger$ & 0.9923$^\dagger$\\
0.03 & 0.80 & 0.5845 & 0.9032 & 0.8953$^\dagger$ & 0.8965$^\dagger$ & 0.8941$^\dagger$ & 0.9979 & 0.9649 & 0.9738 & 0.9969$^\dagger$ & 1.0000$^\dagger$\\
\addlinespace[1pt]
0.05 & 0.15 & 0.0645 & 0.9105 & 0.9551$^\dagger$ & 0.9444$^\dagger$ & 0.9311$^\dagger$ & 0.9695 & 0.9755 & 0.9760 & 0.9875$^\dagger$ & 0.9883$^\dagger$\\
0.05 & 0.25 & 0.0645 & 0.9080 & 0.9433$^\dagger$ & 0.9433$^\dagger$ & 0.9311$^\dagger$ & 0.9790 & 0.9775 & 0.9775 & 0.9891$^\dagger$ & 0.9907$^\dagger$\\
0.05 & 0.35 & 0.0585 & 0.9024 & 0.9347$^\dagger$ & 0.9331$^\dagger$ & 0.9235$^\dagger$ & 0.9855 & 0.9740 & 0.9740 & 0.9926$^\dagger$ & 0.9927$^\dagger$\\
0.05 & 0.55 & 0.0605 & 0.9180 & 0.9202$^\dagger$ & 0.9218$^\dagger$ & 0.9212$^\dagger$ & 0.9900 & 0.9720 & 0.9725 & 0.9902$^\dagger$ & 0.9923$^\dagger$\\
0.05 & 0.80 & 0.0630 & 0.9123 & 0.9055$^\dagger$ & 0.9055$^\dagger$ & 0.9141$^\dagger$ & 0.9980 & 0.9709 & 0.9724 & 0.9971$^\dagger$ & 0.9957$^\dagger$\\
\addlinespace[1pt]
0.10 & 0.15 & 0.0000 & 0.9385 & 0.9500 & 0.9435 & 0.9300 & 0.9650 & 0.9780 & 0.9780 & 0.9807 & 0.9812$^\dagger$\\
0.10 & 0.25 & 0.0000 & 0.9215 & 0.9360 & 0.9330 & 0.9230 & 0.9660 & 0.9705 & 0.9705 & 0.9782 & 0.9769$^\dagger$\\
0.10 & 0.35 & 0.0000 & 0.9320 & 0.9365 & 0.9385 & 0.9190 & 0.9670 & 0.9680 & 0.9680 & 0.9832 & 0.9850$^\dagger$\\
0.10 & 0.55 & 0.0000 & 0.9245 & 0.9255 & 0.9290 & 0.9020 & 0.9815 & 0.9720 & 0.9720 & 0.9833 & 0.9839$^\dagger$\\
0.10 & 0.80 & 0.0000 & 0.9330 & 0.9365 & 0.9350 & 0.9125 & 0.9950 & 0.9690 & 0.9695 & 0.9909 & 0.9888$^\dagger$\\
\addlinespace[1pt]
0.20 & 0.15 & 0.0000 & 0.9375 & 0.9465 & 0.9460 & 0.9420 & 0.9490 & 0.9630 & 0.9630 & 0.9630 & 0.9639\\
0.20 & 0.25 & 0.0000 & 0.9385 & 0.9455 & 0.9455 & 0.9395 & 0.9615 & 0.9660 & 0.9660 & 0.9740 & 0.9775\\
0.20 & 0.35 & 0.0000 & 0.9325 & 0.9405 & 0.9405 & 0.9155 & 0.9575 & 0.9655 & 0.9655 & 0.9705 & 0.9740\\
0.20 & 0.55 & 0.0000 & 0.9335 & 0.9340 & 0.9375 & 0.8935 & 0.9700 & 0.9705 & 0.9705 & 0.9795 & 0.9800\\
0.20 & 0.80 & 0.0000 & 0.9345 & 0.9265 & 0.9280 & 0.8850 & 0.9920 & 0.9630 & 0.9630 & 0.9860 & 0.9860\\
\addlinespace[1pt]
0.35 & 0.15 & 0.0000 & 0.9450 & 0.9565 & 0.9550 & 0.9370 & 0.9515 & 0.9650 & 0.9650 & 0.9685 & 0.9680\\
0.35 & 0.25 & 0.0000 & 0.9525 & 0.9410 & 0.9395 & 0.9110 & 0.9465 & 0.9560 & 0.9560 & 0.9585 & 0.9625\\
0.35 & 0.35 & 0.0000 & 0.9485 & 0.9440 & 0.9435 & 0.8965 & 0.9550 & 0.9590 & 0.9590 & 0.9665 & 0.9650\\
0.35 & 0.55 & 0.0000 & 0.9385 & 0.9345 & 0.9365 & 0.8695 & 0.9675 & 0.9550 & 0.9550 & 0.9665 & 0.9620\\
0.35 & 0.80 & 0.0000 & 0.9420 & 0.9385 & 0.9380 & 0.8600 & 0.9820 & 0.9620 & 0.9620 & 0.9770 & 0.9705\\
\addlinespace[1pt]
0.50 & 0.15 & 0.0000 & 0.9435 & 0.9480 & 0.9455 & 0.9240 & 0.9425 & 0.9535 & 0.9535 & 0.9560 & 0.9575\\
0.50 & 0.25 & 0.0000 & 0.9515 & 0.9565 & 0.9555 & 0.9115 & 0.9400 & 0.9510 & 0.9510 & 0.9550 & 0.9545\\
0.50 & 0.35 & 0.0000 & 0.9375 & 0.9435 & 0.9420 & 0.8955 & 0.9620 & 0.9675 & 0.9675 & 0.9700 & 0.9695\\
0.50 & 0.55 & 0.0000 & 0.9370 & 0.9445 & 0.9435 & 0.8560 & 0.9665 & 0.9650 & 0.9650 & 0.9730 & 0.9705\\
0.50 & 0.80 & 0.0000 & 0.9385 & 0.9440 & 0.9465 & 0.8365 & 0.9755 & 0.9620 & 0.9620 & 0.9695 & 0.9675\\
\addlinespace[1pt]
\multicolumn{2}{@{}l}{Uniform validation} & 0.0000 & 0.9526 & 0.9548 & 0.9548 & 0.9548 & 0.9696 & 0.9626 & 0.9626 & 0.9690 & 0.9622\\
\addlinespace[3pt]
\multicolumn{12}{@{}l}{\textit{Panel C. Type I error at nominal 0.05 ($\gamma_W = 0$); $^\dagger$ failure rate above 5\%}}\\
0.03 & 0.15 & 0.5680 & 0.0921 & 0.0324$^\dagger$ & 0.0359$^\dagger$ & 0.0683$^\dagger$ & 0.0042 & 0.0021 & 0.0021 & 0.0008$^\dagger$ & 0.0057$^\dagger$\\
0.03 & 0.25 & 0.6005 & 0.1026$^\dagger$ & 0.0526$^\dagger$ & 0.0601$^\dagger$ & 0.0763$^\dagger$ & 0.0037$^\dagger$ & 0.0053$^\dagger$ & 0.0053$^\dagger$ & 0.0008$^\dagger$ & 0.0018$^\dagger$\\
0.03 & 0.35 & 0.5890 & 0.0988 & 0.0669$^\dagger$ & 0.0633$^\dagger$ & 0.0779$^\dagger$ & 0.0010 & 0.0031 & 0.0031 & 0.0022$^\dagger$ & 0.0098$^\dagger$\\
0.03 & 0.55 & 0.5960 & 0.0954$^\dagger$ & 0.0842$^\dagger$ & 0.0866$^\dagger$ & 0.0953$^\dagger$ & 0.0000$^\dagger$ & 0.0005$^\dagger$ & 0.0005$^\dagger$ & 0.0000$^\dagger$ & 0.0055$^\dagger$\\
0.03 & 0.80 & 0.5890 & 0.1018$^\dagger$ & 0.0949$^\dagger$ & 0.0949$^\dagger$ & 0.0985$^\dagger$ & 0.0000$^\dagger$ & 0.0011$^\dagger$ & 0.0011$^\dagger$ & 0.0000$^\dagger$ & 0.0019$^\dagger$\\
\addlinespace[1pt]
0.05 & 0.15 & 0.0605 & 0.0875 & 0.0479$^\dagger$ & 0.0522$^\dagger$ & 0.0681$^\dagger$ & 0.0135 & 0.0055 & 0.0055 & 0.0011$^\dagger$ & 0.0192$^\dagger$\\
0.05 & 0.25 & 0.0610 & 0.0925 & 0.0666$^\dagger$ & 0.0660$^\dagger$ & 0.0873$^\dagger$ & 0.0125 & 0.0040 & 0.0040 & 0.0022$^\dagger$ & 0.0101$^\dagger$\\
0.05 & 0.35 & 0.0670 & 0.0905 & 0.0740$^\dagger$ & 0.0718$^\dagger$ & 0.0847$^\dagger$ & 0.0015 & 0.0020 & 0.0020 & 0.0011$^\dagger$ & 0.0110$^\dagger$\\
0.05 & 0.55 & 0.0620 & 0.0731 & 0.0805$^\dagger$ & 0.0773$^\dagger$ & 0.0842$^\dagger$ & 0.0015 & 0.0010 & 0.0010 & 0.0006$^\dagger$ & 0.0026$^\dagger$\\
0.05 & 0.80 & 0.0710 & 0.0840 & 0.0947$^\dagger$ & 0.0888$^\dagger$ & 0.1001$^\dagger$ & 0.0000 & 0.0000 & 0.0000 & 0.0000$^\dagger$ & 0.0034$^\dagger$\\
\addlinespace[1pt]
0.10 & 0.15 & 0.0000 & 0.0720 & 0.0515 & 0.0530 & 0.0635 & 0.0265 & 0.0085 & 0.0085 & 0.0076 & 0.0172$^\dagger$\\
0.10 & 0.25 & 0.0000 & 0.0700 & 0.0615 & 0.0615 & 0.0725 & 0.0230 & 0.0070 & 0.0070 & 0.0081 & 0.0118$^\dagger$\\
0.10 & 0.35 & 0.0000 & 0.0715 & 0.0510 & 0.0510 & 0.0740 & 0.0185 & 0.0040 & 0.0040 & 0.0040 & 0.0140$^\dagger$\\
0.10 & 0.55 & 0.0000 & 0.0900 & 0.0740 & 0.0710 & 0.0865 & 0.0045 & 0.0030 & 0.0030 & 0.0010 & 0.0091$^\dagger$\\
0.10 & 0.80 & 0.0000 & 0.0750 & 0.0720 & 0.0735 & 0.0890 & 0.0005 & 0.0010 & 0.0010 & 0.0005 & 0.0049$^\dagger$\\
\addlinespace[1pt]
0.20 & 0.15 & 0.0000 & 0.0570 & 0.0515 & 0.0555 & 0.0690 & 0.0405 & 0.0195 & 0.0195 & 0.0195 & 0.0230\\
0.20 & 0.25 & 0.0000 & 0.0625 & 0.0570 & 0.0595 & 0.0780 & 0.0475 & 0.0220 & 0.0220 & 0.0200 & 0.0205\\
0.20 & 0.35 & 0.0000 & 0.0625 & 0.0580 & 0.0580 & 0.0775 & 0.0350 & 0.0160 & 0.0160 & 0.0145 & 0.0265\\
0.20 & 0.55 & 0.0000 & 0.0675 & 0.0545 & 0.0570 & 0.0830 & 0.0230 & 0.0075 & 0.0075 & 0.0060 & 0.0135\\
0.20 & 0.80 & 0.0000 & 0.0695 & 0.0585 & 0.0590 & 0.0910 & 0.0045 & 0.0035 & 0.0035 & 0.0010 & 0.0100\\
\addlinespace[1pt]
0.35 & 0.15 & 0.0000 & 0.0590 & 0.0565 & 0.0575 & 0.0830 & 0.0505 & 0.0405 & 0.0405 & 0.0365 & 0.0340\\
0.35 & 0.25 & 0.0000 & 0.0600 & 0.0500 & 0.0515 & 0.0855 & 0.0570 & 0.0375 & 0.0375 & 0.0360 & 0.0340\\
0.35 & 0.35 & 0.0000 & 0.0545 & 0.0540 & 0.0535 & 0.0960 & 0.0535 & 0.0350 & 0.0350 & 0.0320 & 0.0345\\
0.35 & 0.55 & 0.0000 & 0.0580 & 0.0480 & 0.0495 & 0.0890 & 0.0295 & 0.0280 & 0.0280 & 0.0270 & 0.0305\\
0.35 & 0.80 & 0.0000 & 0.0575 & 0.0550 & 0.0560 & 0.1205 & 0.0315 & 0.0110 & 0.0110 & 0.0110 & 0.0235\\
\addlinespace[1pt]
0.50 & 0.15 & 0.0000 & 0.0635 & 0.0490 & 0.0485 & 0.0825 & 0.0555 & 0.0410 & 0.0410 & 0.0415 & 0.0355\\
0.50 & 0.25 & 0.0000 & 0.0575 & 0.0500 & 0.0500 & 0.0935 & 0.0520 & 0.0475 & 0.0475 & 0.0465 & 0.0425\\
0.50 & 0.35 & 0.0000 & 0.0550 & 0.0520 & 0.0505 & 0.1080 & 0.0530 & 0.0390 & 0.0390 & 0.0355 & 0.0320\\
0.50 & 0.55 & 0.0000 & 0.0570 & 0.0595 & 0.0565 & 0.1205 & 0.0460 & 0.0350 & 0.0350 & 0.0325 & 0.0345\\
0.50 & 0.80 & 0.0000 & 0.0535 & 0.0485 & 0.0465 & 0.1425 & 0.0320 & 0.0185 & 0.0185 & 0.0170 & 0.0255\\
\addlinespace[1pt]
\multicolumn{2}{@{}l}{Uniform validation} & 0.0000 & 0.0554 & 0.0560 & 0.0560 & 0.0566 & 0.0358 & 0.0352 & 0.0352 & 0.0318 & 0.0320\\
\addlinespace[3pt]
\multicolumn{12}{@{}l}{\textit{Panel D. Bias ($\gamma_W = 0.15$), conditional on success; $^\dagger$ failure rate above 5\%}}\\
0.03 & 0.15 & 0.5855 & +0.0044$^\dagger$ & +0.0140$^\dagger$ & +0.0114$^\dagger$ & +0.0147$^\dagger$ & +0.0084$^\dagger$ & +0.0505$^\dagger$ & +0.1230$^\dagger$ & +0.0798$^\dagger$ & +0.0263$^\dagger$\\
0.03 & 0.25 & 0.5890 & +0.0123$^\dagger$ & +0.0222$^\dagger$ & +0.0215$^\dagger$ & +0.0310$^\dagger$ & +0.0430$^\dagger$ & +0.0784$^\dagger$ & +0.1583$^\dagger$ & +0.1103$^\dagger$ & +0.0818$^\dagger$\\
0.03 & 0.35 & 0.6030 & +0.0136$^\dagger$ & +0.0181$^\dagger$ & +0.0189$^\dagger$ & +0.0364$^\dagger$ & +0.0068$^\dagger$ & +0.0349$^\dagger$ & +0.1655$^\dagger$ & +0.1085$^\dagger$ & +0.0689$^\dagger$\\
0.03 & 0.55 & 0.5835 & +0.0152$^\dagger$ & +0.0276$^\dagger$ & +0.0287$^\dagger$ & +0.0557$^\dagger$ & +0.2288$^\dagger$ & +0.4594$^\dagger$ & +0.1782$^\dagger$ & +0.1481$^\dagger$ & +0.1808$^\dagger$\\
0.03 & 0.80 & 0.5845 & +0.0236 & +0.0389$^\dagger$ & +0.0385$^\dagger$ & +0.0640$^\dagger$ & +0.2600 & +0.7266 & +0.1207 & +0.1532$^\dagger$ & +0.3062$^\dagger$\\
\addlinespace[1pt]
0.05 & 0.15 & 0.0645 & +0.0049 & +0.0098$^\dagger$ & +0.0089$^\dagger$ & +0.0174$^\dagger$ & +0.0084 & +0.0239 & +0.0877 & +0.0724$^\dagger$ & +0.0380$^\dagger$\\
0.05 & 0.25 & 0.0645 & +0.0047 & +0.0061$^\dagger$ & +0.0059$^\dagger$ & +0.0227$^\dagger$ & +0.0039 & +0.0346 & +0.0825 & +0.0485$^\dagger$ & +0.0331$^\dagger$\\
0.05 & 0.35 & 0.0585 & +0.0068 & +0.0063$^\dagger$ & +0.0065$^\dagger$ & +0.0304$^\dagger$ & +0.0800 & +0.3029 & +0.0886 & +0.0684$^\dagger$ & +0.0585$^\dagger$\\
0.05 & 0.55 & 0.0605 & +0.0106 & +0.0122$^\dagger$ & +0.0122$^\dagger$ & +0.0458$^\dagger$ & +0.1263 & $-$0.1438 & +0.0890 & +0.0787$^\dagger$ & +0.0669$^\dagger$\\
0.05 & 0.80 & 0.0630 & +0.0088 & +0.0174$^\dagger$ & +0.0175$^\dagger$ & +0.0558$^\dagger$ & +0.0364 & +0.0729 & +0.1137 & +0.1164$^\dagger$ & +0.2390$^\dagger$\\
\addlinespace[1pt]
0.10 & 0.15 & 0.0000 & +0.0038 & +0.0051 & +0.0051 & +0.0169 & $-$0.0021 & +0.0132 & +0.0370 & +0.0262 & +0.0224$^\dagger$\\
0.10 & 0.25 & 0.0000 & +0.0030 & +0.0044 & +0.0046 & +0.0231 & $-$0.0002 & +0.1627 & +0.0349 & +0.0217 & +0.0153$^\dagger$\\
0.10 & 0.35 & 0.0000 & +0.0038 & +0.0003 & +0.0002 & +0.0255 & 0.0000 & +0.2639 & +0.0335 & +0.0197 & +0.0136$^\dagger$\\
0.10 & 0.55 & 0.0000 & +0.0006 & +0.0034 & +0.0033 & +0.0383 & +0.0206 & +0.0550 & +0.0564 & +0.0398 & +0.0352$^\dagger$\\
0.10 & 0.80 & 0.0000 & +0.0046 & +0.0084 & +0.0079 & +0.0469 & +0.0243 & $-$0.0945 & +0.0744 & +0.0495 & +0.0706$^\dagger$\\
\addlinespace[1pt]
0.20 & 0.15 & 0.0000 & +0.0031 & +0.0033 & +0.0032 & +0.0146 & $-$0.0060 & +0.0128 & +0.0128 & +0.0074 & +0.0054\\
0.20 & 0.25 & 0.0000 & +0.0026 & +0.0030 & +0.0030 & +0.0220 & $-$0.0041 & +0.0146 & +0.0137 & +0.0075 & +0.0057\\
0.20 & 0.35 & 0.0000 & +0.0049 & +0.0038 & +0.0038 & +0.0285 & +0.0012 & +0.0161 & +0.0150 & +0.0114 & +0.0092\\
0.20 & 0.55 & 0.0000 & +0.0014 & +0.0032 & +0.0032 & +0.0376 & +0.0126 & +0.0296 & +0.0289 & +0.0187 & +0.0153\\
0.20 & 0.80 & 0.0000 & +0.0002 & +0.0019 & +0.0019 & +0.0416 & +0.0295 & +0.0079 & +0.0380 & +0.0202 & +0.0184\\
\addlinespace[1pt]
0.35 & 0.15 & 0.0000 & +0.0009 & +0.0015 & +0.0015 & +0.0136 & $-$0.0081 & +0.0045 & +0.0045 & +0.0029 & +0.0012\\
0.35 & 0.25 & 0.0000 & +0.0001 & +0.0005 & +0.0005 & +0.0194 & $-$0.0058 & +0.0041 & +0.0041 & +0.0028 & +0.0010\\
0.35 & 0.35 & 0.0000 & +0.0005 & +0.0005 & +0.0004 & +0.0259 & $-$0.0019 & +0.0065 & +0.0065 & +0.0037 & +0.0019\\
0.35 & 0.55 & 0.0000 & $-$0.0014 & $-$0.0003 & $-$0.0003 & +0.0345 & +0.0078 & +0.0110 & +0.0110 & +0.0050 & +0.0030\\
0.35 & 0.80 & 0.0000 & +0.0015 & +0.0034 & +0.0035 & +0.0419 & +0.0270 & +0.0359 & +0.0238 & +0.0134 & +0.0112\\
\addlinespace[1pt]
0.50 & 0.15 & 0.0000 & +0.0014 & +0.0011 & +0.0011 & +0.0140 & $-$0.0077 & +0.0027 & +0.0027 & +0.0020 & +0.0004\\
0.50 & 0.25 & 0.0000 & $-$0.0002 & $-$0.0004 & $-$0.0004 & +0.0194 & $-$0.0059 & +0.0016 & +0.0016 & +0.0009 & $-$0.0008\\
0.50 & 0.35 & 0.0000 & $-$0.0006 & +0.0005 & +0.0005 & +0.0253 & $-$0.0022 & +0.0049 & +0.0049 & +0.0037 & +0.0020\\
0.50 & 0.55 & 0.0000 & +0.0006 & +0.0009 & +0.0008 & +0.0347 & +0.0071 & +0.0072 & +0.0072 & +0.0041 & +0.0023\\
0.50 & 0.80 & 0.0000 & $-$0.0002 & $-$0.0001 & $-$0.0002 & +0.0388 & +0.0208 & +0.0090 & +0.0090 & +0.0025 & +0.0006\\
\addlinespace[1pt]
\multicolumn{2}{@{}l}{Uniform validation} & 0.0000 & $-$0.0008 & +0.0003 & +0.0003 & +0.0004 & +0.0032 & +0.0058 & +0.0058 & +0.0029 & +0.0011\\
\end{longtable}
\vspace{-0.6\baselineskip}\par\noindent\textit{Note.} Coverage, Type I error and Excl. are shown to four decimals, which is exact for 2,000 and 5,000 replications. Excl.: share of samples in which the cross-fitted procedures are not evaluated (eligibility rule $G_S \ge 10$; the same for E-12a, E-12b, E-12c and E-5, and the only failure type of the cross-fitted procedures in this experiment). Panel A: a cell is flagged when the procedure or E-2 fails in more than 5\% of samples; flagged cells are excluded from the classification and the contours (Figure~2 of the main article; Figures~\ref{fig:S2} and~\ref{fig:S3}). Bootstrap MCSE of $R_{\mathrm{RMSE}}$ for E-12a and E-12b in unflagged cells at most 0.013; largest coverage MCSE 0.0107; largest bias MCSE of E-2, E-12a, E-12b and E-5 0.0067 (the identity family has tail-affected bias in the sparsest cells). Values in cells with failures above 5\% are conditional on successful evaluation. Open question H4.5: the only grid cell in which E-12a and E-12b do not attain $R_{\mathrm{RMSE}} < 1$ is $f = 0.03$, $\sigma_e = 0.80$ (1.058 and 1.071), which is flagged. Classifications, bootstrap intervals and failure rates for every procedure are in the FINAL\_V1 file \texttt{experiments/Exp4/O4.1\_rmse\_ratio\_vs\_E2.csv} and the FINAL\_V1 file \texttt{experiments/Exp4/O4.5\_failure\_and\_binding\_rates.csv}.\par
\endgroup\par\medskip

\supptab{tab:S6}{Validation intensity: median interval width and coverage against the expected number of labeled clusters at the stress baseline ($\gamma_W = 0.15$), with the baseline selection probabilities multiplied by $m \in \{0.33, 0.50, 0.75, 1.00, 1.50, 2.00\}$ ($m = 2.00$ gives $\pi = (0.367, 0.733, 1.000)$); 5,000 replications per cell. Per-cell values; procedure codes as in Table~1 of the main article.}
\begingroup\small\setlength{\tabcolsep}{2pt}\renewcommand{\arraystretch}{1.0}\setlength{\LTleft}{0pt}\setlength{\LTright}{0pt}
\begin{longtable}{@{\extracolsep{\fill}}lrrrrrrrrrrrrr@{}}
\toprule
\multicolumn{1}{@{}l}{Expected labeled clusters} & E-1 & E-7 & E-2 & E-4 & E-5 & E-12c & E-12a & E-12b & E-6 & E-8 & HT-TDS-I & PS-TDS-I & E-9\\
\midrule
\endfirsthead
\multicolumn{14}{@{}l}{\textit{Table S6 (continued)}}\\
\toprule
\multicolumn{1}{@{}l}{Expected labeled clusters} & E-1 & E-7 & E-2 & E-4 & E-5 & E-12c & E-12a & E-12b & E-6 & E-8 & HT-TDS-I & PS-TDS-I & E-9\\
\midrule
\endhead
\bottomrule
\endlastfoot
\multicolumn{14}{@{}l}{\textit{Panel A. Median interval width}}\\
34.65 ($m = 0.33$) & 0.080 & 0.204 & 0.386 & 0.456 & 0.296 & 0.295 & 0.309 & 0.308 & 0.585 & 0.541 & 0.585 & 0.592 & 0.681\\
52.50 ($m = 0.50$) & 0.080 & 0.202 & 0.319 & 0.358 & 0.242 & 0.242 & 0.256 & 0.255 & 0.445 & 0.425 & 0.445 & 0.471 & 0.504\\
78.75 ($m = 0.75$) & 0.080 & 0.201 & 0.264 & 0.280 & 0.202 & 0.202 & 0.216 & 0.215 & 0.353 & 0.344 & 0.353 & 0.356 & 0.366\\
105.00 ($m = 1.00$) & 0.080 & 0.199 & 0.230 & 0.234 & 0.178 & 0.178 & 0.191 & 0.190 & 0.295 & 0.291 & 0.295 & 0.298 & 0.300\\
157.50 ($m = 1.50$) & 0.080 & 0.199 & 0.190 & 0.184 & 0.151 & 0.151 & 0.163 & 0.162 & 0.230 & 0.230 & 0.230 & 0.233 & 0.231\\
210.00 ($m = 2.00$) & 0.080 & 0.198 & 0.155 & 0.160 & 0.135 & 0.134 & 0.140 & 0.140 & 0.175 & 0.176 & 0.175 & 0.175 & 0.173\\
\addlinespace[3pt]
\multicolumn{14}{@{}l}{\textit{Panel B. Coverage of nominal 95\% intervals}}\\
34.65 ($m = 0.33$) & 0.004 & 0.935 & 0.924 & 0.983 & 0.905 & 0.906 & 0.929 & 0.929 & 0.976 & 0.972 & 0.976 & 0.988 & 0.988\\
52.50 ($m = 0.50$) & 0.006 & 0.936 & 0.937 & 0.980 & 0.908 & 0.911 & 0.936 & 0.936 & 0.971 & 0.968 & 0.971 & 0.982 & 0.985\\
78.75 ($m = 0.75$) & 0.003 & 0.942 & 0.943 & 0.976 & 0.896 & 0.900 & 0.948 & 0.948 & 0.971 & 0.969 & 0.971 & 0.978 & 0.978\\
105.00 ($m = 1.00$) & 0.004 & 0.943 & 0.942 & 0.972 & 0.877 & 0.882 & 0.943 & 0.945 & 0.964 & 0.963 & 0.964 & 0.971 & 0.969\\
157.50 ($m = 1.50$) & 0.003 & 0.939 & 0.943 & 0.964 & 0.853 & 0.858 & 0.944 & 0.945 & 0.966 & 0.965 & 0.966 & 0.974 & 0.971\\
210.00 ($m = 2.00$) & 0.005 & 0.939 & 0.951 & 0.956 & 0.894 & 0.897 & 0.951 & 0.953 & 0.951 & 0.952 & 0.951 & 0.958 & 0.957\\
\end{longtable}
\vspace{-0.6\baselineskip}\par\noindent\textit{Note.} Largest MCSE: width 0.0076 (bootstrap), coverage 0.0050. No procedure fails in more than 5\% of replications in any cell. The rows with $m \ne 1$ are the validation-intensity conditions of Table~\ref{tab:S4}.\par
\endgroup\par\medskip

\subsection{Temporal contamination}
\label{sec:supp-contamination}

\begin{figure}[tbp]
\centering
\includegraphics[scale=0.92]{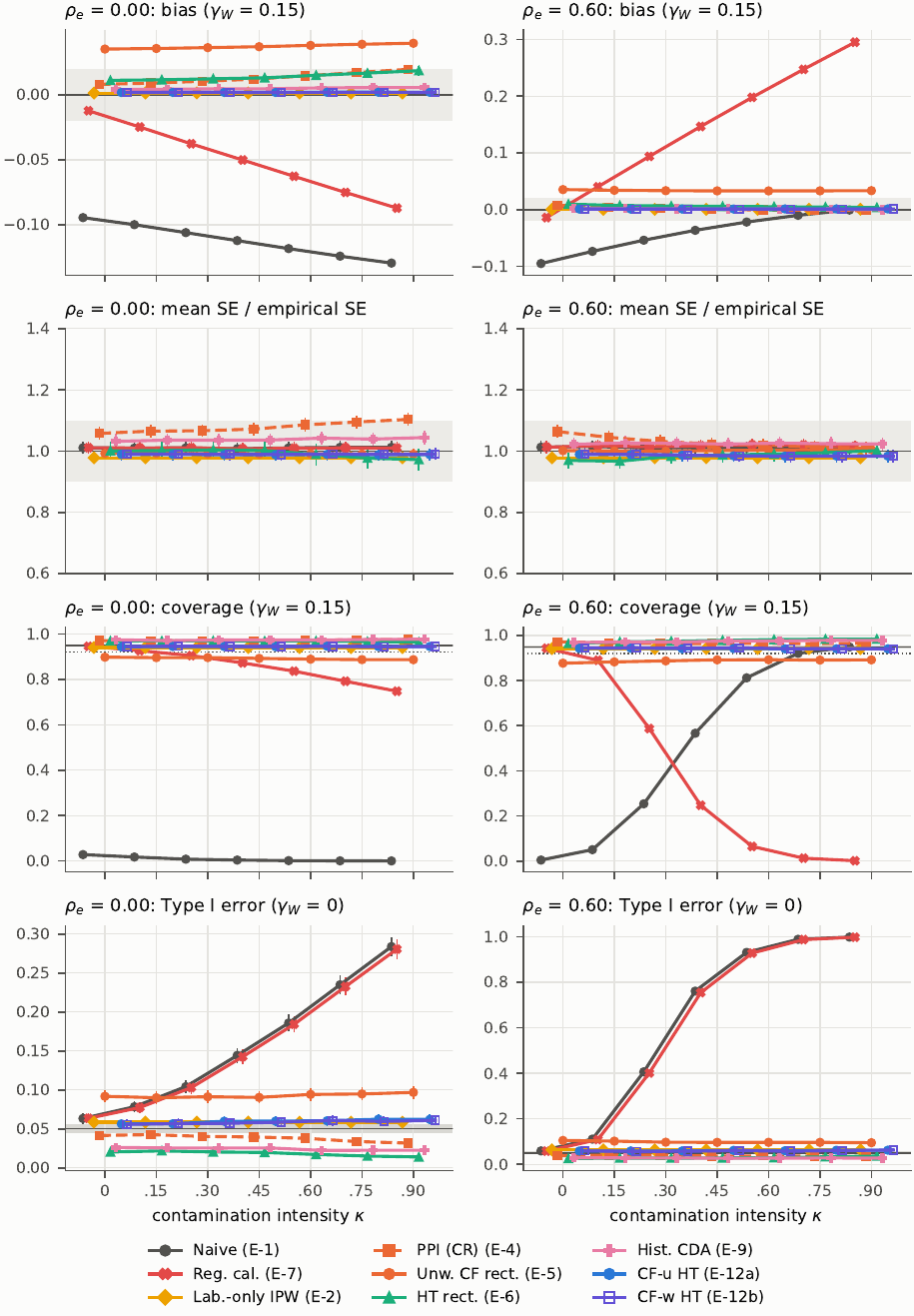}
\caption{Experiment 1, full version of Figure~3 of the main article: contamination ladder $\kappa = 0$--0.90 at ICC 0.30, $\rho_e = 0$ (left) and 0.60 (right), 5,000 replications per point, with $\kappa$ excluded from the seed key (common random numbers along the ladder). Rows: bias and the ratio of mean to empirical SE in the $\gamma_W = 0.15$ cells; coverage in the $\gamma_W = 0.15$ cells; Type I error in the $\gamma_W = 0$ cells. Per-cell values; bars $\pm 1.96$ MCSE (SE ratio: bootstrap).}
\label{fig:S6}
\end{figure}

\begin{figure}[tbp]
\centering
\includegraphics[scale=0.92]{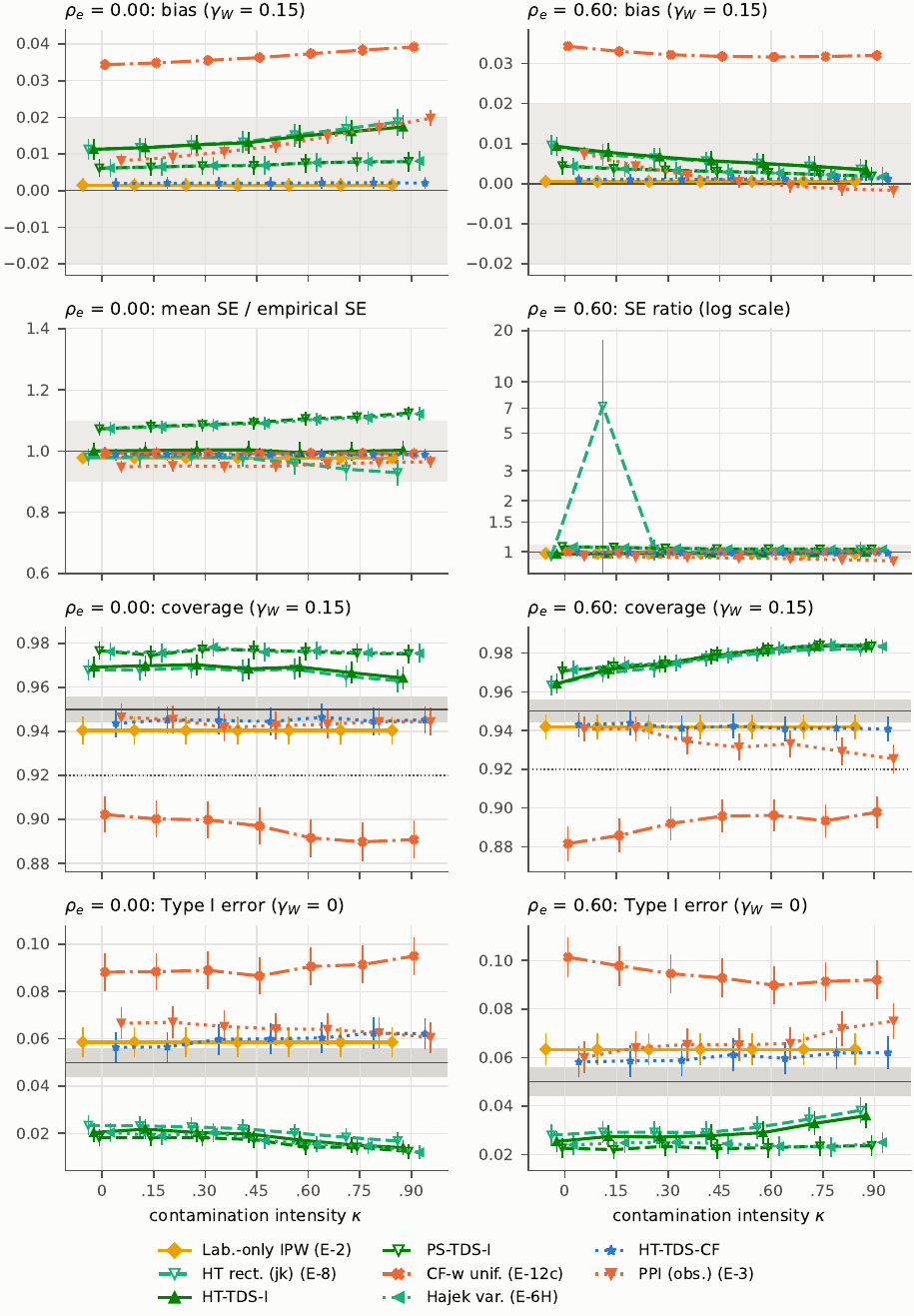}
\caption{Contamination ladder: as Figure~\ref{fig:S6} for E-8 (whose point estimate is E-6's), HT-TDS-I, PS-TDS-I, E-12c (negative control), E-6H (H\'ajek point-estimator variant), HT-TDS-CF and E-3, with E-2 as reference.}
\label{fig:S7}
\end{figure}

Table~\ref{tab:S7} gives the contamination ladder for the procedures shown in Figure~3 of the main article, and Figures~\ref{fig:S6} and~\ref{fig:S7} add the SE ratio, the Type I error and the remaining procedures. The design-aware identity-predictor rectifiers keep $|\text{bias}|$ below 0.02 everywhere, with a small but detectable drift of E-6 and E-8 at $\rho_e = 0$ (from 0.011 to 0.0187) and conservative intervals. For every design-aware rectifier $|\text{bias}|$ is at most 0.096 of the median interval half-width, so their coverage reflects centering rather than intervals wide enough to absorb a growing bias. At $\rho_e = 0$ the naive bias moves away from zero ($-0.094$ to $-0.129$) and its coverage falls to zero. H1.4 fails in two cells: for E-4 at $\rho_e = 0$ and $\kappa = 0.90$ (ratio of mean to empirical SE 1.103, a conservative overstatement) and for E-8 at $\rho_e = 0.60$ and $\kappa = 0.15$ (ratio 7.20, produced by a single replication, a tail event of the identity family rather than a systematic variance bias).

\supptab{tab:S7}{Experiment 1 (contamination ladder): bias and coverage in the $\gamma_W = 0.15$ cells and Type I error in the $\gamma_W = 0$ companions. ICC 0.30, $N = 300$, $T = 8$, $\pi = (0.15, 0.30, 0.60)$, $\tau = 0.10$, $\sigma_e = 0.55$; 5,000 replications per point, with $\kappa$ excluded from the seed key so that the seven points of each ladder share replications. Per-cell values.}
\begingroup\small\setlength{\tabcolsep}{2.5pt}\renewcommand{\arraystretch}{1.0}\setlength{\LTleft}{0pt}\setlength{\LTright}{0pt}
\begin{longtable}{@{\extracolsep{\fill}}llrrrrrrr@{}}
\toprule
\multicolumn{1}{@{}l}{Procedure} & Measure & $\kappa = 0.00$ & $\kappa = 0.15$ & $\kappa = 0.30$ & $\kappa = 0.45$ & $\kappa = 0.60$ & $\kappa = 0.75$ & $\kappa = 0.90$\\
\midrule
\endfirsthead
\multicolumn{9}{@{}l}{\textit{Table S7 (continued)}}\\
\toprule
\multicolumn{1}{@{}l}{Procedure} & Measure & $\kappa = 0.00$ & $\kappa = 0.15$ & $\kappa = 0.30$ & $\kappa = 0.45$ & $\kappa = 0.60$ & $\kappa = 0.75$ & $\kappa = 0.90$\\
\midrule
\endhead
\bottomrule
\endlastfoot
\multicolumn{9}{@{}l}{\textit{Panel A. $\rho_e = 0.60$}}\\
E-1 & bias & $-$0.0951 & $-$0.0736 & $-$0.0539 & $-$0.0365 & $-$0.0219 & $-$0.0100 & $-$0.0006\\
 & coverage & 0.004 & 0.050 & 0.254 & 0.566 & 0.812 & 0.921 & 0.949\\
 & Type I error & 0.059 & 0.111 & 0.406 & 0.761 & 0.931 & 0.989 & 0.999\\
\addlinespace[1pt]
E-7 & bias & $-$0.0140 & +0.0402 & +0.0938 & +0.1466 & +0.1979 & +0.2474 & +0.2951\\
 & coverage & 0.943 & 0.890 & 0.587 & 0.247 & 0.065 & 0.013 & 0.001\\
 & Type I error & 0.058 & 0.109 & 0.401 & 0.754 & 0.928 & 0.988 & 0.998\\
\addlinespace[1pt]
E-2 & bias & +0.0006 & +0.0006 & +0.0006 & +0.0006 & +0.0006 & +0.0006 & +0.0006\\
 & coverage & 0.942 & 0.942 & 0.942 & 0.942 & 0.942 & 0.942 & 0.942\\
\addlinespace[1pt]
E-4 & bias & +0.0075 & +0.0044 & +0.0022 & +0.0005 & $-$0.0006 & $-$0.0013 & $-$0.0017\\
 & coverage & 0.972 & 0.968 & 0.965 & 0.964 & 0.966 & 0.963 & 0.966\\
\addlinespace[1pt]
E-5 & bias & +0.0353 & +0.0341 & +0.0334 & +0.0330 & +0.0330 & +0.0331 & +0.0334\\
 & coverage & 0.877 & 0.883 & 0.887 & 0.892 & 0.892 & 0.891 & 0.892\\
\addlinespace[1pt]
E-6 & bias & +0.0096 & +0.0072 & +0.0064 & +0.0057 & +0.0051 & +0.0044 & +0.0036\\
 & coverage & 0.964 & 0.972 & 0.974 & 0.978 & 0.982 & 0.984 & 0.984\\
\addlinespace[1pt]
E-9 & bias & +0.0025 & +0.0018 & +0.0015 & +0.0011 & +0.0008 & +0.0003 & $-$0.0001\\
 & coverage & 0.969 & 0.971 & 0.971 & 0.976 & 0.976 & 0.979 & 0.978\\
\addlinespace[1pt]
E-12a & bias & +0.0010 & +0.0010 & +0.0010 & +0.0011 & +0.0012 & +0.0012 & +0.0012\\
 & coverage & 0.943 & 0.944 & 0.941 & 0.942 & 0.941 & 0.941 & 0.941\\
 & Type I error & 0.058 & 0.059 & 0.059 & 0.061 & 0.060 & 0.062 & 0.062\\
\addlinespace[1pt]
E-12b & bias & +0.0009 & +0.0009 & +0.0009 & +0.0010 & +0.0010 & +0.0010 & +0.0010\\
 & coverage & 0.945 & 0.945 & 0.943 & 0.945 & 0.941 & 0.941 & 0.940\\
 & Type I error & 0.059 & 0.057 & 0.057 & 0.060 & 0.057 & 0.061 & 0.063\\
\addlinespace[1pt]
\addlinespace[3pt]
\multicolumn{9}{@{}l}{\textit{Panel B. $\rho_e = 0.00$}}\\
E-1 & bias & $-$0.0944 & $-$0.0999 & $-$0.1060 & $-$0.1121 & $-$0.1183 & $-$0.1241 & $-$0.1294\\
 & coverage & 0.028 & 0.017 & 0.008 & 0.004 & 0.001 & 0.000 & 0.000\\
 & Type I error & 0.063 & 0.078 & 0.104 & 0.144 & 0.186 & 0.235 & 0.284\\
\addlinespace[1pt]
E-7 & bias & $-$0.0121 & $-$0.0247 & $-$0.0376 & $-$0.0501 & $-$0.0626 & $-$0.0751 & $-$0.0871\\
 & coverage & 0.946 & 0.927 & 0.905 & 0.873 & 0.836 & 0.792 & 0.748\\
 & Type I error & 0.064 & 0.077 & 0.103 & 0.143 & 0.184 & 0.233 & 0.281\\
\addlinespace[1pt]
E-2 & bias & +0.0015 & +0.0015 & +0.0015 & +0.0015 & +0.0015 & +0.0015 & +0.0015\\
 & coverage & 0.940 & 0.940 & 0.940 & 0.940 & 0.940 & 0.940 & 0.940\\
\addlinespace[1pt]
E-4 & bias & +0.0082 & +0.0091 & +0.0106 & +0.0122 & +0.0147 & +0.0172 & +0.0197\\
 & coverage & 0.971 & 0.971 & 0.969 & 0.970 & 0.973 & 0.974 & 0.976\\
\addlinespace[1pt]
E-5 & bias & +0.0354 & +0.0358 & +0.0365 & +0.0372 & +0.0382 & +0.0391 & +0.0398\\
 & coverage & 0.898 & 0.896 & 0.896 & 0.893 & 0.889 & 0.887 & 0.887\\
\addlinespace[1pt]
E-6 & bias & +0.0113 & +0.0117 & +0.0125 & +0.0132 & +0.0151 & +0.0169 & +0.0187\\
 & coverage & 0.969 & 0.970 & 0.970 & 0.968 & 0.969 & 0.967 & 0.964\\
\addlinespace[1pt]
E-9 & bias & +0.0041 & +0.0044 & +0.0048 & +0.0048 & +0.0055 & +0.0057 & +0.0057\\
 & coverage & 0.975 & 0.971 & 0.973 & 0.974 & 0.974 & 0.976 & 0.977\\
\addlinespace[1pt]
E-12a & bias & +0.0019 & +0.0020 & +0.0020 & +0.0020 & +0.0021 & +0.0021 & +0.0021\\
 & coverage & 0.944 & 0.945 & 0.945 & 0.944 & 0.946 & 0.945 & 0.945\\
 & Type I error & 0.056 & 0.057 & 0.060 & 0.060 & 0.060 & 0.062 & 0.062\\
\addlinespace[1pt]
E-12b & bias & +0.0018 & +0.0020 & +0.0020 & +0.0019 & +0.0020 & +0.0021 & +0.0020\\
 & coverage & 0.945 & 0.946 & 0.945 & 0.945 & 0.945 & 0.944 & 0.945\\
 & Type I error & 0.056 & 0.057 & 0.057 & 0.059 & 0.061 & 0.060 & 0.061\\
\addlinespace[1pt]
\end{longtable}
\enlargethispage{\baselineskip}\vspace{-0.6\baselineskip}\par\noindent\textit{Note.} Largest MCSE over the rows shown: bias 0.0019, coverage 0.0070, Type I error 0.0069. E-2 does not use the machine measurement, so its estimates are identical along each ladder. The full table for every procedure (bias, empirical and mean SE, RMSE, coverage, width, Type I error and robust measures) is the FINAL\_V1 file \texttt{experiments/Exp1/O1.1\_full\_performance\_table.csv}. \par
\endgroup\par\medskip

\subsection{Experiment 3: panel length}
\label{sec:supp-exp3}

\begin{figure}[tbp]
\centering
\includegraphics{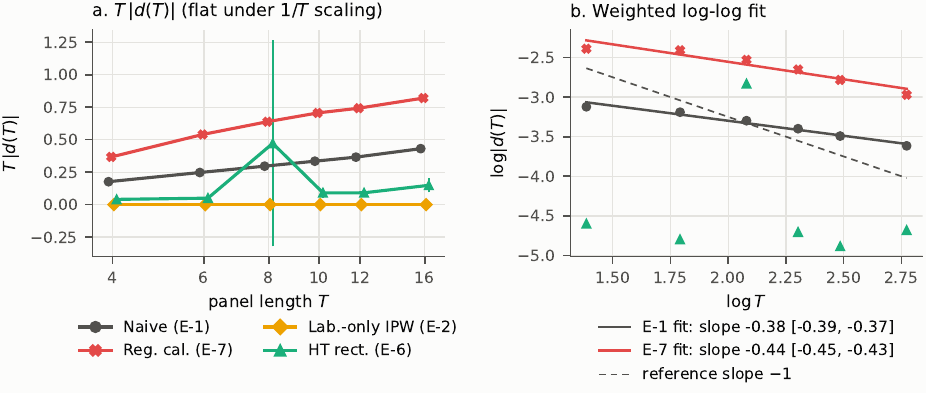}
\caption{Experiment 3: $T = 4$--16 at $\rho_e = 0$, $\gamma_W = 0.15$, $N = 300$; displacement $d(T) = b(\bar\kappa = 0.60) - b(\bar\kappa = 0)$, paired within $T$ on common random numbers, 5,000 replications per cell. (a) $T\,|d(T)|$, which would be flat under $1/T$ scaling; (b) weighted regression of $\log|d(T)|$ on $\log T$ (weights $d^2/\mathrm{MCSE}^2$), with a reference line of slope $-1$. Bars $\pm 1.96$ MCSE. Control C3 passed. E-2 uses human labels only, so its displacement is identically zero (no fit).}
\label{fig:S8}
\end{figure}

Table~\ref{tab:S8} and Figure~\ref{fig:S8} give the panel-length experiment; the note to Table~\ref{tab:S8} reports the control C3, which passed, and the fitted slopes. Neither the naive nor the regression-calibration displacement follows a single power law closely, let alone the predicted slope of $-1$. Because the uncontaminated arm also depends on $T$, H3.4 is REFUTED; under the consequence fixed in advance, the experiment therefore does not isolate the demeaning channel and must be redesigned before any $1/T$ claim is made, and it cannot say whether the departure from $1/T$ lies in the channel itself or in other $T$-dependent features of the simulated panels. What it does establish is a negative contamination displacement at $\rho_e = 0$ at every panel length studied, consistent with the $\rho_e = 0$ arm of the ladder.

\supptab{tab:S8}{Experiment 3 (panel length): displacement $d(T) = b(\bar\kappa = 0.60) - b(\bar\kappa = 0)$, paired within $T$ on common random numbers, at $\rho_e = 0$, ICC 0.30, $N = 300$, $\gamma_W = 0.15$, $\tau = 0.10$, $\pi = (0.15, 0.30, 0.60)$; the average contamination loading $\bar\kappa$ is held at 0.60, so the peak loading $\kappa_T$ varies with $T$. 5,000 replications per cell.}
\begingroup\small\setlength{\tabcolsep}{2pt}\renewcommand{\arraystretch}{1.0}\setlength{\LTleft}{0pt}\setlength{\LTright}{0pt}
\begin{longtable}{@{\extracolsep{\fill}}lrrrrrr@{}}
\toprule
\multicolumn{1}{@{}l}{Quantity} & $T = 4$ & $T = 6$ & $T = 8$ & $T = 10$ & $T = 12$ & $T = 16$\\
\midrule
\endfirsthead
\multicolumn{7}{@{}l}{\textit{Table S8 (continued)}}\\
\toprule
\multicolumn{1}{@{}l}{Quantity} & $T = 4$ & $T = 6$ & $T = 8$ & $T = 10$ & $T = 12$ & $T = 16$\\
\midrule
\endhead
\bottomrule
\endlastfoot
Peak loading $\kappa_T$ & 0.80 & 0.90 & 0.96 & 1.00 & 1.03 & 1.07\\
Within-signal moment $m(T)$ & 0.3364 & 0.3365 & 0.3365 & 0.3363 & 0.3366 & 0.3363\\
\addlinespace[2pt]
\multicolumn{7}{@{}l}{\textit{Naive estimator (E-1), primary readout}}\\
Bias, $\bar\kappa = 0$ (control) & $-$0.0893 (0.0005) & $-$0.0931 (0.0004) & $-$0.0944 (0.0003) & $-$0.0961 (0.0003) & $-$0.0959 (0.0003) & $-$0.0973 (0.0002)\\
Bias, $\bar\kappa = 0.60$ & $-$0.1334 (0.0005) & $-$0.1343 (0.0004) & $-$0.1314 (0.0003) & $-$0.1296 (0.0003) & $-$0.1263 (0.0002) & $-$0.1242 (0.0002)\\
Displacement $d(T)$ & $-$0.0441 (0.0003) & $-$0.0412 (0.0002) & $-$0.0370 (0.0002) & $-$0.0334 (0.0002) & $-$0.0304 (0.0002) & $-$0.0269 (0.0001)\\
$T\,|d(T)|$ & 0.176 (0.001) & 0.247 (0.001) & 0.296 (0.002) & 0.334 (0.002) & 0.365 (0.002) & 0.431 (0.002)\\
\addlinespace[2pt]
\multicolumn{7}{@{}l}{\textit{Regression calibration (E-7), secondary readout}}\\
Displacement $d(T)$ & $-$0.0917 (0.0007) & $-$0.0899 (0.0006) & $-$0.0797 (0.0005) & $-$0.0706 (0.0005) & $-$0.0618 (0.0004) & $-$0.0513 (0.0004)\\
\end{longtable}
\vspace{-0.6\baselineskip}\par\noindent\textit{Note.} MCSEs in parentheses. Control C3: $m(T)$ deviates from its $T = 8$ value by at most 0.053\% (passed). Weighted regression of $\log|d(T)|$ on $\log T$ (weights $d^2/\mathrm{MCSE}^2$): E-1 slope $-$0.379 (SE 0.005), 95\% interval [$-$0.389, $-$0.370], weighted residual $\chi^2 = 180.1$ on 4 df; E-7 slope $-$0.441, 95\% interval [$-$0.454, $-$0.428], $\chi^2 = 455.3$ on 4 df; predicted slope $-1$. Control arm: weighted slope of the E-1 bias at $\bar\kappa = 0$ on $\log T$ $-$0.0050 (SE 0.0003), homogeneity $\chi^2 = 255.4$ on 5 df. E-2 uses human labels only, so its displacement is identically zero at every $T$. The displacement of E-6, a control, is small and noisy (slope $-$0.13, 95\% interval [$-$0.52, 0.25]). H3.5, a positioning statement fixed before the run, presents the channel as a Nickell-type violation of strict exogeneity of the generated covariate and involves no test.\par
\endgroup\par\medskip

\keepspace{12\baselineskip}
\subsection{Numerical behavior and stabilization}
\label{sec:supp-numerical}

Tables~\ref{tab:S9} and~\ref{tab:S10} give the numerical diagnostics that Section~\ref{sec:diagnostics} interprets.

\supptab{tab:S9}{Tail-driven procedure--cell entries and numerical diagnostics, all modules; tail-driven: pre-specified rule of Section~\ref{sec:design-reporting}.}
\begingroup\small\setlength{\tabcolsep}{2pt}\renewcommand{\arraystretch}{1.0}\setlength{\LTleft}{0pt}\setlength{\LTright}{0pt}
\begin{longtable}{@{\extracolsep{\fill}}lrrrrrrrrrrr@{}}
\toprule
 & \multicolumn{8}{c}{Tail-driven entries / entries evaluated} & \multicolumn{2}{c}{Near-singular (max)} & Binding\\
\cmidrule(lr){2-9}\cmidrule(lr){10-11}
\multicolumn{1}{@{}l}{Procedure} & Primary & Ladder & Stress & Exp.~2 & Exp.~3 & Exp.~4 & Dissoc. & Total & $s/(NT) < 0.05$ & $s < 0$ & (max)\\
\midrule
\endfirsthead
\multicolumn{12}{@{}l}{\textit{Table S9 (continued)}}\\
\toprule
 & \multicolumn{8}{c}{Tail-driven entries / entries evaluated} & \multicolumn{2}{c}{Near-singular (max)} & Binding\\
\cmidrule(lr){2-9}\cmidrule(lr){10-11}
\multicolumn{1}{@{}l}{Procedure} & Primary & Ladder & Stress & Exp.~2 & Exp.~3 & Exp.~4 & Dissoc. & Total & $s/(NT) < 0.05$ & $s < 0$ & (max)\\
\midrule
\endhead
\bottomrule
\endlastfoot
E-1\enspace Naive & 0/24 & 0/28 & 0/34 & 0/10 & 0/12 & 0/62 & 0/6 & 0/176 & -- & -- & --\\
E-2\enspace Labeled-only IPW & 0/24 & 0/28 & 0/34 & 0/10 & 0/12 & 0/62 & -- & 0/170 & -- & -- & --\\
E-3\enspace PPI, obs.-level SE & 0/24 & 0/28 & 2/34 & 0/10 & 0/1 & 23/62 & -- & 25/159 & -- & -- & --\\
E-4\enspace PPI, cluster-robust SE & 0/24 & 0/28 & 2/34 & 0/10 & 0/1 & 23/62 & -- & 25/159 & 0.206 & 0.123 & --\\
E-5\enspace Unweighted CF rectifier & 0/24 & 0/28 & 0/34 & 0/10 & 0/1 & 0/62 & -- & 0/159 & 0.000 & 0.000 & --\\
E-6\enspace HT rectifier & 4/24 & 2/28 & 9/34 & 0/10 & 6/12 & 40/62 & -- & 61/170 & 0.329 & 0.288 & --\\
E-6H\enspace H\'ajek variant & 0/24 & 0/28 & 4/34 & 0/10 & 0/1 & 27/62 & -- & 31/159 & 0.249 & 0.198 & --\\
E-7\enspace Regression calibration & 0/24 & 0/28 & 0/34 & 0/10 & 0/12 & 7/62 & -- & 7/170 & -- & -- & --\\
E-8\enspace HT rectifier, jackknife SE & 4/24 & 2/28 & 12/34 & 1/10 & 0/1 & 40/62 & -- & 59/159 & -- & -- & --\\
E-9\enspace Historical CDA & 0/24 & 0/28 & 1/34 & 0/10 & 0/1 & 29/62 & -- & 30/159 & -- & -- & 1.000\\
E-12a\enspace CF, unweighted fit, HT & 0/24 & 0/28 & 0/34 & 0/10 & 0/1 & 0/62 & -- & 0/159 & 0.000 & 0.000 & --\\
E-12b\enspace CF, weighted fit, HT & 0/24 & 0/28 & 0/34 & 0/10 & 0/1 & 0/62 & -- & 0/159 & 0.000 & 0.000 & --\\
E-12c\enspace CF, weighted fit, uniform & 0/24 & 0/28 & 0/34 & 0/10 & 0/1 & 0/62 & -- & 0/159 & 0.000 & 0.000 & --\\
HT-TDS-I\enspace HT rectifier, TDS & 0/24 & 0/28 & 0/34 & 0/10 & 0/1 & 4/62 & -- & 4/159 & 0.329 & 0.288 & 0.366\\
PS-TDS-I\enspace Post-stratified, TDS & 0/24 & 0/28 & 0/34 & 0/10 & 0/1 & 11/62 & -- & 11/159 & 0.250 & 0.183 & 0.302\\
HT-TDS-CF\enspace CF (E-12a fit), HT, TDS & 0/24 & 0/28 & 0/34 & 0/10 & 0/1 & 0/62 & -- & 0/159 & 0.000 & 0.000 & 0.000\\
\end{longtable}
\vspace{-0.6\baselineskip}\par\noindent\textit{Note.} Near-singular: largest share of replications, over cells, in which the target-direction Schur information of the rectified system, $s/(NT)$, is below 0.05 or negative (recorded for the procedures that solve a rectified system). Binding: largest share of replications, over cells, in which the stabilization binds (the spectral floor of E-9; TDS with $\delta = 0.10$ for HT-TDS-I, PS-TDS-I and HT-TDS-CF). The full list of tail-driven entries, with their robust counterparts, is the FINAL\_V1 file \texttt{supplementary/S7\_tail\_driven\_entries\_with\_robust\_counterparts.csv}.\par
\endgroup\par\medskip

\supptab{tab:S10}{Target-direction stabilization under sparse validation (open question H4.6), $\gamma_W = 0.15$: the two sparsest validation-intensity conditions (stress baseline, 34.65 and 52.5 expected labeled clusters; 5,000 replications) and the Experiment-4 cells with $f \le 0.10$ (2,000 replications).}
\begingroup\small\setlength{\tabcolsep}{2pt}\renewcommand{\arraystretch}{1.0}\setlength{\LTleft}{0pt}\setlength{\LTright}{0pt}
\noindent\textit{Panel A. Accuracy}\par
\begin{longtable}{@{\extracolsep{\fill}}llrrrrrrrr@{}}
\toprule
 & & \multicolumn{5}{c}{RMSE} & \multicolumn{3}{c}{MAD SD}\\
\cmidrule(lr){3-7}\cmidrule(lr){8-10}
\multicolumn{1}{@{}l}{Cell ($f$)} & $\sigma_e$ & E-6 & E-6H & E-9 & HT-TDS-I & PS-TDS-I & E-6 & HT-TDS-I & PS-TDS-I\\
\midrule
\endfirsthead
\multicolumn{10}{@{}l}{\textit{Table S10 (continued)}}\\
\toprule
 & & \multicolumn{5}{c}{RMSE} & \multicolumn{3}{c}{MAD SD}\\
\cmidrule(lr){3-7}\cmidrule(lr){8-10}
\multicolumn{1}{@{}l}{Cell ($f$)} & $\sigma_e$ & E-6 & E-6H & E-9 & HT-TDS-I & PS-TDS-I & E-6 & HT-TDS-I & PS-TDS-I\\
\midrule
\endhead
\bottomrule
\endlastfoot
\multicolumn{2}{@{}l}{34.65 clusters ($m = 0.33$)} & 12.11 & 1.014 & 0.246 & 0.275 & 0.222 & 0.142 & 0.143 & 0.143\\
\multicolumn{2}{@{}l}{52.5 clusters ($m = 0.50$)} & 0.601 & 0.126 & 0.161 & 0.188 & 0.142 & 0.117 & 0.117 & 0.113\\
\addlinespace[1pt]
0.03 & 0.15 & 3.181$^\dagger$ & 1.261$^\dagger$ & 0.263$^\dagger$ & 0.722$^\dagger$ & 0.563$^\dagger$ & 0.188 & 0.199 & 0.208\\
0.03 & 0.25 & 2.867$^\dagger$ & 8.137$^\dagger$ & 0.394$^\dagger$ & 0.763$^\dagger$ & 0.640$^\dagger$ & 0.209 & 0.217 & 0.219\\
0.03 & 0.35 & 21.57$^\dagger$ & 2.494$^\dagger$ & 0.526$^\dagger$ & 0.791$^\dagger$ & 0.647$^\dagger$ & 0.230 & 0.242 & 0.254\\
0.03 & 0.55 & 23.80$^\dagger$ & 5.140$^\dagger$ & 0.888$^\dagger$ & 0.868$^\dagger$ & 0.771$^\dagger$ & 0.276 & 0.301 & 0.329\\
0.03 & 0.80 & 27.65 & 5.159 & 1.788$^\dagger$ & 0.858 & 0.839$^\dagger$ & 0.305 & 0.366 & 0.444\\
\addlinespace[1pt]
0.05 & 0.15 & 1.587 & 11.59 & 0.267$^\dagger$ & 0.442 & 0.400$^\dagger$ & 0.148 & 0.150 & 0.164\\
0.05 & 0.25 & 2.189 & 1.497 & 0.256$^\dagger$ & 0.452 & 0.363$^\dagger$ & 0.153 & 0.160 & 0.169\\
0.05 & 0.35 & 14.57 & 3.185 & 0.415$^\dagger$ & 0.480 & 0.467$^\dagger$ & 0.174 & 0.177 & 0.183\\
0.05 & 0.55 & 6.486 & 3.140 & 0.716$^\dagger$ & 0.528 & 0.550$^\dagger$ & 0.201 & 0.209 & 0.240\\
0.05 & 0.80 & 8.358 & 49.18 & 1.425$^\dagger$ & 0.591 & 0.623$^\dagger$ & 0.265 & 0.269 & 0.321\\
\addlinespace[1pt]
0.10 & 0.15 & 0.729 & 0.131 & 0.210$^\dagger$ & 0.214 & 0.188 & 0.105 & 0.105 & 0.110\\
0.10 & 0.25 & 5.480 & 0.713 & 0.141$^\dagger$ & 0.215 & 0.188 & 0.111 & 0.112 & 0.117\\
0.10 & 0.35 & 10.02 & 0.154 & 0.166$^\dagger$ & 0.246 & 0.193 & 0.126 & 0.126 & 0.131\\
0.10 & 0.55 & 6.367 & 0.331 & 0.279$^\dagger$ & 0.312 & 0.283 & 0.148 & 0.148 & 0.158\\
0.10 & 0.80 & 3.364 & 1.122 & 0.640$^\dagger$ & 0.379 & 0.340 & 0.206 & 0.203 & 0.205\\
\addlinespace[1pt]
\end{longtable}
\par\smallskip\noindent\textit{Panel B. Tails, coverage and binding}\par
\begin{longtable}{@{\extracolsep{\fill}}llrrrrrrrrrr@{}}
\toprule
 & & \multicolumn{3}{c}{99th pct.\ $|$error$|$} & \multicolumn{2}{c}{Max $|$error$|$} & \multicolumn{3}{c}{Coverage} & \multicolumn{2}{c}{TDS binding}\\
\cmidrule(lr){3-5}\cmidrule(lr){6-7}\cmidrule(lr){8-10}\cmidrule(lr){11-12}
\multicolumn{1}{@{}l}{Cell ($f$)} & $\sigma_e$ & E-6 & HT-TDS-I & PS-TDS-I & E-6 & HT-TDS-I & E-6 & HT-TDS-I & PS-TDS-I & HT-TDS-I & PS-TDS-I\\
\midrule
\endfirsthead
\multicolumn{12}{@{}l}{\textit{Table S10, Panel B (continued)}}\\
\toprule
 & & \multicolumn{3}{c}{99th pct.\ $|$error$|$} & \multicolumn{2}{c}{Max $|$error$|$} & \multicolumn{3}{c}{Coverage} & \multicolumn{2}{c}{TDS binding}\\
\cmidrule(lr){3-5}\cmidrule(lr){6-7}\cmidrule(lr){8-10}\cmidrule(lr){11-12}
\multicolumn{1}{@{}l}{Cell ($f$)} & $\sigma_e$ & E-6 & HT-TDS-I & PS-TDS-I & E-6 & HT-TDS-I & E-6 & HT-TDS-I & PS-TDS-I & HT-TDS-I & PS-TDS-I\\
\midrule
\endhead
\bottomrule
\endlastfoot
\multicolumn{2}{@{}l}{34.65 clusters ($m = 0.33$)} & 3.242 & 1.142 & 0.838 & 820.9 & 2.434 & 0.976 & 0.976 & 0.988 & 0.0454 & 0.0167\\
\multicolumn{2}{@{}l}{52.5 clusters ($m = 0.50$)} & 1.075 & 0.840 & 0.423 & 23.61 & 2.350 & 0.971 & 0.971 & 0.982 & 0.0180 & 0.0024\\
\addlinespace[1pt]
0.03 & 0.15 & 7.906 & 3.156 & 2.441 & 107.0 & 5.960 & 0.974$^\dagger$ & 0.974$^\dagger$ & 0.990$^\dagger$ & 0.1261 & 0.0509\\
0.03 & 0.25 & 10.60 & 3.359 & 3.143 & 67.19 & 5.134 & 0.976$^\dagger$ & 0.976$^\dagger$ & 0.992$^\dagger$ & 0.1406 & 0.0734\\
0.03 & 0.35 & 11.14 & 3.168 & 2.811 & 737.9 & 5.827 & 0.974$^\dagger$ & 0.975$^\dagger$ & 0.988$^\dagger$ & 0.1739 & 0.1000\\
0.03 & 0.55 & 14.55 & 3.250 & 3.019 & 928.9 & 4.915 & 0.966$^\dagger$ & 0.968$^\dagger$ & 0.994$^\dagger$ & 0.2735 & 0.1811\\
0.03 & 0.80 & 13.53 & 3.077 & 3.009 & 898.8 & 5.429 & 0.965 & 0.974 & 0.997$^\dagger$ & 0.3611 & 0.2981\\
\addlinespace[1pt]
0.05 & 0.15 & 3.207 & 2.051 & 2.069 & 48.52 & 4.369 & 0.976 & 0.976 & 0.987$^\dagger$ & 0.0570 & 0.0268\\
0.05 & 0.25 & 3.858 & 2.151 & 1.680 & 78.92 & 3.936 & 0.978 & 0.978 & 0.989$^\dagger$ & 0.0775 & 0.0327\\
0.05 & 0.35 & 5.568 & 2.047 & 2.103 & 634.4 & 4.767 & 0.974 & 0.974 & 0.993$^\dagger$ & 0.0931 & 0.0517\\
0.05 & 0.55 & 12.79 & 2.122 & 2.219 & 179.4 & 3.266 & 0.972 & 0.973 & 0.990$^\dagger$ & 0.1565 & 0.1044\\
0.05 & 0.80 & 8.957 & 2.218 & 2.389 & 262.5 & 3.268 & 0.971 & 0.972 & 0.997$^\dagger$ & 0.2766 & 0.2182\\
\addlinespace[1pt]
0.10 & 0.15 & 0.860 & 0.818 & 0.541 & 20.10 & 3.223 & 0.978 & 0.978 & 0.981 & 0.0105 & 0.0030\\
0.10 & 0.25 & 1.005 & 0.844 & 0.633 & 243.8 & 2.350 & 0.971 & 0.971 & 0.978 & 0.0090 & 0.0061\\
0.10 & 0.35 & 1.840 & 1.082 & 0.677 & 447.2 & 2.938 & 0.968 & 0.968 & 0.983 & 0.0245 & 0.0066\\
0.10 & 0.55 & 5.413 & 1.263 & 1.032 & 263.6 & 2.187 & 0.972 & 0.972 & 0.983 & 0.0645 & 0.0268\\
0.10 & 0.80 & 4.523 & 1.428 & 1.267 & 125.8 & 2.088 & 0.969 & 0.970 & 0.991 & 0.1730 & 0.0735\\
\addlinespace[1pt]
\end{longtable}
\vspace{-0.6\baselineskip}\par\noindent\textit{Note.} $^\dagger$ failure rate above 5\% (values conditional on success; at $f = 0.03$ post-strata are often empty, so PS-TDS-I and E-9 fail frequently). RMSE and absolute-error percentiles are shown to three decimals below 10, two from 10 to 100 and one above 100. On paired replications, the RMSE of HT-TDS-I relative to E-6 ranges from 0.023 to 0.312 over these cells, and that of PS-TDS-I from 0.018 to 0.256. The $\gamma_W = 0$ companions and the comparisons with E-9 are in the FINAL\_V1 file \texttt{supplementary/H4.6\_TDS\_sparse\_validation.csv}.\par
\endgroup\par\medskip

\subsection{Predictive quality and inferential quality}
\label{sec:supp-dissociation}

\begin{figure}[b]
\centering
\includegraphics{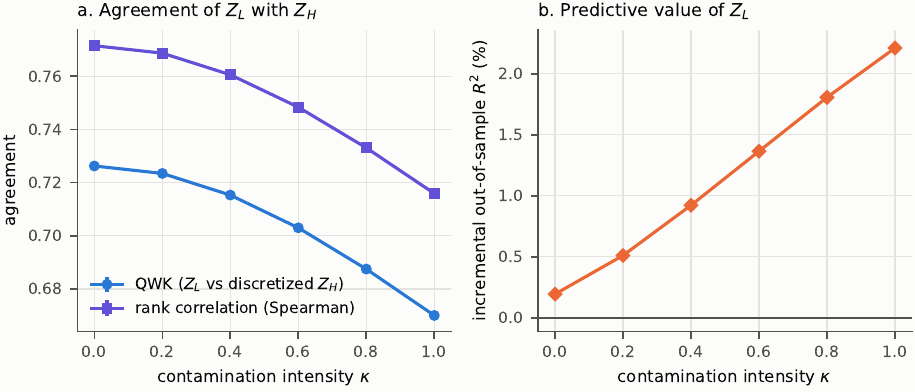}
\caption{Dissociation diagnostic (ICC 0.30, $\rho_e = 0.60$, $\gamma_W = 0.15$; $\kappa = 0$--1.0), 1,000 replications per $\kappa$. (a) Quadratic weighted kappa of $Z_L$ with the frozen discretization of $\bar\lambda_1 Z_H$, and the raw Spearman rank correlation of $Z_L$ with $Z_H$; (b) incremental out-of-sample $R^2$ of $\tilde Z_L$ for the within outcome (a new definition; Table~\ref{tab:S11}). Replication means; bars $\pm 1.96$ MCSE. Descriptive only.}
\label{fig:S9}
\end{figure}

Table~\ref{tab:S11} and Figure~\ref{fig:S9} give the dissociation module. Besides the quadratic weighted kappa and the Spearman correlation discussed in the main article, the raw and within-transformed Pearson correlations of $Z_L$ with $Z_H$ fall with contamination, from 0.7583 to 0.7034 and from 0.6228 to 0.5631, while the incremental out-of-sample $R^2$ rises from 0.194 to 2.210 percentage points. The module is descriptive.

\supptab{tab:S11}{Agreement with human labels, predictive value and naive bias against contamination intensity (dissociation module: ICC 0.30, $\rho_e = 0.60$, $\gamma_W = 0.15$, $N = 300$, $T = 8$; 1,000 replications per $\kappa$). Replication means. Descriptive only.}
\begingroup\small\setlength{\tabcolsep}{3pt}\renewcommand{\arraystretch}{1.0}\setlength{\LTleft}{0pt}\setlength{\LTright}{0pt}
\begin{longtable}{@{\extracolsep{\fill}}lrrrrrr@{}}
\toprule
\multicolumn{1}{@{}l}{$\kappa$} & QWK & Spearman & Raw Pearson & Within Pearson & Incremental OOS $R^2$ (\%) & Naive bias\\
\midrule
\endfirsthead
\multicolumn{7}{@{}l}{\textit{Table S11 (continued)}}\\
\toprule
\multicolumn{1}{@{}l}{$\kappa$} & QWK & Spearman & Raw Pearson & Within Pearson & Incremental OOS $R^2$ (\%) & Naive bias\\
\midrule
\endhead
\bottomrule
\endlastfoot
0.0 & 0.7263 & 0.7715 & 0.7583 & 0.6228 & 0.194 & $-$0.0956\\
0.2 & 0.7235 & 0.7687 & 0.7555 & 0.6198 & 0.511 & $-$0.0673\\
0.4 & 0.7153 & 0.7606 & 0.7475 & 0.6108 & 0.922 & $-$0.0422\\
0.6 & 0.7030 & 0.7484 & 0.7355 & 0.5975 & 1.365 & $-$0.0222\\
0.8 & 0.6875 & 0.7331 & 0.7204 & 0.5811 & 1.806 & $-$0.0068\\
1.0 & 0.6700 & 0.7159 & 0.7034 & 0.5631 & 2.210 & +0.0043\\
\end{longtable}
\vspace{-0.6\baselineskip}\par\noindent\textit{Note.} QWK: quadratic weighted kappa of $Z_L$ with the frozen discretization of $\bar\lambda_1 Z_H$; Spearman and Pearson: correlations of $Z_L$ with $Z_H$ (raw, and after the within transformation); incremental OOS $R^2$: out-of-sample $R^2$ of the within outcome with $\tilde Z_L$ added to the structured regressors, minus that without it (five unit folds; a new definition, as the original is not recoverable), in percentage points; naive bias: E-1, negative values indicating attenuation. Largest MCSE: agreement measures 0.0005, incremental $R^2$ 0.018, naive bias 0.0006.\par
\endgroup\par\medskip

\section{Numerical diagnostics}
\label{sec:diagnostics}

\paragraph{Near-singularity.} For the identity-predictor rectifiers the rectified Gram matrix contains the difference between the human-label and machine Gram matrices of the labeled units, weighted by the rectifier weight. Under sparse validation its target-direction Schur information $s/(NT)$ is below 0.05 in up to 32.9\% of replications for E-6 and HT-TDS-I and negative in up to 28.8\%, with lower maxima for PS-TDS-I, E-6H and the uniformly weighted E-4 (Table~\ref{tab:S9}). Near-singularity occurs exactly as often for HT-TDS-I as for E-6, because TDS modifies the solution, not the system. For E-12a, E-12b and E-12c, $s/(NT)$ is never below 0.05, and the largest shares for E-5 and HT-TDS-CF are also 0.000.

\paragraph{Extreme estimates and tail-driven entries.} Nearly singular solves produce extreme estimates, and the pre-specified tail rule flags them. Tail-driven entries concentrate in the identity-predictor rectifiers and in the sparse cells of Experiment~4 (Table~\ref{tab:S9}): E-6 is tail-driven in 61 of its 170 procedure--cell entries, 40 of them in Experiment~4, and HT-TDS-I in 4 of 159, whereas no entry of E-1, E-2 or the cross-fitted procedures is tail-driven (paired RMSE ratios to E-6 in the note to Table~\ref{tab:S10}). In the primary grid HT-TDS-I has the same MAD-based SD as E-6 (0.0835), so there TDS removes the tails and leaves the bulk of the sampling distribution unchanged; in the sparsest Experiment-4 cells the MAD-based SDs of the stabilized procedures can exceed that of E-6. The jackknife variance of E-8 is exposed to the same tails: a single replication produces the ratio of 7.20 between its mean and empirical SE in one ladder cell (Section~\ref{sec:supp-contamination}).

\paragraph{Binding.} The largest binding rates over all cells are 0.366 for HT-TDS-I and 0.302 for PS-TDS-I (Table~\ref{tab:S9}; cell values in Table~\ref{tab:S10}). In the primary grid TDS binds in at most 0.2\% of replications; the floor of HT-TDS-CF never binds there, so HT-TDS-CF coincides with E-12a in every primary replication, and its largest binding rate in any cell is 0.000. The spectral floor of E-9 binds in every primary-grid replication, so E-9 always solves a modified equation there. Because TDS is evaluated only at $\delta = 0.10$ and binds in up to 37\% of replications in the sparsest cells, the stabilized estimates there depend on that choice; and because TDS leaves the rectifier weights and the variance estimator unchanged, it stabilizes the point estimate, not the inference (Section~5.4 of the main article).

\paragraph{Failures and conditional reporting.} No procedure fails in more than 5\% of replications in any cell of the primary grid, Experiment~2 or the stress and validation-intensity conditions. Failures concentrate in the sparse Experiment-4 cells. There the eligibility rule $G_S \ge 10$, the only failure type of the cross-fitted procedures in that experiment, excludes them in 58--60\% of samples at $f = 0.03$ and in about 6\% at $f = 0.05$, and post-stratified procedures fail when a stratum has no labeled unit: E-9 cannot be computed in 72.5--74.9\% of samples at $f = 0.03$, and PS-TDS-I fails frequently there. Results in flagged cells are conditional on successful evaluation. Conditioning on $G_S \ge 10$ selects the samples with more labeled clusters, so those results describe the eligible samples, not all samples, and the coverage of E-12a and E-12b at $f \le 0.05$ should be read together with the exclusion rate.

\section{Reproducibility}
\label{sec:repro}

\subsection{Frozen protocol and records}
\label{sec:repro-records}

FINAL\_V1 is governed by a pre-run record that fixed every design element before any replication was generated, with a registry of the 149 configurations; the record was sealed on 3 November 2026 and frozen under an immutable name at 19:31:09 UTC that day (SHA-256 \texttt{bd001cda9665cd0f\ldots}; registry \texttt{cdabf9992572e868\ldots}). The governing protocol is version~1.8 of the study protocol. Amendment A9 consolidates the changes approved for FINAL\_V1 without changing any design element, and amendment A10 records the outcome of the pre-performance gates; both were finalized before the production run started. The analysis plan was written during the run, before any performance quantity existed, and its hash was logged at every analysis step. Every analysis was carried out after the complete simulation had finished. The study was not publicly preregistered, and no registration identifier is claimed.

\subsection{Pre-performance gates and absent comparators}
\label{sec:repro-gates}

Six gates, none of which computed a performance quantity, preceded the production run: dependency integrity (G-A), bit-for-bit equivalence of the generator with the frozen reconstruction (G-B), of each estimator with its frozen implementation (G-C), coding invariance of the stabilized procedures (G-D), validation of E-10 against its reference implementation (G-E) and the map of $\theta_0$ values (G-F). All passed except G-E: on five benchmark data sets with independent observations, none of 30 comparison cases agreed with ppi-python 0.2.3 within $10^{-8}$. The diagnosis found no implementation defect, because the study's code reproduces E-10's sealed definition and the reference routines compute a different, asymptotically equivalent estimator; making the gate pass would have altered the sealed design, so, as pre-specified, E-10 is absent and no correction was applied. The reference implementation of E-13 is an R package that could not be run in the study's computing environment, so E-13 is also absent.

\subsection{Seeds}
\label{sec:repro-seeds}

All random numbers come from one study-wide hierarchy. The seed of a stream is the first 128 bits of the SHA-256 hash of a string that concatenates the study seed, the stream identifier, the configuration's seed identifier and the replication index, and it initializes a PCG64 generator. Separate streams serve the panels, the cross-fitting folds, the out-of-sample folds of the dissociation module, the analysis bootstrap and the gates. The configuration's seed identifier contains every factor except $\kappa$, so configurations that differ only in $\kappa$ share their underlying draws. This pairs the points of each contamination ladder, the two arms of Experiment~3 at each $T$, the $\kappa = 0$ and $\kappa = 0.60$ cells of the primary grid and the points of the dissociation module; configurations that differ in any other factor use independent streams.

\subsection{Software and execution}
\label{sec:repro-software}

The study is implemented in Python (3.13.16 in the production run, with NumPy 2.5.3 and SciPy 1.18.1); dependencies are hash-verified, and the code fingerprint is stored in every checkpoint. The production run completed all 149 configurations and 567,000 panel replications in 3.92 hours of worker time. One container restart interrupted it; on resumption the runner verified the completed checkpoints and recomputed the two interrupted configurations from their identical seeds. The sealed package contains the frozen records, the code, the gate record, the raw output, the analysis outputs and a SHA-256 manifest of every file.

\subsection{Code and data availability}
\label{sec:repro-availability}

The study uses simulated data only. The frozen pre-run record and protocol, the data-generating and estimator code, the environment specification, the seed logic, the gate scripts and reports, the machine-readable registry, the cell-level simulation outputs, the analysis code with all of its outputs, and the scripts that draw the figures of the article are archived publicly at \ArchiveLink{}.\citep{nejatbakhsh2026repo} The archive's README describes its contents and gives the commands that reproduce the simulation, the analysis and the figures. The analyses after the frozen study (Section~\ref{sec:postfrozen}) are archived in the same repository: their plan and its SHA-256 seal, the code, the preliminary diagnostics and every summary table; their per-replication outputs are regenerated from the code and seeds. The per-replication checkpoints are not stored there because they are regenerated exactly from the archived code and seeds; the pre-performance gates verified bit-for-bit reproduction of the generator and of every procedure.

\section{Proposed financial application: corporate defined-benefit pension risk}
\label{sec:application}

This section condenses a proposed application protocol; it reports no completed study. No filings have been collected, no text extracted, no human labels coded, no estimator applied to pension data and no estimate or test result obtained. Every sample size, threshold and gate is a design choice, to be fixed before application results are inspected. Where a choice is motivated by the simulation, that evidence comes from a stylized, balanced design with a single contamination mechanism, not from pension data.

\paragraph{Outcome and timing.} The observation is the sponsor-filing-year, with the forecast origin set by the filing acceptance timestamp rather than the fiscal-year label. With plan assets A, projected benefit obligation L and net funded balance NFB = A $-$ L, the proposed outcome is
\begin{equation}
\Delta\mathrm{NFB}_{i,t+1}=\frac{\mathrm{NFB}_{i,t+1}-\mathrm{NFB}_{it}}{L_{it}} .
\label{eq:S-nfb}
\end{equation}
The confirmatory target retains sponsor actions and plan-specific experience and removes market and accounting mechanics according to a line-item map frozen before extraction: contributions, settlements and risk transfers, service cost, amendments, curtailments, special termination benefits and the demographic component of actuarial gain or loss are retained; asset returns, interest cost, the discount-rate component of actuarial gain or loss and currency translation are removed. Entity-boundary changes are isolated, and sponsor-years with a material unclassifiable residual are excluded rather than filled by fitted residuals, a separation motivated by the links among pension assumptions, funding, investment and capital structure.\citep{bergstresser2006,franzoni2006,rauh2006,shivdasani2010}

\paragraph{Text construct and temporal integrity.} Text is restricted to passages available at the filing timestamp. Three confirmatory domains (financial stress, liquidity and restructuring; cyber and operational disruption; technology and workforce transformation) are measured as change rather than boilerplate: first appearance, severity change, new-text share, semantic distance from the prior filing, evidence density, and persistence or reversal.\citep{loughran2011,campbell2014,cohen2020} Free-form model prose does not enter the regression. Temporal integrity is assessed separately from extraction quality, by entity masking, dated factual probes, comparisons across fixed-cutoff checkpoints or point-in-time models where available,\citep{drinkall2024,he2025} a positive leakage control, date and outcome-recall probes, a comparison of predictive gain with agreement with human labels, and holdout custody that keeps test-period material out of prompt tuning, rubric revision, model selection and estimator choice. The simulation motivates the audit: future-shock contamination is endogenous for the within estimator even without serial dependence (Proposition~2), and predictive value rose while agreement with the human construct fell (Section~5.3 of the main article).

\paragraph{Validation and estimation.} The human label is the consensus construct that trained reviewers extract from the same masked evidence. Validation is sampled by sponsor, so that a selected sponsor is labeled in every filing-year. The planned validation set has 900 document-domain observations, at least 300 per domain, with at least 270 double-coded by reviewers who did not tune the final prompt; ordinal agreement must reach 0.65 by domain, and a rubric revision, made without outcome information, requires a fresh agreement sample of at least 150 units. The annotation budget is planned in labeled sponsors (with complete-sponsor labeling, 300 observations per domain correspond to 300/T labeled sponsors for T filing-years), selection strata are defined by sponsor, and the inclusion probability of every validated sponsor is recorded and enters the rectifier weights, not only the calibration (Proposition~1). The confirmatory estimator, fixed before extraction, is E-12a or E-12b with sponsors as clusters and CR1 standard errors clustered by sponsor, with the other reported alongside, and labeled-only IPW (E-2) is reported whichever is chosen. Uniform-weight rectifiers (E-3, E-4, E-5, E-12c), regression calibration when contamination cannot be ruled out, and the historical CDA are excluded from confirmatory inference; E-6 and HT-TDS-I are secondary analyses reported with the TDS binding rate; and procedures not evaluated in the simulation, such as E-10, E-13, stratified PPI and AI-powered inference, are not nominated. If the validation-cluster gate cannot be met, the realized number of labeled sponsors per stratum is reported and the intervals are not described as nominal, because no small-cluster correction was evaluated in the frozen study and the $t(G_S - 1)$ intervals evaluated after it were assessed only in simulated designs.

\paragraph{Forecasting and multiplicity.} Forecasting is kept separate from corrected inference, and human labels do not enter the forecasting features. The principal comparison is the nested contrast between the conventional-text and machine-measurement models in rolling-origin out-of-sample $R^2$ relative to the persistence benchmark,\citep{campbell2008} with a Clark--West test and sponsor-block bootstrap intervals.\citep{clark2007,giacomini2006} The confirmatory family has three domain-level within-sponsor tests under Romano--Wolf stepdown control\citep{romano2005} and one frozen forecasting comparison. Because a forecasting gain would not show that a measurement is valid for the within-sponsor tests, the two are reported separately. Table~\ref{tab:S12} lists the gates that bind before any confirmatory result is inspected, each a fail condition paired with a required action; no gate has been evaluated, because no data have been collected.

\supptab{tab:S12}{Binding gates of the proposed application protocol. Each threshold is a design choice, to be frozen before application results are inspected; the coverage and validation-cluster gates are motivated by the sparse-validation results (Section~5.4 of the main article). No gate has been evaluated.}
\begingroup\small\setlength{\tabcolsep}{2.5pt}\renewcommand{\arraystretch}{1.0}
\setlength{\LTleft}{0pt}\setlength{\LTright}{0pt}\exhyphenpenalty=10000
\begin{longtable}{@{}>{\raggedright\arraybackslash}p{0.18\textwidth}>{\raggedright\arraybackslash}p{0.36\textwidth}>{\raggedright\arraybackslash}p{0.42\textwidth}@{}}
\toprule
Gate & Fail condition & Required action\\
\midrule
\endfirsthead
\multicolumn{3}{@{}l}{\textit{Table S12 (continued)}}\\
\toprule
Gate & Fail condition & Required action\\
\midrule
\endhead
\bottomrule
\endlastfoot
Coverage & Selected estimator materially undercovers on the frozen grid & Do not claim valid confirmatory inference; expand validation or narrow the estimand, and do not substitute a procedure whose coverage holds only through wide intervals\\
\addlinespace[2pt]
Power & Below 80\% at a standardized within-sponsor coefficient of 0.15 & Do not launch full confirmatory extraction; redesign or reposition\\
\addlinespace[2pt]
Universe & Too few usable sponsor-years for the detectable effect & Stop or narrow before text extraction\\
\addlinespace[2pt]
Rollforward decomposition & Discount-rate component identifiable in fewer than 80\% of sponsor-years, or a direct split in fewer than 40\% & Restrict or demote the continuous target; do not impute opaque residuals\\
\addlinespace[2pt]
Target variance & Residualized within-sponsor variance share below 20\% & Demote the continuous target; use the frozen event application\\
\addlinespace[2pt]
Text variation & Feature within-sponsor variance share below 20\% after year effects & Drop or demote the feature\\
\addlinespace[2pt]
Extraction quality & Domain agreement below 0.65 after fresh revalidation & Drop the domain or stop confirmatory use\\
\addlinespace[2pt]
Temporal integrity & Positive leakage control fails, or unresolved contamination reaches the test period & Repair the protocol or stop historical predictive interpretation\\
\addlinespace[2pt]
Validation clusters & Fewer than roughly 50 labeled sponsor clusters, or fewer than 25 in any stratum & Expand validation before confirmatory extraction; otherwise report the realized number of labeled sponsors per stratum and do not describe the intervals as nominal (Section~5.4 of the main article)\\
\end{longtable}
\endgroup\par\medskip

\section{Analyses after the frozen study}
\label{sec:postfrozen}

The analyses in this section were specified after the FINAL\_V1 results were known. Two of the questions they address had first been checked with diagnostics on 2,000 and 1,000 replications that used the frozen study's seeds, before the plan was written, and those diagnostics already indicated the direction of two of the results below. The analyses were fixed in a written plan on 13 November 2026, before any of them was run on production panels, and the plan and its SHA-256 seal are in the folder \texttt{post\_frozen\_analyses} of the public repository.\citep{nejatbakhsh2026repo} They are post-hoc analyses, reported here outside the frozen study, and they change no FINAL\_V1 hypothesis classification. Where an analysis re-examines a configuration of the frozen study it uses that configuration's production panels and folds, so its panels are those of the frozen-study results; the additional random draws (independent shocks, bootstrap resamples, proxy strata and their selection, PTD bootstrap draws and wild-bootstrap signs) come from a separate seed namespace. Mechanical tests on throwaway seeds reproduce the frozen-study point estimates and CR1 standard errors of E-4, E-5, E-6, E-12a and E-12b to within $10^{-9}$ and confirm the analytic calibration derivative of Section~\ref{sec:impl-linearized} against finite differences.

\subsection{Variance with a random normalization}
\label{sec:pf-variance}

Table~\ref{tab:S13} recomputes the standard errors of the primary grid on the frozen-study panels. For the three identity-predictor rectifiers whose normalization is random, the CR1 sandwich overstates the empirical standard deviation: the mean standard error is 0.0687 against an empirical SD of 0.0651 for E-4, 0.0896 against 0.0840 for E-6H and 0.0922 against 0.0862 for PS-I, which is PS-TDS-I without its floor (the two coincide in all but four of the 120,000 replications; see the note to Table~\ref{tab:S13}). With the linearization (\ref{eq:S-lin}) the mean standard errors are 0.0652, 0.0836 and 0.0847, median coverage falls from 0.970--0.975 to 0.954--0.960, which is near-nominal, and the null rejection rates rise from 0.020--0.039 to 0.042--0.049. The conservative coverage reported for E-4 in the main study (Table~2), and for E-6H and PS-TDS-I in Table~\ref{tab:S2}, therefore reflects the variance calculation of the frozen study rather than the behavior of these procedures. In the Experiment-2 cell with unequal validation and $\tau = 0.30$, E-4 is displaced by $+0.0219$; its coverage is 0.976 with the CR1 standard error and 0.944 with the linearized one. At $N = 300$ that displacement is small relative to its standard error, so coverage stays near nominal even without the overstated variance; by Corollary~1 it would not as $N$ grows.

\begin{table}[tbp]
\supptab{tab:S13}{Standard errors with and without the linearization of Supplementary Section~\ref{sec:impl-linearized}: primary grid, 5,000 replications per cell on the frozen-study panels}
\begingroup\small\setlength{\tabcolsep}{0pt}\renewcommand{\arraystretch}{1.05}
\noindent\begin{tabular*}{\textwidth}{@{\extracolsep{\fill}}lrrrrrrrr@{}}
\toprule
 & & \multicolumn{2}{c}{Mean SE} & \multicolumn{3}{c}{Coverage, 12 non-null cells} & \multicolumn{2}{c}{Type I error}\\
\cmidrule(lr){3-4}\cmidrule(lr){5-7}\cmidrule(l){8-9}
Code & Emp.\ SD & CR1 & linearized & CR1 & linearized & range, lin. & CR1 & linearized\\
\midrule
E-4 & 0.0651 & 0.0687 & 0.0652 & 0.970 & 0.954 & 0.949--0.960 & 0.039 & 0.049\\
E-5 & 0.0507 & 0.0506 & 0.0507 & 0.892 & 0.892 & 0.878--0.903 & 0.097 & 0.097\\
E-12c & 0.0506 & 0.0505 & 0.0506 & 0.896 & 0.897 & 0.881--0.906 & 0.093 & 0.092\\
E-6H & 0.0840 & 0.0896 & 0.0836 & 0.975 & 0.960 & 0.955--0.965 & 0.021 & 0.042\\
PS-I & 0.0862 & 0.0922 & 0.0847 & 0.975 & 0.956 & 0.950--0.961 & 0.020 & 0.044\\
\addlinespace[2pt]
E-6 & 0.1076 & 0.1068 & 0.1068 & 0.969 & 0.969 & 0.961--0.982 & 0.023 & 0.023\\
E-12a & 0.0555 & 0.0549 & 0.0550 & 0.944 & 0.945 & 0.938--0.949 & 0.056 & 0.056\\
E-12b & 0.0552 & 0.0547 & 0.0548 & 0.945 & 0.946 & 0.939--0.950 & 0.056 & 0.055\\
\bottomrule
\end{tabular*}
\par\smallskip\noindent\parbox{\textwidth}{\small\textit{Note.} Emp.\ SD and mean SE are averages over the 12 non-null cells; coverage is the median over those cells, with the range of the linearized coverage; Type I error is the mean rejection rate over the 12 null companions. CR1: the sandwich of the frozen study, Equation~(\ref{eq:S-cr1}). Linearized: Equation~(\ref{eq:S-lin}), with the calibration term for the cross-fitted procedures. PS-I is the post-stratified identity-predictor rectifier, that is, PS-TDS-I without the floor. The floor bound in four of the 120,000 replications of these cells; in those replications the CR1 intervals of PS-I and PS-TDS-I agree on coverage and on rejection, and in all others the two procedures coincide, so the CR1 columns of this row also describe PS-TDS-I. E-6, E-12a and E-12b use Horvitz--Thompson weights, so only their calibration term (E-12a, E-12b) differs. Cell-level values: \texttt{analysis/A1\_variance\_by\_cell.csv} in the folder \texttt{post\_frozen\_analyses} of the public repository.}
\endgroup\par\medskip
\end{table}

\begin{table}[tbp]
\supptab{tab:S14}{Pairs cluster bootstrap check of the standard errors: 400 replications on the frozen-study panels, $B = 199$ resamples each}
\begingroup\small\setlength{\tabcolsep}{0pt}\renewcommand{\arraystretch}{1.05}
\noindent\begin{tabular*}{\textwidth}{@{\extracolsep{\fill}}lrrrr@{}}
\toprule
Code & Emp.\ SD (MCSE) & Mean SE, CR1 & Mean SE, linearized & Mean bootstrap SD\\
\midrule
\multicolumn{5}{@{}l}{\textit{Baseline ($\tau = 0.10$)}}\\
E-4 & 0.0623 (0.0021) & 0.0622 & 0.0580 & 0.0603\\
E-5 & 0.0483 (0.0016) & 0.0458 & 0.0459 & 0.0465\\
E-12c & 0.0483 (0.0017) & 0.0457 & 0.0458 & 0.0464\\
E-6H & 0.0798 (0.0029) & 0.0819 & 0.0753 & 0.0869\\
PS-I & 0.0826 (0.0029) & 0.0842 & 0.0763 & 0.1114\\
E-6 & 0.0947 (0.0052) & 0.0869 & 0.0869 & 4.7453\\
E-12a & 0.0523 (0.0018) & 0.0492 & 0.0493 & 0.0501\\
E-12b & 0.0521 (0.0017) & 0.0489 & 0.0490 & 0.0499\\
\multicolumn{5}{@{}l}{\textit{Unequal validation, $\tau = 0.30$}}\\
E-4 & 0.0580 (0.0023) & 0.0665 & 0.0601 & 0.0618\\
E-5 & 0.0470 (0.0016) & 0.0504 & 0.0506 & 0.0512\\
E-12c & 0.0470 (0.0015) & 0.0503 & 0.0505 & 0.0510\\
E-6H & 0.0775 (0.0034) & 0.0856 & 0.0787 & 0.0882\\
PS-I & 0.0803 (0.0034) & 0.0876 & 0.0795 & 0.1076\\
E-6 & 0.0960 (0.0057) & 0.0943 & 0.0943 & 0.4874\\
E-12a & 0.0528 (0.0017) & 0.0554 & 0.0555 & 0.0561\\
E-12b & 0.0523 (0.0016) & 0.0549 & 0.0551 & 0.0556\\
\bottomrule
\end{tabular*}
\par\smallskip\noindent\parbox{\textwidth}{\small\textit{Note.} Each bootstrap resample draws whole units with replacement, with their validation indicators, and recomputes the labeled count, the weights, the folds (copies of a unit kept in one fold) and the calibration. The bootstrap SD of the PS-I rectifier is inflated by resamples in which a stratum has very few labeled units.}
\endgroup\par\medskip
\end{table}

For E-5 and E-12c the linearized standard errors differ from the CR1 ones by about 0.0001 (0.0507 against 0.0506 and 0.0506 against 0.0505), and median coverage stays at 0.892 and 0.897: their undercoverage comes from the centering bias of Proposition~1, not from the variance calculation. The fitted calibration contributes at first order under the uniform weight (Section~\ref{sec:proof-prop3}), but in these cells both the calibration term and the ratio term are small. For E-6, E-12a and E-12b, whose Horvitz--Thompson normalization is fixed, the two standard errors agree to within 0.0001, as Proposition~3 implies for E-12a and E-12b. Table~\ref{tab:S14} compares these standard errors with a pairs cluster bootstrap that recomputes every sample-dependent quantity, in two cells with 400 replications each. With 400 replications the empirical SD is itself estimated only to about $\pm 0.002$, so the decisive comparison is the 5,000-replication one of Table~\ref{tab:S13}; the bootstrap is a check on the linearization within each sample. For E-12a, E-12b, E-5 and E-12c the mean bootstrap SD is within 0.0010 of both the CR1 and the linearized standard errors in both cells, which supports Proposition~3 and shows that, in these cells, the calibration term of the uniform-weight procedures is small. For E-4 the bootstrap SD is 0.0618 against 0.0665 (CR1) and 0.0601 (linearized) in the cell with $\tau = 0.30$, and lies between the two in the baseline cell (0.0603 against 0.0622 and 0.0580). The bootstrap SDs of the other identity-predictor rectifiers exceed both standard errors, because resamples in which few units of a stratum are labeled make the rectified system nearly singular; for E-6 the bootstrap SD is dominated by such resamples.

\subsection{Leakage and added measurement error}
\label{sec:pf-contamination}

Table~\ref{tab:S15} adds a variance-matched independent-shock arm to the contamination ladder. The independent shock has the same loading schedule as the future shock and the stationary disturbance variance, and the measurement is discretized with the same fixed thresholds, so the contrast between the future-shock and independent-shock arms isolates the part of the displacement that comes from information about the outcome disturbance. Regression calibration is essentially unaffected by the independent shock, because the calibration absorbs added error that is unrelated to the outcome: in the non-null cells of the ladder its displacement is at most 0.0004 and its coverage with the independent shock is 0.943--0.948, and in the null companions its displacement is at most 0.0010. The whole displacement of E-7 under future-shock contamination is therefore leakage-specific: $+0.3088$ at $\rho_e = 0.60$ and $\kappa = 0.90$, and $-0.0752$ at $\rho_e = 0$. For the naive estimator the independent shock adds an attenuation of about $-0.010$ at $\kappa = 0.90$, so part of its displacement in the frozen study is added measurement error; at $\rho_e = 0$ and $\kappa = 0.90$ the leakage-specific displacement is $-0.0247$ of the $-0.0350$. In the non-null cells E-12a and E-12b stay within 0.0005 of their uncontaminated values in every arm; in the null companions with $\rho_e = 0.60$ the future-shock arm moves them by up to 0.0012 (MCSE 0.0005).

\begin{table}[tbp]
\supptab{tab:S15}{Contamination ladder with a variance-matched independent-shock control ($\gamma_W = 0.15$, ICC 0.30): paired displacements and coverage}
\begingroup\small\setlength{\tabcolsep}{0pt}\renewcommand{\arraystretch}{1.05}
\noindent\begin{tabular*}{\textwidth}{@{\extracolsep{\fill}}rlrrrrrr@{}}
\toprule
 & & \multicolumn{3}{c}{Paired displacement (MCSE)} & \multicolumn{3}{c}{Coverage}\\
\cmidrule(lr){3-5}\cmidrule(l){6-8}
$\kappa$ & Code & future $-$ none & independent $-$ none & future $-$ independent & none & independent & future\\
\midrule
\multicolumn{8}{@{}l}{\textit{$\rho_e = 0.00$}}\\
0.45 & E-1 & $-$0.0177 (0.0001) & $-$0.0032 (0.0001) & $-$0.0145 (0.0002) & 0.028 & 0.017 & 0.004\\
0.45 & E-7 & $-$0.0380 (0.0003) & +0.0002 (0.0003) & $-$0.0382 (0.0004) & 0.946 & 0.948 & 0.873\\
0.45 & E-12a & +0.0002 (0.0003) & +0.0003 (0.0003) & $-$0.0001 (0.0003) & 0.940 & 0.941 & 0.947\\
0.45 & E-12b & +0.0003 (0.0003) & +0.0004 (0.0003) & $-$0.0001 (0.0003) & 0.943 & 0.942 & 0.948\\
0.90 & E-1 & $-$0.0350 (0.0002) & $-$0.0103 (0.0002) & $-$0.0247 (0.0002) & 0.028 & 0.003 & 0.000\\
0.90 & E-7 & $-$0.0750 (0.0005) & +0.0002 (0.0005) & $-$0.0752 (0.0007) & 0.946 & 0.943 & 0.748\\
0.90 & E-12a & +0.0004 (0.0004) & +0.0004 (0.0004) & +0.0000 (0.0004) & 0.940 & 0.939 & 0.947\\
0.90 & E-12b & +0.0004 (0.0004) & +0.0004 (0.0004) & +0.0000 (0.0005) & 0.943 & 0.944 & 0.946\\
\multicolumn{8}{@{}l}{\textit{$\rho_e = 0.60$}}\\
0.45 & E-1 & +0.0586 (0.0001) & $-$0.0032 (0.0001) & +0.0617 (0.0001) & 0.004 & 0.002 & 0.566\\
0.45 & E-7 & +0.1606 (0.0004) & +0.0002 (0.0003) & +0.1604 (0.0004) & 0.943 & 0.946 & 0.247\\
0.45 & E-12a & +0.0003 (0.0003) & +0.0003 (0.0002) & $-$0.0000 (0.0003) & 0.934 & 0.939 & 0.939\\
0.45 & E-12b & +0.0003 (0.0003) & +0.0003 (0.0003) & $-$0.0001 (0.0003) & 0.936 & 0.941 & 0.943\\
0.90 & E-1 & +0.0944 (0.0002) & $-$0.0102 (0.0002) & +0.1046 (0.0002) & 0.004 & 0.000 & 0.949\\
0.90 & E-7 & +0.3091 (0.0006) & +0.0003 (0.0004) & +0.3088 (0.0008) & 0.943 & 0.944 & 0.001\\
0.90 & E-12a & +0.0001 (0.0004) & +0.0003 (0.0003) & $-$0.0002 (0.0004) & 0.934 & 0.942 & 0.940\\
0.90 & E-12b & +0.0000 (0.0005) & +0.0003 (0.0004) & $-$0.0003 (0.0005) & 0.936 & 0.944 & 0.941\\
\bottomrule
\end{tabular*}
\par\smallskip\noindent\parbox{\textwidth}{\small\textit{Note.} Arms computed on the same frozen-study panel: none, the latent index without contamination; future, the contaminated measurement of the frozen study; independent, the uncontaminated index plus $\kappa_t$ times an independent shock with the stationary disturbance variance, discretized with the same fixed thresholds. Future $-$ independent isolates the leakage-specific displacement. E-1 and E-7: 5,000 replications; E-12a and E-12b: the first 2,000. All ladder points: \texttt{analysis/B\_contamination\_control.csv}.}
\endgroup\par\medskip
\end{table}

\begin{table}[tbp]
\supptab{tab:S16}{Experiment~3 with the independent-shock control: naive (E-1) displacement by panel length, $\rho_e = 0$, mean loading 0.60, 5,000 replications per cell}
\begingroup\small\setlength{\tabcolsep}{0pt}\renewcommand{\arraystretch}{1.05}
\noindent\begin{tabular*}{\textwidth}{@{\extracolsep{\fill}}rrrrrrr@{}}
\toprule
 & & \multicolumn{3}{c}{Displacement (MCSE)} & \multicolumn{2}{c}{$T|d(T)|$}\\
\cmidrule(lr){3-5}\cmidrule(l){6-7}
$T$ & $\kappa$ & F $-$ N & I $-$ N & F $-$ I & F $-$ N & F $-$ I\\
\midrule
4 & 0.800 & $-$0.0441 (0.0003) & $-$0.0112 (0.0003) & $-$0.0329 (0.0003) & 0.176 & 0.132\\
6 & 0.900 & $-$0.0411 (0.0002) & $-$0.0111 (0.0002) & $-$0.0301 (0.0003) & 0.247 & 0.181\\
8 & 0.960 & $-$0.0370 (0.0002) & $-$0.0112 (0.0002) & $-$0.0257 (0.0002) & 0.296 & 0.206\\
10 & 1.000 & $-$0.0334 (0.0002) & $-$0.0113 (0.0002) & $-$0.0221 (0.0002) & 0.334 & 0.221\\
12 & 1.029 & $-$0.0304 (0.0001) & $-$0.0113 (0.0002) & $-$0.0191 (0.0002) & 0.365 & 0.229\\
16 & 1.067 & $-$0.0269 (0.0001) & $-$0.0113 (0.0001) & $-$0.0156 (0.0002) & 0.431 & 0.250\\
\addlinespace[2pt]
\multicolumn{2}{@{}l}{Slope of $\log|d|$ on $\log T$} & $-$0.381 [$-$0.390, $-$0.371] & 0.013 [$-$0.018, 0.044] & $-$0.557 [$-$0.574, $-$0.540] & & \\
\bottomrule
\end{tabular*}
\par\smallskip\noindent\parbox{\textwidth}{\small\textit{Note.} F, future shock (the contaminated measurement of the frozen study); I, independent shock with the same loading schedule and variance; N, no contamination. F $-$ I is the leakage-specific displacement. The slope row gives the inverse-variance weighted regression of $\log|d(T)|$ on $\log T$ with its 95\% interval; a $1/T$ law implies a slope of $-1$ and a flat $T|d(T)|$. The independent-shock control is computed for the same panels with the same loading schedule.}
\endgroup\par\medskip
\end{table}

Table~\ref{tab:S16} repeats Experiment~3 with the control. The independent-shock displacement of the naive estimator is about $-0.0112$ at every $T$ (log-log slope 0.013, 95\% interval $[-0.018, 0.044]$), so the added measurement error does not decay with panel length. The leakage-specific displacement does decay, from $-0.0329$ at $T = 4$ to $-0.0156$ at $T = 16$, but more slowly than $1/T$: $T|d(T)|$ rises from 0.132 to 0.250, and the weighted log-log slope is $-0.557$ (95\% interval $[-0.574, -0.540]$), which excludes $-1$. The proposed $1/T$ law is therefore refuted for the leakage-specific displacement as well as for the combined one, whose slope is $-0.381$ ($[-0.390, -0.371]$) when the uncontaminated arm is computed on the same panels, against $-0.379$ in the frozen study. Proposition~2 still describes a covariance, and three steps separate it from the coefficient (Section~2.6 of the main article).

\subsection{Competing methods}
\label{sec:pf-comparators}

Table~\ref{tab:S17} adds two comparators in six representative non-null cells and their null companions. PTD\citep{kluger2025} corrects the within-regression coefficient computed from the machine score on the unlabeled units by the difference between the coefficients computed from the human construct and from the machine score on the labeled units. All three regressions are design-weighted, the tuning is diagonal and estimated from a cluster bootstrap that resamples whole units, and the interval is the percentile interval of the bootstrap draws. Our Python implementation follows the published algorithm but was not checked against the authors' R package, which could not be run in this environment. E-10w is PPI++\citep{angelopoulos2023b} with Horvitz--Thompson weights and the identity predictor, with the power-tuning parameter chosen to minimize the estimated variance of the target coefficient; it is a design-aware alternative, not the unweighted E-10 of the protocol.

\begin{table}[tbp]
\supptab{tab:S17}{Predict-then-debias (PTD) and design-weighted, power-tuned PPI++ (E-10w) against the procedures of the main study: 2,000 replications per cell on the frozen-study panels}
\begingroup\small\setlength{\tabcolsep}{0pt}\renewcommand{\arraystretch}{1.05}
\noindent\begin{tabular*}{\textwidth}{@{\extracolsep{\fill}}lrrrrrr@{}}
\toprule
Code & base, $\kappa$ 0 & base, $\kappa$ .60 & A1B1 & A0B1 & $f$ .10, $\sigma_e$ .55 & $f$ .35, $\sigma_e$ .15\\
\midrule
\multicolumn{7}{@{}l}{\textit{Bias}}\\
E-2 & $-$0.0014 & $-$0.0014 & +0.0050 & +0.0008 & +0.0006 & +0.0009\\
E-6 & +0.0110 & +0.0077 & +0.0113 & +0.0046 & +0.0550 & +0.0045\\
E-10w & $-$0.0016 & $-$0.0002 & +0.0036 & $-$0.0004 & $-$0.0031 & +0.0003\\
PTD & +0.0002 & $-$0.0003 & +0.0053 & +0.0003 & +0.0022 & +0.0018\\
E-12a & $-$0.0003 & +0.0001 & +0.0035 & +0.0010 & +0.0034 & +0.0015\\
E-12b & $-$0.0003 & +0.0001 & +0.0033 & +0.0010 & +0.0033 & +0.0015\\
\multicolumn{7}{@{}l}{\textit{Coverage}}\\
E-2 & 0.939 & 0.939 & 0.948 & 0.948 & 0.924 & 0.945\\
E-6 & 0.955 & 0.981 & 0.975 & 0.961 & 0.972 & 0.965\\
E-10w & 0.938 & 0.938 & 0.961 & 0.956 & 0.923 & 0.957\\
PTD & 0.932 & 0.926 & 0.947 & 0.950 & 0.924 & 0.950\\
E-12a & 0.934 & 0.938 & 0.952 & 0.957 & 0.925 & 0.957\\
E-12b & 0.936 & 0.937 & 0.953 & 0.957 & 0.929 & 0.955\\
\multicolumn{7}{@{}l}{\textit{$R_{\mathrm{RMSE}}$ vs E-2}}\\
E-6 & 1.523 & 1.466 & 1.318 & 1.270 & 54.563 & 0.991\\
E-10w & 0.839 & 0.855 & 0.789 & 0.865 & 0.789 & 0.721\\
PTD & 0.845 & 0.879 & 0.832 & 0.858 & 0.792 & 0.696\\
E-12a & 0.831 & 0.872 & 0.806 & 0.852 & 0.798 & 0.695\\
E-12b & 0.827 & 0.869 & 0.798 & 0.852 & 0.792 & 0.693\\
\multicolumn{7}{@{}l}{\textit{Type I error}}\\
E-2 & 0.058 & 0.058 & 0.057 & 0.048 & 0.090 & 0.059\\
E-6 & 0.028 & 0.024 & 0.024 & 0.031 & 0.003 & 0.041\\
E-10w & 0.045 & 0.050 & 0.041 & 0.048 & 0.060 & 0.051\\
PTD & 0.053 & 0.055 & 0.048 & 0.050 & 0.074 & 0.065\\
E-12a & 0.049 & 0.051 & 0.044 & 0.045 & 0.074 & 0.057\\
E-12b & 0.050 & 0.048 & 0.043 & 0.045 & 0.071 & 0.058\\
\bottomrule
\end{tabular*}
\par\smallskip\noindent\parbox{\textwidth}{\small\textit{Note.} Cells: baseline ($\rho_e = 0.60$) at $\kappa = 0$ and 0.60; Experiment~2 with $\tau = 0.30$ under unequal (A1B1) and uniform (A0B1) validation; Experiment~4 at $f = 0.10$, $\sigma_e = 0.55$ and at $f = 0.35$, $\sigma_e = 0.15$. Type I error from the $\gamma_W = 0$ companions. PTD: diagonal tuning from a cluster bootstrap ($B = 1{,}000$, whole units resampled) and the percentile interval; implemented in Python and not checked against the authors' R package. E-10w: Horvitz--Thompson weights, $\lambda$ chosen to minimize the estimated variance of the target coefficient and clipped to $[0, 1]$, CR1 interval. MCSEs: \texttt{analysis/C\_comparators.csv}.}
\endgroup\par\medskip
\end{table}

The four design-weighted procedures that use the machine measurement efficiently behave alike. E-10w, PTD, E-12a and E-12b have $|\text{bias}| \le 0.0053$ in every cell, of the same order as the labeled-only E-2 on the same panels (at most 0.0050), coverage between 0.923 and 0.961 and Type I error between 0.041 and 0.074. Their efficiency relative to E-2 is also similar: $R_{\mathrm{RMSE}}$ is 0.721--0.865 for E-10w, 0.696--0.879 for PTD and 0.693--0.872 for E-12a and E-12b, and in each cell the four lie within 0.05 of one another. No procedure dominates: E-10w has the smallest $R_{\mathrm{RMSE}}$ in three cells and E-12b in the other three. The identity-predictor E-6 is less efficient than E-2 in five of the six cells and unstable at $f = 0.10$. The efficiency gains reported for E-12a and E-12b in the main study are therefore not specific to cross-fitted rectification; in the cells examined they are shared by design-weighted alternatives that debias at the coefficient level or tune the weight of the machine moment.

\subsection{Strata observed before annotation}
\label{sec:pf-strata}

\begin{table}[tbp]
\supptab{tab:S18}{Validation strata available before annotation: oracle strata (as in the frozen study), machine-score tertiles and tertiles of a noisy proxy of the construct (reliability 0.5); 2,000 frozen-study panels per cell}
\begingroup\small\setlength{\tabcolsep}{0pt}\renewcommand{\arraystretch}{1.05}
\noindent\begin{tabular*}{\textwidth}{@{\extracolsep{\fill}}lrrrrrr@{}}
\toprule
 & \multicolumn{3}{c}{$\tau = 0.10$} & \multicolumn{3}{c}{$\tau = 0.30$}\\
\cmidrule(lr){2-4}\cmidrule(l){5-7}
Code & oracle & machine & proxy & oracle & machine & proxy\\
\midrule
\multicolumn{7}{@{}l}{\textit{Bias}}\\
E-2 & $-$0.0014 & $-$0.0015 & +0.0017 & +0.0050 & +0.0020 & +0.0032\\
E-4 & +0.0078 & +0.0090 & +0.0079 & +0.0228 & +0.0263 & +0.0233\\
E-5 & +0.0345 & +0.0255 & +0.0207 & +0.0977 & +0.0758 & +0.0600\\
E-12c & +0.0335 & +0.0250 & +0.0204 & +0.0946 & +0.0742 & +0.0591\\
E-6 & +0.0110 & +0.0087 & +0.0079 & +0.0113 & +0.0121 & +0.0132\\
E-10w & $-$0.0016 & $-$0.0018 & $-$0.0011 & +0.0036 & +0.0023 & +0.0024\\
PTD & +0.0002 & $-$0.0013 & +0.0007 & +0.0052 & +0.0032 & +0.0040\\
E-12a & $-$0.0003 & $-$0.0008 & +0.0015 & +0.0035 & +0.0016 & +0.0031\\
E-12b & $-$0.0003 & $-$0.0008 & +0.0014 & +0.0033 & +0.0015 & +0.0030\\
\multicolumn{7}{@{}l}{\textit{Coverage}}\\
E-2 & 0.939 & 0.939 & 0.943 & 0.948 & 0.944 & 0.943\\
E-4 & 0.945 & 0.946 & 0.950 & 0.942 & 0.942 & 0.953\\
E-5 & 0.872 & 0.909 & 0.927 & 0.516 & 0.672 & 0.789\\
E-12c & 0.876 & 0.909 & 0.928 & 0.539 & 0.681 & 0.791\\
E-6 & 0.955 & 0.962 & 0.961 & 0.975 & 0.964 & 0.969\\
E-10w & 0.938 & 0.942 & 0.948 & 0.961 & 0.949 & 0.957\\
PTD & 0.934 & 0.934 & 0.943 & 0.947 & 0.942 & 0.953\\
E-12a & 0.934 & 0.944 & 0.949 & 0.952 & 0.948 & 0.957\\
E-12b & 0.936 & 0.945 & 0.948 & 0.953 & 0.947 & 0.956\\
\multicolumn{7}{@{}l}{\textit{$R_{\mathrm{RMSE}}$ vs E-2}}\\
E-4 & 0.986 & 1.062 & 1.058 & 0.936 & 1.030 & 1.028\\
E-5 & 0.955 & 0.879 & 0.833 & 1.652 & 1.320 & 1.162\\
E-12c & 0.945 & 0.876 & 0.830 & 1.610 & 1.301 & 1.150\\
E-6 & 1.523 & 1.428 & 1.508 & 1.318 & 1.347 & 1.441\\
E-10w & 0.839 & 0.853 & 0.836 & 0.789 & 0.806 & 0.809\\
PTD & 0.845 & 0.864 & 0.858 & 0.830 & 0.832 & 0.813\\
E-12a & 0.831 & 0.847 & 0.842 & 0.806 & 0.815 & 0.806\\
E-12b & 0.827 & 0.846 & 0.839 & 0.798 & 0.810 & 0.803\\
\multicolumn{7}{@{}l}{\textit{Type I error}}\\
E-2 & 0.058 & 0.058 & 0.057 & 0.057 & 0.067 & 0.046\\
E-4 & 0.036 & 0.051 & 0.047 & 0.061 & 0.050 & 0.050\\
E-5 & 0.087 & 0.081 & 0.065 & 0.454 & 0.301 & 0.194\\
E-12c & 0.087 & 0.079 & 0.065 & 0.427 & 0.289 & 0.185\\
E-6 & 0.028 & 0.025 & 0.022 & 0.024 & 0.018 & 0.025\\
E-10w & 0.045 & 0.053 & 0.046 & 0.041 & 0.051 & 0.050\\
PTD & 0.053 & 0.060 & 0.052 & 0.045 & 0.059 & 0.059\\
E-12a & 0.049 & 0.061 & 0.049 & 0.044 & 0.055 & 0.051\\
E-12b & 0.050 & 0.060 & 0.049 & 0.043 & 0.051 & 0.050\\
\bottomrule
\end{tabular*}
\par\smallskip\noindent\parbox{\textwidth}{\small\textit{Note.} With the machine and proxy stratifiers, units are re-selected independently with probability $\pi = (0.15, 0.30, 0.60)$ of their new stratum, and every weight uses the new strata; the outcome model, with slopes that differ across the construct-level strata, and the target are unchanged. Intervals for E-4, E-5 and E-12c use the linearized standard errors. Other columns as in Table~\ref{tab:S17}. MCSEs: \texttt{analysis/D1\_proxy\_strata.csv}.}
\endgroup\par\medskip
\end{table}

Table~\ref{tab:S18} replaces the oracle strata by two stratifiers that an analyst could construct before choosing firms for coding: tertiles of the unit mean of the machine score, and tertiles of a noisy proxy of the unit mean of the construct with reliability 0.5. The outcome model, in which slopes differ across the construct-level strata, and the target are unchanged; units are re-selected with the probabilities of their new strata, and every weight uses the new strata. The selected-mixture displacement of the uniform-weight cross-fitted rectifiers shrinks but does not disappear. For E-5 it falls from $+0.0345$ with oracle strata to $+0.0255$ with machine-score strata and $+0.0207$ with proxy strata when $\tau = 0.10$, and from $+0.0977$ to $+0.0758$ and $+0.0600$ when $\tau = 0.30$. Every one of these values is a material displacement; coverage is 0.909 and 0.927 when $\tau = 0.10$ and 0.672 and 0.789 when $\tau = 0.30$, and E-12c behaves in the same way. With either stratifier, E-10w, PTD, E-12a and E-12b have $|\text{bias}| \le 0.0044$ in every cell, of the same order as E-2 on the same panels (at most 0.0049), and in the non-null cells their coverage is 0.934--0.957 and their $R_{\mathrm{RMSE}}$ 0.803--0.864. The magnitudes of the main study are therefore those of the most informative stratifier, but in the two designs examined the mechanism and its remedy carry over to stratifiers available before annotation. With machine-score strata the selection depends on a quantity that also enters the calibration, which is the case of an analyst who over-samples firms whose machine score signals high risk.

\subsection{Sparse validation and small-cluster intervals}
\label{sec:pf-sparse}

Table~\ref{tab:S19} reports, for the Experiment-4 cells with $f \le 0.10$, the probability that an interval is produced, its coverage given that it is produced, and the unconditional probability of producing an interval that covers $\theta_0$. Two small-cluster approaches were evaluated: CR1 standard errors with a $t(G_S - 1)$ critical value, and a wild cluster score bootstrap with Rademacher weights. Replacing the normal critical value by $t(G_S - 1)$ brings the conditional coverage of E-12b to 0.931--0.952 in the six cells, with Type I error 0.049--0.065, against 0.896--0.935 and 0.071--0.095 with the normal critical value. The wild score bootstrap, as implemented here (unrestricted, with the standard error held fixed), undercovers more than CR1 for every procedure (0.875--0.928 for E-12b and 0.798--0.901 for E-2). This agrees with the known unreliability of unrestricted wild bootstraps when few clusters carry the information\citep{mackinnon2023}; a restricted wild bootstrap and bias-reduced (CR2) variances were not evaluated.

\begin{table}[tbp]
\supptab{tab:S19}{Sparse validation: probability of producing an interval, conditional coverage, probability of a covering interval, width and Type I error; Experiment~4 cells, 2,000 replications each on the frozen-study panels}
\begingroup\small\setlength{\tabcolsep}{0pt}\renewcommand{\arraystretch}{1.05}
\noindent\begin{tabular*}{\textwidth}{@{\extracolsep{\fill}}lrrrrrr@{}}
\toprule
Interval & Produced & Coverage $\mid$ produced & Covering interval & Median width & Bias $\mid$ produced & Type I $\mid$ produced\\
\midrule
\multicolumn{7}{@{}l}{\textit{$f = 0.03$, $\sigma_e = 0.55$}}\\
E-2 (CR1, t) & 0.947 & 0.893 & 0.846 & 0.733 & +0.0152 & 0.095\\
E-2 (wild) & 0.947 & 0.798 & 0.755 & 0.554 & +0.0152 & 0.188\\
E-12b (CR1, normal) & 0.416 & 0.908 & 0.378 & 0.582 & +0.0287 & 0.087\\
E-12b (CR1, t) & 0.416 & 0.942 & 0.393 & 0.657 & +0.0287 & 0.050\\
E-12b (wild) & 0.416 & 0.887 & 0.369 & 0.554 & +0.0287 & 0.115\\
PTD (percentile) & 0.889 & 0.944 & 0.840 & 0.653 & +0.0093 & 0.061\\
\multicolumn{7}{@{}l}{\textit{$f = 0.05$, $\sigma_e = 0.55$}}\\
E-2 (CR1, t) & 1.000 & 0.918 & 0.918 & 0.579 & +0.0106 & 0.073\\
E-2 (wild) & 1.000 & 0.857 & 0.857 & 0.489 & +0.0106 & 0.128\\
E-12b (CR1, normal) & 0.940 & 0.922 & 0.866 & 0.448 & +0.0122 & 0.077\\
E-12b (CR1, t) & 0.940 & 0.952 & 0.894 & 0.490 & +0.0122 & 0.053\\
E-12b (wild) & 0.940 & 0.908 & 0.854 & 0.431 & +0.0122 & 0.092\\
PTD (percentile) & 0.999 & 0.935 & 0.934 & 0.467 & +0.0083 & 0.066\\
\multicolumn{7}{@{}l}{\textit{$f = 0.10$, $\sigma_e = 0.55$}}\\
E-2 (CR1, t) & 1.000 & 0.924 & 0.924 & 0.415 & +0.0006 & 0.090\\
E-2 (wild) & 1.000 & 0.894 & 0.894 & 0.380 & +0.0006 & 0.117\\
E-12b (CR1, normal) & 1.000 & 0.929 & 0.929 & 0.328 & +0.0033 & 0.071\\
E-12b (CR1, t) & 1.000 & 0.943 & 0.943 & 0.342 & +0.0033 & 0.059\\
E-12b (wild) & 1.000 & 0.919 & 0.919 & 0.319 & +0.0033 & 0.075\\
PTD (percentile) & 1.000 & 0.926 & 0.926 & 0.322 & +0.0019 & 0.079\\
\multicolumn{7}{@{}l}{\textit{$f = 0.03$, $\sigma_e = 0.80$}}\\
E-2 (CR1, t) & 0.956 & 0.903 & 0.863 & 0.731 & +0.0236 & 0.102\\
E-2 (wild) & 0.956 & 0.815 & 0.778 & 0.555 & +0.0236 & 0.201\\
E-12b (CR1, normal) & 0.415 & 0.896 & 0.372 & 0.623 & +0.0385 & 0.095\\
E-12b (CR1, t) & 0.415 & 0.934 & 0.388 & 0.700 & +0.0385 & 0.049\\
E-12b (wild) & 0.415 & 0.875 & 0.363 & 0.590 & +0.0385 & 0.113\\
PTD (percentile) & 0.900 & 0.943 & 0.849 & 0.692 & +0.0155 & 0.073\\
\multicolumn{7}{@{}l}{\textit{$f = 0.05$, $\sigma_e = 0.80$}}\\
E-2 (CR1, t) & 0.998 & 0.912 & 0.910 & 0.581 & +0.0088 & 0.084\\
E-2 (wild) & 0.998 & 0.869 & 0.868 & 0.491 & +0.0088 & 0.150\\
E-12b (CR1, normal) & 0.937 & 0.905 & 0.849 & 0.499 & +0.0175 & 0.089\\
E-12b (CR1, t) & 0.937 & 0.931 & 0.872 & 0.548 & +0.0175 & 0.065\\
E-12b (wild) & 0.937 & 0.894 & 0.838 & 0.480 & +0.0175 & 0.107\\
PTD (percentile) & 0.996 & 0.928 & 0.924 & 0.511 & +0.0101 & 0.076\\
\multicolumn{7}{@{}l}{\textit{$f = 0.10$, $\sigma_e = 0.80$}}\\
E-2 (CR1, t) & 1.000 & 0.933 & 0.933 & 0.412 & +0.0046 & 0.075\\
E-2 (wild) & 1.000 & 0.901 & 0.901 & 0.376 & +0.0046 & 0.105\\
E-12b (CR1, normal) & 1.000 & 0.935 & 0.935 & 0.360 & +0.0079 & 0.073\\
E-12b (CR1, t) & 1.000 & 0.947 & 0.947 & 0.377 & +0.0079 & 0.063\\
E-12b (wild) & 1.000 & 0.928 & 0.928 & 0.351 & +0.0079 & 0.082\\
PTD (percentile) & 1.000 & 0.932 & 0.932 & 0.350 & +0.0036 & 0.074\\
\bottomrule
\end{tabular*}
\par\smallskip\noindent\parbox{\textwidth}{\small\textit{Note.} Produced: the procedure passed its eligibility rule (at least five labeled units for E-2 and PTD, ten for E-12b) and returned an interval. Covering interval: the unconditional probability of producing an interval that covers $\theta_0$. CR1, t: CR1 standard error with a $t(G_S - 1)$ critical value. Wild: wild cluster score bootstrap with Rademacher weights, $B = 399$, symmetric interval. E-12a behaves like E-12b (\texttt{analysis/D2\_sparse\_inference.csv}).}
\endgroup\par\medskip
\end{table}

Conditional coverage is not the whole story. At $f = 0.03$ the cross-fitted procedures produce an interval in only 0.415 and 0.416 of samples in the non-null cells (0.404 and 0.411 in the null companions), so even with $t(G_S - 1)$ the probability of a covering interval is 0.386--0.393 for E-12a and E-12b. PTD, which requires five labeled units, produces an interval in 0.889 and 0.900 of samples in the non-null cells (0.881 and 0.889 in the null companions), with conditional coverage 0.943--0.944 and a covering-interval probability of 0.840--0.849, but its Type I error is 0.061--0.073. At $f = 0.05$ and 0.10 every procedure produces an interval in at least 0.929 of samples. Under sparse validation the critical value matters as much as the estimator, and an eligibility rule that requires two labeled units per fold makes the cross-fitted procedures unavailable in most samples with nine expected labeled clusters.

\FloatBarrier
{\small\raggedright

}